%% file: main.tex
\documentclass[10pt,twocolumn,letterpaper]{article}

\usepackage[pagenumbers]{cvpr}
\usepackage{comment}

\input{preamble}

\definecolor{linkblue}{rgb}{0.21,0.49,0.74}
\usepackage[pagebackref,breaklinks,colorlinks,allcolors=linkblue]{hyperref}

\title{Belay That Token:\\Free Spatial Priors for Semi-Supervised Hierarchical Multi-Label Classification}

\author{
Dubravko \'Culibrk$^{1}$\quad
Nikola Mari\'c$^{1}$\quad
Filip Josifljevi\'c$^{2}$\quad
Boshko Koloski$^{1}$\\
Dragi Kocev$^{1}$\quad
Marko Pavlovi\'c$^{3}$\quad
Sa\v{s}o D\v{z}eroski$^{1}$\\[6pt]
{\normalsize $^{1}$Jo\v{z}ef Stefan Institute, Slovenia\qquad
$^{2}$University of Novi Sad, Serbia}\\
{\normalsize $^{3}$Institute for Artificial Intelligence Research and Development of Serbia}
}

\hypersetup{
  pdftitle={Belay That Token: Free Spatial Priors for Semi-Supervised Hierarchical Multi-Label Classification},
  pdfauthor={Dubravko \'Culibrk, Nikola Mari\'c, Filip Josifljevi\'c, Boshko Koloski, Dragi Kocev, Marko Pavlovi\'c, Sa\v{s}o D\v{z}eroski}
}

\newif\ifwithsupp
\withsupptrue

\begin{document}
\maketitle
\input{fig/teaser}
\input{sec/0_abstract}
\input{sec/1_intro}
\input{sec/2_related}
\input{sec/3_method}
\input{sec/4_experiments}
\input{sec/5_conclusion}

\section*{Acknowledgments}
This work was supported by the Slovenian Research and Innovation Agency (ARIS) through the project GeoAI -- Geospatial Information Technologies for a Resilient and Sustainable Society (GC-0006).

\input{sec/6_llm_statement}

{
    \small
    \bibliographystyle{ieeenat_fullname}
    \bibliography{main}
}

\ifwithsupp
\input{sec/X_suppl}

\fi
\end{document}

%% file: preamble.tex
\usepackage{cuted}      %
\usepackage{currfile}
\usepackage{caption}
\usepackage{graphicx}
\usepackage{amsmath,amssymb}
\usepackage{booktabs}
\usepackage{multirow}
\usepackage{xspace}
\usepackage{xcolor}
\usepackage{bm}

\newcommand{\ours}{\textsc{Belay}\xspace}

\newcommand{\Lsup}{\mathcal{L}_{\text{sup}}}
\newcommand{\Lssl}{\mathcal{L}_{\text{BYOL}}}
\newcommand{\Lgr}{\mathcal{L}_{\text{ground}}}
\newcommand{\KL}{\mathrm{KL}}
\newcommand{\spm}[1]{{\scriptsize$\pm$#1}}   %

\usepackage{tikz}
\usetikzlibrary{arrows.meta,positioning,calc,decorations.pathreplacing}
\usepackage[edges]{forest}   %
\definecolor{priorc}{RGB}{214,112,32}     %
\definecolor{attnc}{RGB}{38,96,170}       %
\definecolor{tokc}{RGB}{74,128,196}
\definecolor{tileveg}{RGB}{140,168,98}
\definecolor{tileroad}{RGB}{150,150,146}
\definecolor{tilebld}{RGB}{176,84,62}
\definecolor{tiletree}{RGB}{62,104,52}
\definecolor{leafveg}{RGB}{204,230,160}
\definecolor{leafroad}{RGB}{176,176,176}
\definecolor{leafbld}{RGB}{214,96,77}
\definecolor{leaftree}{RGB}{77,146,33}
\input{fig/method_parts}

\makeatletter
\renewcommand\paragraph{\@startsection{paragraph}{4}{\z@}%
  {3pt \@plus 1pt \@minus 1pt}{-1em}{\normalfont\normalsize\bfseries}}
\makeatother

%% file: fig/method_parts.tex
\newcommand{\drawtile}{%
  \fill[tileveg] (0,0) rectangle (1,1);
  \fill[tileveg!80!black, opacity=0.25] (0.111,0.253) circle (0.012);
  \fill[tileveg!80!black, opacity=0.25] (0.783,0.577) circle (0.012);
  \fill[tileveg!80!black, opacity=0.25] (0.118,0.437) circle (0.012);
  \fill[tileveg!80!black, opacity=0.25] (0.480,0.180) circle (0.012);
  \fill[tileveg!80!black, opacity=0.25] (0.721,0.137) circle (0.012);
  \fill[tileveg!80!black, opacity=0.25] (0.398,0.516) circle (0.012);
  \fill[tileveg!80!black, opacity=0.25] (0.435,0.582) circle (0.012);
  \fill[tileveg!80!black, opacity=0.25] (0.724,0.929) circle (0.012);
  \fill[tileveg!80!black, opacity=0.25] (0.297,0.640) circle (0.012);
  \fill[tileveg!80!black, opacity=0.25] (0.684,0.305) circle (0.012);
  \fill[tileveg!80!black, opacity=0.25] (0.031,0.945) circle (0.012);
  \fill[tileveg!80!black, opacity=0.25] (0.310,0.325) circle (0.012);
  \fill[tileveg!80!black, opacity=0.25] (0.868,0.580) circle (0.012);
  \fill[tileveg!80!black, opacity=0.25] (0.473,0.757) circle (0.012);
  \fill[tileveg!80!black, opacity=0.25] (0.059,0.695) circle (0.012);
  \fill[tileveg!80!black, opacity=0.25] (0.382,0.115) circle (0.012);
  \fill[tileveg!80!black, opacity=0.25] (0.651,0.906) circle (0.012);
  \fill[tileveg!80!black, opacity=0.25] (0.225,0.622) circle (0.012);
  \fill[tileroad] (0.000,0.330) -- (1.000,0.580) -- (1.000,0.740) -- (0.000,0.490) -- cycle;
  \draw[white, line width=0.35pt, dash pattern=on 1.2pt off 1.2pt] (0,0.41) -- (1,0.66);
  \fill[tilebld] (0.1,0.62) rectangle (0.4,0.9);
  \fill[tilebld!75!black] (0.1,0.62) rectangle (0.4,0.760);
  \draw[tilebld!55!black, line width=0.3pt] (0.1,0.760) -- (0.4,0.760);
  \fill[tilebld] (0.58,0.1) rectangle (0.88,0.36);
  \fill[tilebld!75!black] (0.58,0.1) rectangle (0.88,0.230);
  \draw[tilebld!55!black, line width=0.3pt] (0.58,0.230) -- (0.88,0.230);
  \fill[tiletree] (0.8,0.88) circle (0.1);
  \fill[tiletree!60!white, opacity=0.5] (0.767,0.913) circle (0.040);
  \fill[tiletree] (0.22,0.2) circle (0.09);
  \fill[tiletree!60!white, opacity=0.5] (0.190,0.230) circle (0.036);
  \fill[tiletree] (0.4,0.13) circle (0.07);
  \fill[tiletree!60!white, opacity=0.5] (0.377,0.153) circle (0.028);
  \draw[gray!70!black, line width=0.4pt] (0,0) rectangle (1,1);
}

\newcommand{\drawleafmap}{%
  \fill[leafveg] (0,0) rectangle (1,1);
  \fill[leafroad] (0.000,0.330) -- (1.000,0.580) -- (1.000,0.740) -- (0.000,0.490) -- cycle;
  \fill[leafbld] (0.1,0.62) rectangle (0.4,0.9);
  \fill[leafbld] (0.58,0.1) rectangle (0.88,0.36);
  \fill[leaftree] (0.8,0.88) circle (0.1);
  \fill[leaftree] (0.22,0.2) circle (0.09);
  \fill[leaftree] (0.4,0.13) circle (0.07);
  \draw[gray!70!black, line width=0.4pt] (0,0) rectangle (1,1);
}

\newcommand{\gridbuilding}{%
  \fill[white] (0,0) rectangle (1,1);
  \fill[priorc, opacity=0.36] (0.0714,0.8571) rectangle (0.1429,0.9286);
  \fill[priorc, opacity=0.60] (0.1429,0.8571) rectangle (0.2143,0.9286);
  \fill[priorc, opacity=0.60] (0.2143,0.8571) rectangle (0.2857,0.9286);
  \fill[priorc, opacity=0.60] (0.2857,0.8571) rectangle (0.3571,0.9286);
  \fill[priorc, opacity=0.36] (0.3571,0.8571) rectangle (0.4286,0.9286);
  \fill[priorc, opacity=0.60] (0.0714,0.7857) rectangle (0.1429,0.8571);
  \fill[priorc, opacity=1.00] (0.1429,0.7857) rectangle (0.2143,0.8571);
  \fill[priorc, opacity=1.00] (0.2143,0.7857) rectangle (0.2857,0.8571);
  \fill[priorc, opacity=1.00] (0.2857,0.7857) rectangle (0.3571,0.8571);
  \fill[priorc, opacity=0.60] (0.3571,0.7857) rectangle (0.4286,0.8571);
  \fill[priorc, opacity=0.60] (0.0714,0.7143) rectangle (0.1429,0.7857);
  \fill[priorc, opacity=1.00] (0.1429,0.7143) rectangle (0.2143,0.7857);
  \fill[priorc, opacity=1.00] (0.2143,0.7143) rectangle (0.2857,0.7857);
  \fill[priorc, opacity=1.00] (0.2857,0.7143) rectangle (0.3571,0.7857);
  \fill[priorc, opacity=0.60] (0.3571,0.7143) rectangle (0.4286,0.7857);
  \fill[priorc, opacity=0.60] (0.0714,0.6429) rectangle (0.1429,0.7143);
  \fill[priorc, opacity=1.00] (0.1429,0.6429) rectangle (0.2143,0.7143);
  \fill[priorc, opacity=1.00] (0.2143,0.6429) rectangle (0.2857,0.7143);
  \fill[priorc, opacity=1.00] (0.2857,0.6429) rectangle (0.3571,0.7143);
  \fill[priorc, opacity=0.60] (0.3571,0.6429) rectangle (0.4286,0.7143);
  \fill[priorc, opacity=0.18] (0.0714,0.5714) rectangle (0.1429,0.6429);
  \fill[priorc, opacity=0.30] (0.1429,0.5714) rectangle (0.2143,0.6429);
  \fill[priorc, opacity=0.30] (0.2143,0.5714) rectangle (0.2857,0.6429);
  \fill[priorc, opacity=0.30] (0.2857,0.5714) rectangle (0.3571,0.6429);
  \fill[priorc, opacity=0.18] (0.3571,0.5714) rectangle (0.4286,0.6429);
  \fill[priorc, opacity=0.04] (0.5714,0.3571) rectangle (0.6429,0.4286);
  \fill[priorc, opacity=0.05] (0.6429,0.3571) rectangle (0.7143,0.4286);
  \fill[priorc, opacity=0.05] (0.7143,0.3571) rectangle (0.7857,0.4286);
  \fill[priorc, opacity=0.05] (0.7857,0.3571) rectangle (0.8571,0.4286);
  \fill[priorc, opacity=0.90] (0.5714,0.2857) rectangle (0.6429,0.3571);
  \fill[priorc, opacity=1.00] (0.6429,0.2857) rectangle (0.7143,0.3571);
  \fill[priorc, opacity=1.00] (0.7143,0.2857) rectangle (0.7857,0.3571);
  \fill[priorc, opacity=1.00] (0.7857,0.2857) rectangle (0.8571,0.3571);
  \fill[priorc, opacity=0.30] (0.8571,0.2857) rectangle (0.9286,0.3571);
  \fill[priorc, opacity=0.90] (0.5714,0.2143) rectangle (0.6429,0.2857);
  \fill[priorc, opacity=1.00] (0.6429,0.2143) rectangle (0.7143,0.2857);
  \fill[priorc, opacity=1.00] (0.7143,0.2143) rectangle (0.7857,0.2857);
  \fill[priorc, opacity=1.00] (0.7857,0.2143) rectangle (0.8571,0.2857);
  \fill[priorc, opacity=0.30] (0.8571,0.2143) rectangle (0.9286,0.2857);
  \fill[priorc, opacity=0.90] (0.5714,0.1429) rectangle (0.6429,0.2143);
  \fill[priorc, opacity=1.00] (0.6429,0.1429) rectangle (0.7143,0.2143);
  \fill[priorc, opacity=1.00] (0.7143,0.1429) rectangle (0.7857,0.2143);
  \fill[priorc, opacity=1.00] (0.7857,0.1429) rectangle (0.8571,0.2143);
  \fill[priorc, opacity=0.30] (0.8571,0.1429) rectangle (0.9286,0.2143);
  \fill[priorc, opacity=0.54] (0.5714,0.0714) rectangle (0.6429,0.1429);
  \fill[priorc, opacity=0.60] (0.6429,0.0714) rectangle (0.7143,0.1429);
  \fill[priorc, opacity=0.60] (0.7143,0.0714) rectangle (0.7857,0.1429);
  \fill[priorc, opacity=0.60] (0.7857,0.0714) rectangle (0.8571,0.1429);
  \fill[priorc, opacity=0.18] (0.8571,0.0714) rectangle (0.9286,0.1429);
  \draw[gray!45, line width=0.15pt, step=0.0714285] (0,0) grid (1,1);
  \draw[gray!70!black, line width=0.4pt] (0,0) rectangle (1,1);
}

\newcommand{\gridmanmade}{%
  \fill[white] (0,0) rectangle (1,1);
  \fill[priorc, opacity=0.36] (0.0714,0.8571) rectangle (0.1429,0.9286);
  \fill[priorc, opacity=0.60] (0.1429,0.8571) rectangle (0.2143,0.9286);
  \fill[priorc, opacity=0.60] (0.2143,0.8571) rectangle (0.2857,0.9286);
  \fill[priorc, opacity=0.60] (0.2857,0.8571) rectangle (0.3571,0.9286);
  \fill[priorc, opacity=0.36] (0.3571,0.8571) rectangle (0.4286,0.9286);
  \fill[priorc, opacity=0.60] (0.0714,0.7857) rectangle (0.1429,0.8571);
  \fill[priorc, opacity=1.00] (0.1429,0.7857) rectangle (0.2143,0.8571);
  \fill[priorc, opacity=1.00] (0.2143,0.7857) rectangle (0.2857,0.8571);
  \fill[priorc, opacity=1.00] (0.2857,0.7857) rectangle (0.3571,0.8571);
  \fill[priorc, opacity=0.60] (0.3571,0.7857) rectangle (0.4286,0.8571);
  \fill[priorc, opacity=0.60] (0.0714,0.7143) rectangle (0.1429,0.7857);
  \fill[priorc, opacity=1.00] (0.1429,0.7143) rectangle (0.2143,0.7857);
  \fill[priorc, opacity=1.00] (0.2143,0.7143) rectangle (0.2857,0.7857);
  \fill[priorc, opacity=1.00] (0.2857,0.7143) rectangle (0.3571,0.7857);
  \fill[priorc, opacity=0.60] (0.3571,0.7143) rectangle (0.4286,0.7857);
  \fill[priorc, opacity=0.03] (0.8571,0.7143) rectangle (0.9286,0.7857);
  \fill[priorc, opacity=0.24] (0.9286,0.7143) rectangle (1.0000,0.7857);
  \fill[priorc, opacity=0.60] (0.0714,0.6429) rectangle (0.1429,0.7143);
  \fill[priorc, opacity=1.00] (0.1429,0.6429) rectangle (0.2143,0.7143);
  \fill[priorc, opacity=1.00] (0.2143,0.6429) rectangle (0.2857,0.7143);
  \fill[priorc, opacity=1.00] (0.2857,0.6429) rectangle (0.3571,0.7143);
  \fill[priorc, opacity=0.60] (0.3571,0.6429) rectangle (0.4286,0.7143);
  \fill[priorc, opacity=0.03] (0.5714,0.6429) rectangle (0.6429,0.7143);
  \fill[priorc, opacity=0.24] (0.6429,0.6429) rectangle (0.7143,0.7143);
  \fill[priorc, opacity=0.49] (0.7143,0.6429) rectangle (0.7857,0.7143);
  \fill[priorc, opacity=0.74] (0.7857,0.6429) rectangle (0.8571,0.7143);
  \fill[priorc, opacity=0.96] (0.8571,0.6429) rectangle (0.9286,0.7143);
  \fill[priorc, opacity=1.00] (0.9286,0.6429) rectangle (1.0000,0.7143);
  \fill[priorc, opacity=0.18] (0.0714,0.5714) rectangle (0.1429,0.6429);
  \fill[priorc, opacity=0.30] (0.1429,0.5714) rectangle (0.2143,0.6429);
  \fill[priorc, opacity=0.30] (0.2143,0.5714) rectangle (0.2857,0.6429);
  \fill[priorc, opacity=0.33] (0.2857,0.5714) rectangle (0.3571,0.6429);
  \fill[priorc, opacity=0.42] (0.3571,0.5714) rectangle (0.4286,0.6429);
  \fill[priorc, opacity=0.49] (0.4286,0.5714) rectangle (0.5000,0.6429);
  \fill[priorc, opacity=0.74] (0.5000,0.5714) rectangle (0.5714,0.6429);
  \fill[priorc, opacity=0.96] (0.5714,0.5714) rectangle (0.6429,0.6429);
  \fill[priorc, opacity=1.00] (0.6429,0.5714) rectangle (0.7143,0.6429);
  \fill[priorc, opacity=1.00] (0.7143,0.5714) rectangle (0.7857,0.6429);
  \fill[priorc, opacity=1.00] (0.7857,0.5714) rectangle (0.8571,0.6429);
  \fill[priorc, opacity=1.00] (0.8571,0.5714) rectangle (0.9286,0.6429);
  \fill[priorc, opacity=0.97] (0.9286,0.5714) rectangle (1.0000,0.6429);
  \fill[priorc, opacity=0.03] (0.0000,0.5000) rectangle (0.0714,0.5714);
  \fill[priorc, opacity=0.24] (0.0714,0.5000) rectangle (0.1429,0.5714);
  \fill[priorc, opacity=0.49] (0.1429,0.5000) rectangle (0.2143,0.5714);
  \fill[priorc, opacity=0.74] (0.2143,0.5000) rectangle (0.2857,0.5714);
  \fill[priorc, opacity=0.96] (0.2857,0.5000) rectangle (0.3571,0.5714);
  \fill[priorc, opacity=1.00] (0.3571,0.5000) rectangle (0.4286,0.5714);
  \fill[priorc, opacity=1.00] (0.4286,0.5000) rectangle (0.5000,0.5714);
  \fill[priorc, opacity=1.00] (0.5000,0.5000) rectangle (0.5714,0.5714);
  \fill[priorc, opacity=1.00] (0.5714,0.5000) rectangle (0.6429,0.5714);
  \fill[priorc, opacity=0.97] (0.6429,0.5000) rectangle (0.7143,0.5714);
  \fill[priorc, opacity=0.75] (0.7143,0.5000) rectangle (0.7857,0.5714);
  \fill[priorc, opacity=0.50] (0.7857,0.5000) rectangle (0.8571,0.5714);
  \fill[priorc, opacity=0.25] (0.8571,0.5000) rectangle (0.9286,0.5714);
  \fill[priorc, opacity=0.03] (0.9286,0.5000) rectangle (1.0000,0.5714);
  \fill[priorc, opacity=0.96] (0.0000,0.4286) rectangle (0.0714,0.5000);
  \fill[priorc, opacity=1.00] (0.0714,0.4286) rectangle (0.1429,0.5000);
  \fill[priorc, opacity=1.00] (0.1429,0.4286) rectangle (0.2143,0.5000);
  \fill[priorc, opacity=1.00] (0.2143,0.4286) rectangle (0.2857,0.5000);
  \fill[priorc, opacity=1.00] (0.2857,0.4286) rectangle (0.3571,0.5000);
  \fill[priorc, opacity=0.97] (0.3571,0.4286) rectangle (0.4286,0.5000);
  \fill[priorc, opacity=0.75] (0.4286,0.4286) rectangle (0.5000,0.5000);
  \fill[priorc, opacity=0.50] (0.5000,0.4286) rectangle (0.5714,0.5000);
  \fill[priorc, opacity=0.25] (0.5714,0.4286) rectangle (0.6429,0.5000);
  \fill[priorc, opacity=0.03] (0.6429,0.4286) rectangle (0.7143,0.5000);
  \fill[priorc, opacity=1.00] (0.0000,0.3571) rectangle (0.0714,0.4286);
  \fill[priorc, opacity=0.97] (0.0714,0.3571) rectangle (0.1429,0.4286);
  \fill[priorc, opacity=0.75] (0.1429,0.3571) rectangle (0.2143,0.4286);
  \fill[priorc, opacity=0.50] (0.2143,0.3571) rectangle (0.2857,0.4286);
  \fill[priorc, opacity=0.25] (0.2857,0.3571) rectangle (0.3571,0.4286);
  \fill[priorc, opacity=0.03] (0.3571,0.3571) rectangle (0.4286,0.4286);
  \fill[priorc, opacity=0.04] (0.5714,0.3571) rectangle (0.6429,0.4286);
  \fill[priorc, opacity=0.05] (0.6429,0.3571) rectangle (0.7143,0.4286);
  \fill[priorc, opacity=0.05] (0.7143,0.3571) rectangle (0.7857,0.4286);
  \fill[priorc, opacity=0.05] (0.7857,0.3571) rectangle (0.8571,0.4286);
  \fill[priorc, opacity=0.25] (0.0000,0.2857) rectangle (0.0714,0.3571);
  \fill[priorc, opacity=0.03] (0.0714,0.2857) rectangle (0.1429,0.3571);
  \fill[priorc, opacity=0.90] (0.5714,0.2857) rectangle (0.6429,0.3571);
  \fill[priorc, opacity=1.00] (0.6429,0.2857) rectangle (0.7143,0.3571);
  \fill[priorc, opacity=1.00] (0.7143,0.2857) rectangle (0.7857,0.3571);
  \fill[priorc, opacity=1.00] (0.7857,0.2857) rectangle (0.8571,0.3571);
  \fill[priorc, opacity=0.30] (0.8571,0.2857) rectangle (0.9286,0.3571);
  \fill[priorc, opacity=0.90] (0.5714,0.2143) rectangle (0.6429,0.2857);
  \fill[priorc, opacity=1.00] (0.6429,0.2143) rectangle (0.7143,0.2857);
  \fill[priorc, opacity=1.00] (0.7143,0.2143) rectangle (0.7857,0.2857);
  \fill[priorc, opacity=1.00] (0.7857,0.2143) rectangle (0.8571,0.2857);
  \fill[priorc, opacity=0.30] (0.8571,0.2143) rectangle (0.9286,0.2857);
  \fill[priorc, opacity=0.90] (0.5714,0.1429) rectangle (0.6429,0.2143);
  \fill[priorc, opacity=1.00] (0.6429,0.1429) rectangle (0.7143,0.2143);
  \fill[priorc, opacity=1.00] (0.7143,0.1429) rectangle (0.7857,0.2143);
  \fill[priorc, opacity=1.00] (0.7857,0.1429) rectangle (0.8571,0.2143);
  \fill[priorc, opacity=0.30] (0.8571,0.1429) rectangle (0.9286,0.2143);
  \fill[priorc, opacity=0.54] (0.5714,0.0714) rectangle (0.6429,0.1429);
  \fill[priorc, opacity=0.60] (0.6429,0.0714) rectangle (0.7143,0.1429);
  \fill[priorc, opacity=0.60] (0.7143,0.0714) rectangle (0.7857,0.1429);
  \fill[priorc, opacity=0.60] (0.7857,0.0714) rectangle (0.8571,0.1429);
  \fill[priorc, opacity=0.18] (0.8571,0.0714) rectangle (0.9286,0.1429);
  \draw[gray!45, line width=0.15pt, step=0.0714285] (0,0) grid (1,1);
  \draw[gray!70!black, line width=0.4pt] (0,0) rectangle (1,1);
}

\newcommand{\gridattn}{%
  \fill[white] (0,0) rectangle (1,1);
  \fill[attnc, opacity=0.06] (0.0000,0.9286) rectangle (0.0714,1.0000);
  \fill[attnc, opacity=0.13] (0.0714,0.9286) rectangle (0.1429,1.0000);
  \fill[attnc, opacity=0.19] (0.1429,0.9286) rectangle (0.2143,1.0000);
  \fill[attnc, opacity=0.21] (0.2143,0.9286) rectangle (0.2857,1.0000);
  \fill[attnc, opacity=0.19] (0.2857,0.9286) rectangle (0.3571,1.0000);
  \fill[attnc, opacity=0.13] (0.3571,0.9286) rectangle (0.4286,1.0000);
  \fill[attnc, opacity=0.06] (0.4286,0.9286) rectangle (0.5000,1.0000);
  \fill[attnc, opacity=0.03] (0.5000,0.9286) rectangle (0.5714,1.0000);
  \fill[attnc, opacity=0.03] (0.5714,0.9286) rectangle (0.6429,1.0000);
  \fill[attnc, opacity=0.03] (0.6429,0.9286) rectangle (0.7143,1.0000);
  \fill[attnc, opacity=0.03] (0.7143,0.9286) rectangle (0.7857,1.0000);
  \fill[attnc, opacity=0.03] (0.7857,0.9286) rectangle (0.8571,1.0000);
  \fill[attnc, opacity=0.03] (0.8571,0.9286) rectangle (0.9286,1.0000);
  \fill[attnc, opacity=0.03] (0.9286,0.9286) rectangle (1.0000,1.0000);
  \fill[attnc, opacity=0.13] (0.0000,0.8571) rectangle (0.0714,0.9286);
  \fill[attnc, opacity=0.34] (0.0714,0.8571) rectangle (0.1429,0.9286);
  \fill[attnc, opacity=0.52] (0.1429,0.8571) rectangle (0.2143,0.9286);
  \fill[attnc, opacity=0.58] (0.2143,0.8571) rectangle (0.2857,0.9286);
  \fill[attnc, opacity=0.52] (0.2857,0.8571) rectangle (0.3571,0.9286);
  \fill[attnc, opacity=0.34] (0.3571,0.8571) rectangle (0.4286,0.9286);
  \fill[attnc, opacity=0.13] (0.4286,0.8571) rectangle (0.5000,0.9286);
  \fill[attnc, opacity=0.04] (0.5000,0.8571) rectangle (0.5714,0.9286);
  \fill[attnc, opacity=0.03] (0.5714,0.8571) rectangle (0.6429,0.9286);
  \fill[attnc, opacity=0.03] (0.6429,0.8571) rectangle (0.7143,0.9286);
  \fill[attnc, opacity=0.03] (0.7143,0.8571) rectangle (0.7857,0.9286);
  \fill[attnc, opacity=0.03] (0.7857,0.8571) rectangle (0.8571,0.9286);
  \fill[attnc, opacity=0.03] (0.8571,0.8571) rectangle (0.9286,0.9286);
  \fill[attnc, opacity=0.03] (0.9286,0.8571) rectangle (1.0000,0.9286);
  \fill[attnc, opacity=0.19] (0.0000,0.7857) rectangle (0.0714,0.8571);
  \fill[attnc, opacity=0.52] (0.0714,0.7857) rectangle (0.1429,0.8571);
  \fill[attnc, opacity=0.81] (0.1429,0.7857) rectangle (0.2143,0.8571);
  \fill[attnc, opacity=0.91] (0.2143,0.7857) rectangle (0.2857,0.8571);
  \fill[attnc, opacity=0.81] (0.2857,0.7857) rectangle (0.3571,0.8571);
  \fill[attnc, opacity=0.52] (0.3571,0.7857) rectangle (0.4286,0.8571);
  \fill[attnc, opacity=0.19] (0.4286,0.7857) rectangle (0.5000,0.8571);
  \fill[attnc, opacity=0.05] (0.5000,0.7857) rectangle (0.5714,0.8571);
  \fill[attnc, opacity=0.03] (0.5714,0.7857) rectangle (0.6429,0.8571);
  \fill[attnc, opacity=0.03] (0.6429,0.7857) rectangle (0.7143,0.8571);
  \fill[attnc, opacity=0.03] (0.7143,0.7857) rectangle (0.7857,0.8571);
  \fill[attnc, opacity=0.03] (0.7857,0.7857) rectangle (0.8571,0.8571);
  \fill[attnc, opacity=0.03] (0.8571,0.7857) rectangle (0.9286,0.8571);
  \fill[attnc, opacity=0.03] (0.9286,0.7857) rectangle (1.0000,0.8571);
  \fill[attnc, opacity=0.21] (0.0000,0.7143) rectangle (0.0714,0.7857);
  \fill[attnc, opacity=0.57] (0.0714,0.7143) rectangle (0.1429,0.7857);
  \fill[attnc, opacity=0.90] (0.1429,0.7143) rectangle (0.2143,0.7857);
  \fill[attnc, opacity=1.00] (0.2143,0.7143) rectangle (0.2857,0.7857);
  \fill[attnc, opacity=0.90] (0.2857,0.7143) rectangle (0.3571,0.7857);
  \fill[attnc, opacity=0.57] (0.3571,0.7143) rectangle (0.4286,0.7857);
  \fill[attnc, opacity=0.21] (0.4286,0.7143) rectangle (0.5000,0.7857);
  \fill[attnc, opacity=0.05] (0.5000,0.7143) rectangle (0.5714,0.7857);
  \fill[attnc, opacity=0.03] (0.5714,0.7143) rectangle (0.6429,0.7857);
  \fill[attnc, opacity=0.03] (0.6429,0.7143) rectangle (0.7143,0.7857);
  \fill[attnc, opacity=0.03] (0.7143,0.7143) rectangle (0.7857,0.7857);
  \fill[attnc, opacity=0.03] (0.7857,0.7143) rectangle (0.8571,0.7857);
  \fill[attnc, opacity=0.03] (0.8571,0.7143) rectangle (0.9286,0.7857);
  \fill[attnc, opacity=0.03] (0.9286,0.7143) rectangle (1.0000,0.7857);
  \fill[attnc, opacity=0.18] (0.0000,0.6429) rectangle (0.0714,0.7143);
  \fill[attnc, opacity=0.48] (0.0714,0.6429) rectangle (0.1429,0.7143);
  \fill[attnc, opacity=0.75] (0.1429,0.6429) rectangle (0.2143,0.7143);
  \fill[attnc, opacity=0.83] (0.2143,0.6429) rectangle (0.2857,0.7143);
  \fill[attnc, opacity=0.75] (0.2857,0.6429) rectangle (0.3571,0.7143);
  \fill[attnc, opacity=0.48] (0.3571,0.6429) rectangle (0.4286,0.7143);
  \fill[attnc, opacity=0.18] (0.4286,0.6429) rectangle (0.5000,0.7143);
  \fill[attnc, opacity=0.05] (0.5000,0.6429) rectangle (0.5714,0.7143);
  \fill[attnc, opacity=0.03] (0.5714,0.6429) rectangle (0.6429,0.7143);
  \fill[attnc, opacity=0.03] (0.6429,0.6429) rectangle (0.7143,0.7143);
  \fill[attnc, opacity=0.03] (0.7143,0.6429) rectangle (0.7857,0.7143);
  \fill[attnc, opacity=0.03] (0.7857,0.6429) rectangle (0.8571,0.7143);
  \fill[attnc, opacity=0.03] (0.8571,0.6429) rectangle (0.9286,0.7143);
  \fill[attnc, opacity=0.03] (0.9286,0.6429) rectangle (1.0000,0.7143);
  \fill[attnc, opacity=0.11] (0.0000,0.5714) rectangle (0.0714,0.6429);
  \fill[attnc, opacity=0.26] (0.0714,0.5714) rectangle (0.1429,0.6429);
  \fill[attnc, opacity=0.40] (0.1429,0.5714) rectangle (0.2143,0.6429);
  \fill[attnc, opacity=0.45] (0.2143,0.5714) rectangle (0.2857,0.6429);
  \fill[attnc, opacity=0.40] (0.2857,0.5714) rectangle (0.3571,0.6429);
  \fill[attnc, opacity=0.26] (0.3571,0.5714) rectangle (0.4286,0.6429);
  \fill[attnc, opacity=0.11] (0.4286,0.5714) rectangle (0.5000,0.6429);
  \fill[attnc, opacity=0.04] (0.5000,0.5714) rectangle (0.5714,0.6429);
  \fill[attnc, opacity=0.03] (0.5714,0.5714) rectangle (0.6429,0.6429);
  \fill[attnc, opacity=0.03] (0.6429,0.5714) rectangle (0.7143,0.6429);
  \fill[attnc, opacity=0.03] (0.7143,0.5714) rectangle (0.7857,0.6429);
  \fill[attnc, opacity=0.03] (0.7857,0.5714) rectangle (0.8571,0.6429);
  \fill[attnc, opacity=0.03] (0.8571,0.5714) rectangle (0.9286,0.6429);
  \fill[attnc, opacity=0.03] (0.9286,0.5714) rectangle (1.0000,0.6429);
  \fill[attnc, opacity=0.05] (0.0000,0.5000) rectangle (0.0714,0.5714);
  \fill[attnc, opacity=0.09] (0.0714,0.5000) rectangle (0.1429,0.5714);
  \fill[attnc, opacity=0.13] (0.1429,0.5000) rectangle (0.2143,0.5714);
  \fill[attnc, opacity=0.14] (0.2143,0.5000) rectangle (0.2857,0.5714);
  \fill[attnc, opacity=0.13] (0.2857,0.5000) rectangle (0.3571,0.5714);
  \fill[attnc, opacity=0.09] (0.3571,0.5000) rectangle (0.4286,0.5714);
  \fill[attnc, opacity=0.05] (0.4286,0.5000) rectangle (0.5000,0.5714);
  \fill[attnc, opacity=0.03] (0.5000,0.5000) rectangle (0.5714,0.5714);
  \fill[attnc, opacity=0.03] (0.5714,0.5000) rectangle (0.6429,0.5714);
  \fill[attnc, opacity=0.03] (0.6429,0.5000) rectangle (0.7143,0.5714);
  \fill[attnc, opacity=0.03] (0.7143,0.5000) rectangle (0.7857,0.5714);
  \fill[attnc, opacity=0.03] (0.7857,0.5000) rectangle (0.8571,0.5714);
  \fill[attnc, opacity=0.03] (0.8571,0.5000) rectangle (0.9286,0.5714);
  \fill[attnc, opacity=0.03] (0.9286,0.5000) rectangle (1.0000,0.5714);
  \fill[attnc, opacity=0.03] (0.0000,0.4286) rectangle (0.0714,0.5000);
  \fill[attnc, opacity=0.04] (0.0714,0.4286) rectangle (0.1429,0.5000);
  \fill[attnc, opacity=0.04] (0.1429,0.4286) rectangle (0.2143,0.5000);
  \fill[attnc, opacity=0.04] (0.2143,0.4286) rectangle (0.2857,0.5000);
  \fill[attnc, opacity=0.04] (0.2857,0.4286) rectangle (0.3571,0.5000);
  \fill[attnc, opacity=0.04] (0.3571,0.4286) rectangle (0.4286,0.5000);
  \fill[attnc, opacity=0.03] (0.4286,0.4286) rectangle (0.5000,0.5000);
  \fill[attnc, opacity=0.04] (0.5000,0.4286) rectangle (0.5714,0.5000);
  \fill[attnc, opacity=0.06] (0.5714,0.4286) rectangle (0.6429,0.5000);
  \fill[attnc, opacity=0.08] (0.6429,0.4286) rectangle (0.7143,0.5000);
  \fill[attnc, opacity=0.08] (0.7143,0.4286) rectangle (0.7857,0.5000);
  \fill[attnc, opacity=0.07] (0.7857,0.4286) rectangle (0.8571,0.5000);
  \fill[attnc, opacity=0.05] (0.8571,0.4286) rectangle (0.9286,0.5000);
  \fill[attnc, opacity=0.04] (0.9286,0.4286) rectangle (1.0000,0.5000);
  \fill[attnc, opacity=0.03] (0.0000,0.3571) rectangle (0.0714,0.4286);
  \fill[attnc, opacity=0.03] (0.0714,0.3571) rectangle (0.1429,0.4286);
  \fill[attnc, opacity=0.03] (0.1429,0.3571) rectangle (0.2143,0.4286);
  \fill[attnc, opacity=0.03] (0.2143,0.3571) rectangle (0.2857,0.4286);
  \fill[attnc, opacity=0.03] (0.2857,0.3571) rectangle (0.3571,0.4286);
  \fill[attnc, opacity=0.03] (0.3571,0.3571) rectangle (0.4286,0.4286);
  \fill[attnc, opacity=0.04] (0.4286,0.3571) rectangle (0.5000,0.4286);
  \fill[attnc, opacity=0.11] (0.5000,0.3571) rectangle (0.5714,0.4286);
  \fill[attnc, opacity=0.24] (0.5714,0.3571) rectangle (0.6429,0.4286);
  \fill[attnc, opacity=0.32] (0.6429,0.3571) rectangle (0.7143,0.4286);
  \fill[attnc, opacity=0.33] (0.7143,0.3571) rectangle (0.7857,0.4286);
  \fill[attnc, opacity=0.28] (0.7857,0.3571) rectangle (0.8571,0.4286);
  \fill[attnc, opacity=0.16] (0.8571,0.3571) rectangle (0.9286,0.4286);
  \fill[attnc, opacity=0.06] (0.9286,0.3571) rectangle (1.0000,0.4286);
  \fill[attnc, opacity=0.03] (0.0000,0.2857) rectangle (0.0714,0.3571);
  \fill[attnc, opacity=0.03] (0.0714,0.2857) rectangle (0.1429,0.3571);
  \fill[attnc, opacity=0.03] (0.1429,0.2857) rectangle (0.2143,0.3571);
  \fill[attnc, opacity=0.03] (0.2143,0.2857) rectangle (0.2857,0.3571);
  \fill[attnc, opacity=0.03] (0.2857,0.2857) rectangle (0.3571,0.3571);
  \fill[attnc, opacity=0.03] (0.3571,0.2857) rectangle (0.4286,0.3571);
  \fill[attnc, opacity=0.06] (0.4286,0.2857) rectangle (0.5000,0.3571);
  \fill[attnc, opacity=0.22] (0.5000,0.2857) rectangle (0.5714,0.3571);
  \fill[attnc, opacity=0.55] (0.5714,0.2857) rectangle (0.6429,0.3571);
  \fill[attnc, opacity=0.75] (0.6429,0.2857) rectangle (0.7143,0.3571);
  \fill[attnc, opacity=0.77] (0.7143,0.2857) rectangle (0.7857,0.3571);
  \fill[attnc, opacity=0.64] (0.7857,0.2857) rectangle (0.8571,0.3571);
  \fill[attnc, opacity=0.34] (0.8571,0.2857) rectangle (0.9286,0.3571);
  \fill[attnc, opacity=0.11] (0.9286,0.2857) rectangle (1.0000,0.3571);
  \fill[attnc, opacity=0.03] (0.0000,0.2143) rectangle (0.0714,0.2857);
  \fill[attnc, opacity=0.03] (0.0714,0.2143) rectangle (0.1429,0.2857);
  \fill[attnc, opacity=0.03] (0.1429,0.2143) rectangle (0.2143,0.2857);
  \fill[attnc, opacity=0.03] (0.2143,0.2143) rectangle (0.2857,0.2857);
  \fill[attnc, opacity=0.03] (0.2857,0.2143) rectangle (0.3571,0.2857);
  \fill[attnc, opacity=0.03] (0.3571,0.2143) rectangle (0.4286,0.2857);
  \fill[attnc, opacity=0.06] (0.4286,0.2143) rectangle (0.5000,0.2857);
  \fill[attnc, opacity=0.28] (0.5000,0.2143) rectangle (0.5714,0.2857);
  \fill[attnc, opacity=0.70] (0.5714,0.2143) rectangle (0.6429,0.2857);
  \fill[attnc, opacity=0.96] (0.6429,0.2143) rectangle (0.7143,0.2857);
  \fill[attnc, opacity=0.99] (0.7143,0.2143) rectangle (0.7857,0.2857);
  \fill[attnc, opacity=0.82] (0.7857,0.2143) rectangle (0.8571,0.2857);
  \fill[attnc, opacity=0.44] (0.8571,0.2143) rectangle (0.9286,0.2857);
  \fill[attnc, opacity=0.14] (0.9286,0.2143) rectangle (1.0000,0.2857);
  \fill[attnc, opacity=0.03] (0.0000,0.1429) rectangle (0.0714,0.2143);
  \fill[attnc, opacity=0.03] (0.0714,0.1429) rectangle (0.1429,0.2143);
  \fill[attnc, opacity=0.03] (0.1429,0.1429) rectangle (0.2143,0.2143);
  \fill[attnc, opacity=0.03] (0.2143,0.1429) rectangle (0.2857,0.2143);
  \fill[attnc, opacity=0.03] (0.2857,0.1429) rectangle (0.3571,0.2143);
  \fill[attnc, opacity=0.03] (0.3571,0.1429) rectangle (0.4286,0.2143);
  \fill[attnc, opacity=0.06] (0.4286,0.1429) rectangle (0.5000,0.2143);
  \fill[attnc, opacity=0.26] (0.5000,0.1429) rectangle (0.5714,0.2143);
  \fill[attnc, opacity=0.64] (0.5714,0.1429) rectangle (0.6429,0.2143);
  \fill[attnc, opacity=0.88] (0.6429,0.1429) rectangle (0.7143,0.2143);
  \fill[attnc, opacity=0.91] (0.7143,0.1429) rectangle (0.7857,0.2143);
  \fill[attnc, opacity=0.75] (0.7857,0.1429) rectangle (0.8571,0.2143);
  \fill[attnc, opacity=0.40] (0.8571,0.1429) rectangle (0.9286,0.2143);
  \fill[attnc, opacity=0.13] (0.9286,0.1429) rectangle (1.0000,0.2143);
  \fill[attnc, opacity=0.03] (0.0000,0.0714) rectangle (0.0714,0.1429);
  \fill[attnc, opacity=0.03] (0.0714,0.0714) rectangle (0.1429,0.1429);
  \fill[attnc, opacity=0.03] (0.1429,0.0714) rectangle (0.2143,0.1429);
  \fill[attnc, opacity=0.03] (0.2143,0.0714) rectangle (0.2857,0.1429);
  \fill[attnc, opacity=0.03] (0.2857,0.0714) rectangle (0.3571,0.1429);
  \fill[attnc, opacity=0.03] (0.3571,0.0714) rectangle (0.4286,0.1429);
  \fill[attnc, opacity=0.05] (0.4286,0.0714) rectangle (0.5000,0.1429);
  \fill[attnc, opacity=0.17] (0.5000,0.0714) rectangle (0.5714,0.1429);
  \fill[attnc, opacity=0.41] (0.5714,0.0714) rectangle (0.6429,0.1429);
  \fill[attnc, opacity=0.56] (0.6429,0.0714) rectangle (0.7143,0.1429);
  \fill[attnc, opacity=0.58] (0.7143,0.0714) rectangle (0.7857,0.1429);
  \fill[attnc, opacity=0.48] (0.7857,0.0714) rectangle (0.8571,0.1429);
  \fill[attnc, opacity=0.26] (0.8571,0.0714) rectangle (0.9286,0.1429);
  \fill[attnc, opacity=0.09] (0.9286,0.0714) rectangle (1.0000,0.1429);
  \fill[attnc, opacity=0.03] (0.0000,0.0000) rectangle (0.0714,0.0714);
  \fill[attnc, opacity=0.03] (0.0714,0.0000) rectangle (0.1429,0.0714);
  \fill[attnc, opacity=0.03] (0.1429,0.0000) rectangle (0.2143,0.0714);
  \fill[attnc, opacity=0.03] (0.2143,0.0000) rectangle (0.2857,0.0714);
  \fill[attnc, opacity=0.03] (0.2857,0.0000) rectangle (0.3571,0.0714);
  \fill[attnc, opacity=0.03] (0.3571,0.0000) rectangle (0.4286,0.0714);
  \fill[attnc, opacity=0.04] (0.4286,0.0000) rectangle (0.5000,0.0714);
  \fill[attnc, opacity=0.08] (0.5000,0.0000) rectangle (0.5714,0.0714);
  \fill[attnc, opacity=0.16] (0.5714,0.0000) rectangle (0.6429,0.0714);
  \fill[attnc, opacity=0.21] (0.6429,0.0000) rectangle (0.7143,0.0714);
  \fill[attnc, opacity=0.21] (0.7143,0.0000) rectangle (0.7857,0.0714);
  \fill[attnc, opacity=0.18] (0.7857,0.0000) rectangle (0.8571,0.0714);
  \fill[attnc, opacity=0.11] (0.8571,0.0000) rectangle (0.9286,0.0714);
  \fill[attnc, opacity=0.05] (0.9286,0.0000) rectangle (1.0000,0.0714);
  \draw[gray!45, line width=0.15pt, step=0.0714285] (0,0) grid (1,1);
  \draw[gray!70!black, line width=0.4pt] (0,0) rectangle (1,1);
}

%% file: fig/teaser.tex
\begin{strip}
\centering
\begin{tikzpicture}
\node[anchor=north west, inner sep=0] (a) at (0,0)
  {\includegraphics[width=\linewidth]{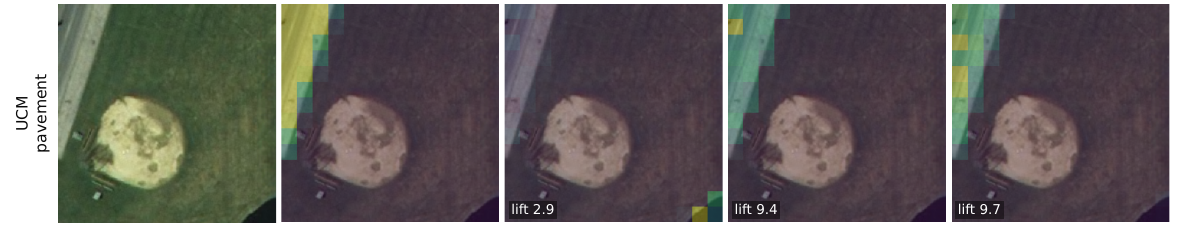}};
\node[anchor=north west, inner sep=0] (b) at ([yshift=-3pt]a.south west)
  {\includegraphics[width=\linewidth]{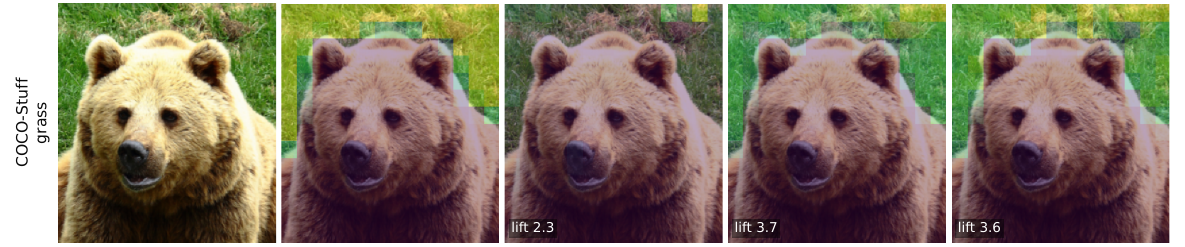}};
\foreach \x/\t in {0.1413/image, 0.3294/true coverage, 0.5182/class tokens, 0.7065/\ours, 0.8958/true masks}
  \node[font=\small, anchor=south, inner sep=1pt] at ($(a.north west)!\x!(a.north east)$) {\t};
\end{tikzpicture}
\captionsetup{hypcap=false}
\captionof{figure}{\textbf{Class tokens look everywhere until they are grounded.}
Last-block attention of one class token (mean over heads), with the class's true coverage on the left.
Without spatial supervision (class tokens), every class token attends to the same few patches, whatever its class.
Grounding the tokens on a training-free segmentation prior (\ours) moves each token's attention onto its class, close to what grounding on true masks achieves.
Numbers give the mask lift: the token's attention on its class region relative to the region's share of the image (1 = uniform, higher value is better).
The images come from a fixed selection rule (test images with two leaves that each cover at least 15 of the 196 patches, shown for the smaller leaf). The first UCM example and the second COCO-Stuff example are shown. More examples are provided in the supplementary material.}
\captionsetup{hypcap=true}
\label{fig:teaser}
\end{strip}

%% file: sec/0_abstract.tex
\begin{abstract}
Multi-label classifiers typically assign each class its own token or query that attends over image patches, a design meant to let each class look at its own evidence.
We show that in semi-supervised training scenario, typical in hierarchical multi-label classification this does not happen: without spatial supervision, the class tokens of a vision transformer collapse onto one attention map. This collapse is not caused by the classifier head, attention sinks or token initialisation.
To address this deficiency we propose to ground the tokens.
A training-free open-vocabulary segmenter marks, offline and without annotation, roughly where each class appears in every training image, labeled or not, and each class token's attention is trained to follow that map.
The prior is used only during training, so inference costs nothing extra, and a constraint layer keeps predictions consistent with the label hierarchy.
With 10\% of images labeled and on representative data sets covering both remote sensing and general-purpose imagery (UC Merced, Potsdam, FLAIR \#1 and COCO-Stuff), grounding raises AUPRC over the same model without it by 1.8 to 11.2 points, recovers 67--93\% of the gain of grounding on true masks, outperforms state-of-the-art approaches on every dataset and generalises to methods relying on label queries. 
Our ablation study shows that the gain clearly comes from the models attending to where the prior points.
\end{abstract}

%% file: sec/1_intro.tex
\section{Introduction}
\label{sec:intro}

Most images contain more than one object, and the objects they contain are related.
An aerial tile can show buildings, cars and trees, all of which belong to broader classes such as artificial surfaces or vegetation. A real-world complex image can show a litter of puppies playing on a lawn, next to a driveway.
When fed an image as input, multi-label classification attempts to predict all of these classes at once, and a label hierarchy, which encodes information about how these classes of objects relate, can aid in this task. However, as Giunchiglia and Lukasiewicz correctly observed, hierarchical multi-label classification (HMC) is a challenging task that goes beyond the standard multi-label classification problems \cite{giunchiglia2020chmcnn}. The complexity of the problem is further exacerbated by the fact that collecting labels at several levels of the hierarchy is expensive for most application scenarios. In practice only a small fraction of the images are typically labeled and the rest of data must be used without labels, in a semi-supervised training scenario. 

State-of-the-art approaches to building (hierarchical) multi-label classifiers typically rely on providing every class of object its own learnable token.
In vision transformers, learnable class tokens sit next to the patch tokens and attend over them~\cite{xu2022mctformer,stoimchev2025helm}. In transformer decoders, one query per class cross-attends to the image 
features~\cite{liu2021query2label,ridnik2023mldecoder}.
The rationale is that each class can look at its own evidence: the token for \emph{car} should attend to cars, the token for \emph{vegetation} to trees and grass.

However, we observe that, trained with image-level labels and, especially when these are scarce, class tokens do not do this.
Validated across four representative datasets, the last-block attention maps of different class tokens are nearly identical, with a mean pairwise cosine similarity of 0.96--1.00, and they barely show preference for the region of their own class over the rest of the image (\cref{fig:teaser}).
And this collapse of attention is not caused by the pooled classifier, by attention sinks~\cite{darcet2024registers} or by initialising the tokens as copies of the class token (\cref{sec:attention}).
Label-query decoders escape it partly, but their queries still attend to their class far less than they could.
Nothing in an image-level loss, typicaly employed, asks a token to look at its class, and with a few hundred labeled images, nothing makes it.

To remedy this we propose to ground the tokens. I.e. supervise each class token's attention to follow where its class is in the image.
To do this, one, ideally, needs pixel-level masks for every class in every image. However, in a realistic HMC scenario, obtaining such masks for each level in the hierarchy is not feasible. We therefore propose to use a rough estimation, available for free, instead.
Training-free open-vocabulary segmenters~\cite{zhou2022maskclip,lan2024clearclip,li2025segearthov,li2025segearthov3} take an image and a list of class names and return a coarse, noisy map of where each class is, with no training on the target data and no annotation.
We propose to run one offline on every training image, labeled or not, and use its maps as attention targets.
The prior is discarded after training: at inference the model is an ordinary class-token classifier.

We dub this novel HMC approach \ours, as in the alpinist technique of belaying. \ours can learn in a semi-supervised manner, where labeled data are an order of magnitude scarcer than unlabeled, and is able to achieve state-of-the-art results when tested on representative benchmark data sets encompassing both remote sensing images and complex, real-world everyday scenes.  
Our experiments show that grounding on both true and free masks improves accuracy on every dataset, while the same masks shuffled across images do not (\cref{sec:where}).
Degrading the masks shows that blurred or misplaced targets destroy the gain, while providing the targets for wrong classes costs little (\cref{sec:quality}).
A segmenter whose maps are sharp, even if its class predictions are poor, therefore, suffices. %

Our contributions are:
\begin{itemize}
\item We demonstrate that attention collapse of class tokens in semi-supervised hierarchical multi-label classification occurs in state-of-the-art methods, measure it on four representative datasets, rule out the obvious causes, and show that label-query decoders suffer from it in part, as well.
\item We propose the use of grounding (belaying) principle to remedy this: supervise class tokens or label queries with attention targets from a training-free open-vocabulary segmenter, on labeled and unlabeled images, at no annotation and no inference cost. We instantiate it for class tokens, as \ours, with a constraint layer that makes predictions consistent with the hierarchy, and for the label queries of Query2Label.
\item On UC Merced, Potsdam, FLAIR \#1 and COCO-Stuff with 10\% labels, grounding improves AUPRC by 1.8 to 11.2 points over the same model without it and outperforms Query2Label~\cite{liu2021query2label}, ML-Decoder~\cite{ridnik2023mldecoder}, CAP~\cite{xie2023cap} and a hierarchy-token baseline on every dataset. Grounding Query2Label improves it by 2.0 to 6.7 points. Oracle (grounding on true masks), shuffled-target and degradation studies explain when a prior is good enough: what matters is where it points, not how well it classifies.
\end{itemize}

%% file: sec/2_related.tex
\section{Related work}
\label{sec:related}
A number of studies are related to different aspects of the work presented here. 
\paragraph{Class tokens and label queries.}
When it comes to transformer-based multi-label classification of images, C-Tran~\cite{lanchantin2021ctran}, Query2Label~\cite{liu2021query2label} and ML-Decoder~\cite{ridnik2023mldecoder}, attach one query per class to a transformer and train it with image-level labels, typically with the asymmetric loss~\cite{ridnik2021asl}.
MCTformer~\cite{xu2022mctformer} places one class token per class inside a vision transformer~\cite{dosovitskiy2021vit} and reads each token's attention as a localisation map for weakly supervised segmentation.
HELM~\cite{stoimchev2025helm} adds one token per node of a label hierarchy, a graph network over the hierarchy and a Build Your Own Latent (BYOL)~\cite{grill2020byol} branch for unlabeled aerial images.
These works assume, explicitly or not, that class-specific attention emerges from image-level supervision.
We show that in the semi-supervised hierarchical setting it largely does not, and how one can supply the missing signal.
\paragraph{Hierarchical multi-label classification.}
Hierarchical classifiers either attempt to share structure between levels~\cite{wehrmann2018hmcn} or to enforce that a class implies its ancestors~\cite{giunchiglia2020chmcnn,xu2018semanticloss}. 
The Coherent Hierarchical Multi-Label
Classification Networks (C-HMCNN) approach~\cite{giunchiglia2020chmcnn} guarantees consistent predictions across the hierarchy levels: a data point belonging to a given class must also
belong to all its ancestors in the hierarchy. This is achieved through the use of a max-constraint layer and a matching loss. The semantic loss approach tries to achieve the same~\cite{xu2018semanticloss} by rewarding consistent predictions. 

\paragraph{Semi-supervised multi-label learning.}
Pseudo-labelling~\cite{lee2013pseudo} and consistency between weak and strong views~\cite{sohn2020fixmatch} are the usual ways to use unlabeled images. CAP~\cite{xie2023cap} sets class-wise pseudo-label thresholds from the label distribution, and DualCoOp~\cite{sun2022dualcoop} adapts CLIP prompts to multi-label recognition with partial labels.
These methods use unlabeled images to supply class labels.
We use them to supply class locations, and show that a prior's location information helps where its class information alone does not (\cref{sec:where}).

\paragraph{Supervising attention and explanations.}
Guiding a network's attention or saliency towards annotated regions improves robustness and accuracy~\cite{ross2017rrr,li2018gain,selvaraju2019hint,rao2023guide}, but it needs boxes, masks or human explanations.
Closest in spirit at inference time to our own approach, CAI~\cite{lei2026cai} tilts the visual attention of vision-language models towards relevant regions without training.
We supervise attention during training with targets that cost nothing to obtain, and leave inference untouched.

\paragraph{Training-free open-vocabulary segmentation.}
CLIP~\cite{radford2021clip} can be turned into a dense, open-vocabulary segmenter without training~\cite{zhou2022maskclip,wang2024sclip,lan2024clearclip,lan2024proxyclip}. SegEarth-OV~\cite{li2025segearthov} adapts this approach to remote sensing, and SegEarth-OV3~\cite{li2025segearthov3} builds on SAM~3~\cite{carion2025sam3}.
Trained open-vocabulary segmenters such as CAT-Seg~\cite{cho2024catseg} and SAN~\cite{xu2023san} learn from COCO-Stuff masks, so we do not use them.
We use training-free segmenters only as weak teachers showing where the classes are.

\paragraph{Attention collapse in transformers.}
Self-attention can make token representations uniform with depth~\cite{dong2021rank,wang2022antioversmoothing}, and large pretrained vision transformers dump attention on a few high-norm tokens~\cite{darcet2024registers}.
The collapse we study is different. It concerns the spatial attention maps of different class tokens, not the uniformity of patch tokens, and attention sinks do not explain it (\cref{sec:attention}).

%% file: sec/3_method.tex
\section{Grounding class tokens for hierarchical multi-label classification}
\label{sec:method}

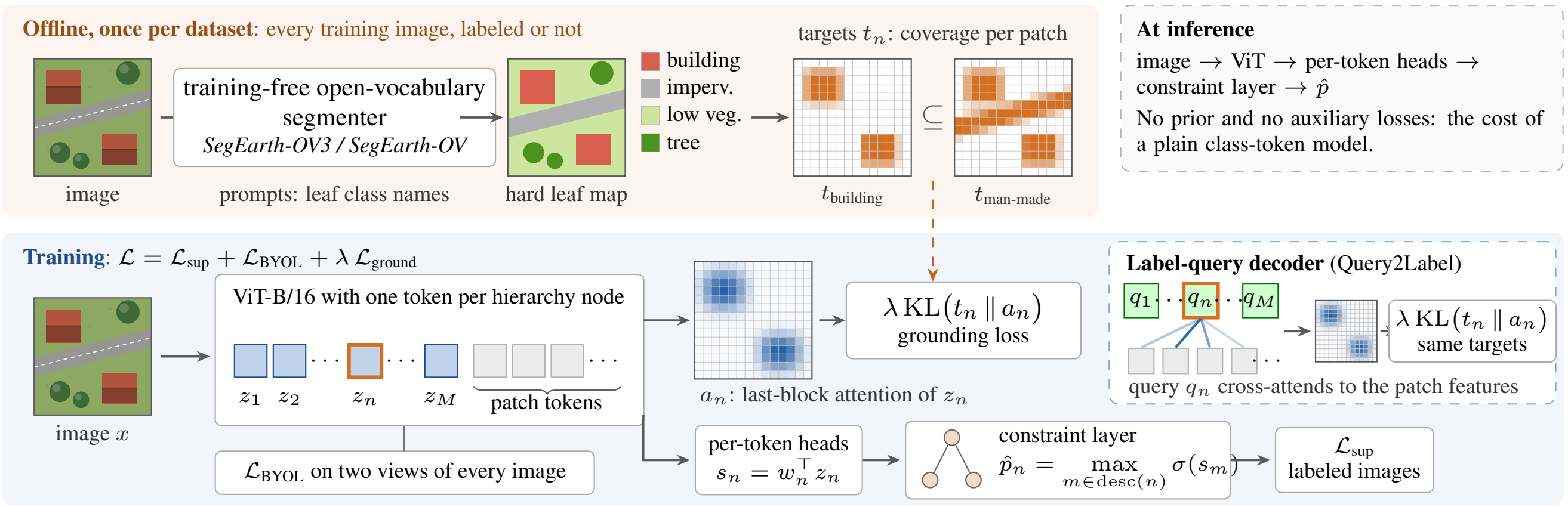
\begin{figure*}[t]
\centering
\begin{tikzpicture}[x=1cm, y=1cm,
  box/.style={draw=gray!65, rounded corners=2pt, fill=white, align=center, font=\footnotesize, inner sep=3pt},
  lbl/.style={font=\scriptsize, align=center, text=black!80},
  arr/.style={-{Stealth[length=4.2pt,width=3.4pt]}, line width=0.7pt, draw=black!65},
  darr/.style={arr, dashed, draw=priorc!90!black},
  band/.style={rounded corners=3pt, draw=none},
  tok/.style={draw=attnc!80!black, fill=tokc!35, minimum size=0.36cm, inner sep=0pt, line width=0.4pt},
  ptok/.style={draw=gray!60, fill=gray!15, minimum size=0.36cm, inner sep=0pt, line width=0.4pt}]

\fill[band, priorc!7] (0,3.2) rectangle (12.15,5.55);
\fill[band, attnc!6] (0,0) rectangle (17.3,3.02);
\node[anchor=north west, font=\scriptsize, text=priorc!70!black] at (0.1,5.5) {\textbf{Offline, once per dataset}: every training image, labeled or not};
\node[anchor=north west, font=\scriptsize, text=attnc!80!black] at (0.1,2.97) {\textbf{Training}: \textcolor{black}{$\mathcal{L} = \mathcal{L}_{\text{sup}} + \mathcal{L}_{\text{BYOL}} + \lambda\,\mathcal{L}_{\text{ground}}$}};

\begin{scope}[shift={(0.35,3.65)}, scale=1.3] \drawtile \end{scope}
\node[lbl] at (1.0,3.43) {image};

\draw[arr] (1.75,4.3) -- (2.3,4.3);
\node[box, minimum width=2.7cm, minimum height=1.05cm] (seg) at (3.68,4.3)
  {training-free open-vocabulary\\segmenter\\[-1pt]{\scriptsize\itshape SegEarth-OV3 / SegEarth-OV}};
\node[lbl] at (3.68,3.43) {prompts: leaf class names};
\draw[arr] (5.07,4.3) -- (5.55,4.3);

\begin{scope}[shift={(5.6,3.65)}, scale=1.3] \drawleafmap \end{scope}
\node[lbl] at (6.25,3.43) {hard leaf map};

\begin{scope}[shift={(7.08,4.82)}, font=\scriptsize]
  \foreach \c/\t [count=\i] in {leafbld/building, leafroad/imperv., leafveg/low veg., leaftree/tree} {
    \fill[\c] (0,{-(\i-1)*0.3}) rectangle ++(0.2,0.2);
    \draw[gray!60, line width=0.2pt] (0,{-(\i-1)*0.3}) rectangle ++(0.2,0.2);
    \node[anchor=west, inner sep=1pt] at (0.24,{-(\i-1)*0.3+0.1}) {\t};
  }
\end{scope}

\draw[arr] (8.3,4.3) -- (8.72,4.3);
\begin{scope}[shift={(8.77,3.65)}, scale=1.3] \gridbuilding \end{scope}
\begin{scope}[shift={(10.55,3.65)}, scale=1.3] \gridmanmade \end{scope}
\node[lbl] at (9.42,3.43) {$t_{\text{building}}$};
\node[lbl] at (11.2,3.43) {$t_{\text{man-made}}$};
\node[text=black!65] at (10.31,4.3) {$\subseteq$};
\node[lbl, anchor=south] at (10.31,4.98) {targets $t_n$: coverage per patch};

\node[draw=gray!60, dashed, rounded corners=3pt, fill=gray!4, align=left, font=\scriptsize,
      text width=4.55cm, inner sep=5pt, anchor=north east] at (17.3,5.55) {%
  \textbf{At inference}\\[2pt]
  image $\rightarrow$ ViT $\rightarrow$ per-token heads $\rightarrow$\\
  constraint layer $\rightarrow$ $\hat p$\\[2pt]
  No prior and no auxiliary losses: the cost of a plain class-token model.};

\begin{scope}[shift={(0.35,1.0)}, scale=1.3] \drawtile \end{scope}
\node[lbl] at (1.0,0.78) {image $x$};
\draw[arr] (1.75,1.65) -- (2.3,1.65);

\node[box, minimum width=4.75cm, minimum height=1.68cm, anchor=west] (vit) at (2.35,1.72) {};
\node[font=\scriptsize, anchor=north] at (4.72,2.53) {ViT-B/16 with one token per hierarchy node};
\foreach \x/\t in {2.75/z_1, 3.18/z_2} {\node[tok] at (\x,1.6) {}; \node[font=\scriptsize] at (\x,1.18) {$\t$};}
\node[font=\scriptsize] at (3.6,1.6) {$\cdots$};
\node[tok, draw=priorc, line width=1.1pt] (zn) at (4.02,1.6) {};
\node[font=\scriptsize] at (4.02,1.18) {$z_n$};
\node[font=\scriptsize] at (4.44,1.6) {$\cdots$};
\node[tok] at (4.86,1.6) {}; \node[font=\scriptsize] at (4.86,1.18) {$z_M$};
\foreach \x in {5.4,5.83,6.26} {\node[ptok] at (\x,1.6) {};}
\node[font=\scriptsize] at (6.68,1.6) {$\cdots$};
\draw[decorate, decoration={brace, mirror, amplitude=2.5pt}, gray!70!black, line width=0.4pt] (5.22,1.32) -- (6.85,1.32);
\node[font=\scriptsize] at (6.03,1.12) {patch tokens};

\node[box, minimum width=4.2cm, minimum height=0.48cm, anchor=west, font=\scriptsize] (byol) at (2.35,0.36)
  {$\mathcal{L}_{\text{BYOL}}$ on two views of every image};
\draw[line width=0.6pt, black!55] (4.45,0.88) -- (4.45,0.6);

\draw[arr] (7.1,2.05) -- (7.62,2.05);
\begin{scope}[shift={(7.67,1.4)}, scale=1.3] \gridattn \end{scope}
\node[lbl, anchor=west] at (7.6,1.22) {$a_n$: last-block attention of $z_n$};

\node[box, minimum width=2.6cm, minimum height=0.85cm] (gl) at (10.65,2.05)
  {$\lambda\,\mathrm{KL}\big(t_n \,\|\, a_n\big)$\\[-1pt]{\scriptsize grounding loss}};
\draw[arr] (9.05,2.05) -- (gl.west);
\draw[darr] (10.31,3.6) -- (10.31,2.48);

\draw[arr] (7.1,1.0) |- (7.62,0.5);
\node[box, minimum width=1.85cm, minimum height=0.72cm, anchor=west, font=\scriptsize] (heads) at (7.67,0.5)
  {per-token heads\\$s_n = w_n^{\top} z_n$};
\draw[arr] (heads.east) -- (9.95,0.5);
\node[box, minimum width=3.6cm, minimum height=0.86cm, anchor=west] (cl) at (10.0,0.5) {};
\begin{scope}[shift={(10.2,0.2)}]
  \node[circle, draw=black!60, fill=priorc!25, minimum size=0.17cm, inner sep=0pt] (p) at (0.32,0.55) {};
  \node[circle, draw=black!60, fill=priorc!25, minimum size=0.17cm, inner sep=0pt] (c1) at (0.08,0.08) {};
  \node[circle, draw=black!60, fill=priorc!25, minimum size=0.17cm, inner sep=0pt] (c2) at (0.56,0.08) {};
  \draw[black!60, line width=0.4pt] (p) -- (c1); \draw[black!60, line width=0.4pt] (p) -- (c2);
\end{scope}
\node[font=\scriptsize, align=left, anchor=west] at (10.92,0.5)
  {constraint layer\\[1pt]$\hat p_n = \max\limits_{m\in\mathrm{desc}(n)} \sigma(s_m)$};
\draw[arr] (cl.east) -- (14.05,0.5);
\node[box, minimum width=1.75cm, minimum height=0.72cm, anchor=west, font=\scriptsize] (sup) at (14.1,0.5)
  {$\mathcal{L}_{\text{sup}}$\\labeled images};

\node[draw=attnc!55, dashed, rounded corners=3pt, fill=white, minimum width=4.95cm, minimum height=1.8cm, anchor=north east] (q2l) at (17.22,2.93) {};
\node[font=\scriptsize, anchor=north west] at (12.33,2.9) {\textbf{Label-query decoder} (Query2Label)};
\node[tok, fill=green!18, draw=green!45!black, minimum size=0.38cm, font=\scriptsize] at (12.62,2.27) {$q_1$};
\node[font=\scriptsize] at (12.95,2.27) {$\cdots$};
\node[tok, fill=green!18, draw=priorc, line width=1.1pt, minimum size=0.38cm, font=\scriptsize] (qn) at (13.28,2.27) {$q_n$};
\node[font=\scriptsize] at (13.61,2.27) {$\cdots$};
\node[tok, fill=green!18, draw=green!45!black, minimum size=0.38cm, font=\scriptsize] at (13.94,2.27) {$q_M$};
\foreach \x in {12.62,13.0,13.38,13.76} {\node[ptok, minimum size=0.28cm] at (\x,1.6) {};}
\node[font=\scriptsize] at (14.03,1.6) {$\cdots$};
\foreach \x/\o in {12.62/0.35,13.0/0.95,13.38/0.6,13.76/0.25} {\draw[attnc, line width=0.8pt, opacity=\o] (13.28,2.07) -- (\x,1.75);}
\draw[arr] (14.2,1.93) -- (14.5,1.93);
\begin{scope}[shift={(14.55,1.59)}, scale=0.68] \gridattn \end{scope}
\draw[arr] (15.27,1.93) -- (15.47,1.93);
\node[box, font=\scriptsize, inner sep=2pt] at (16.29,1.93) {$\lambda\,\mathrm{KL}\big(t_n\,\|\,a_n\big)$\\same targets};
\node[font=\scriptsize, anchor=west, text=black!80] at (12.36,1.3) {query $q_n$ cross-attends to the patch features};

\end{tikzpicture}
\caption{\textbf{Overview of \ours.} Offline, a training-free open-vocabulary segmenter assigns every pixel of every training image, labeled or not, to a leaf class. Pooled to the $14\times14$ patch grid and summed over each node's descendants, this gives one attention target $t_n$ per node - a parent's target contains its children's. During training, the last-block attention $a_n$ of each node's class token is pulled towards $t_n$, alongside the supervised loss on labeled images and BYOL on all images, and a max-constraint layer makes the predictions consistent with the hierarchy. The inset shows the same principle in a label-query decoder: the cross-attention of each class query is supervised with the same targets and loss (\cref{sec:q2l}). The toy scene is illustrative.}
\label{fig:method}
\end{figure*}

Figure \ref{fig:method} provides the overview of the proposed approach, designed to achieve HMC of images and ensure that attention related to each class of objects focuses on the part of the image that corresponds to that class, increasing both interpretability of the methodology and performance. 

\paragraph{Setting.}
Let the label hierarchy be a forest over $M$ nodes, leaves and internal classes alike. $\mathrm{desc}(n)$ denotes node $n$ together with all its descendants.
An image $x$ has a label vector $y\in\{0,1\}^M$ over the nodes, with $y_n=1$ if class $n$ is present in $x$. The labels respect the hierarchy, so a node is positive whenever one of its descendants is.
The labels are known for a small sub set $\mathcal{D}_L$ of images (10\% in our experiments). The remaining, $\mathcal{D}_U$, are unlabeled.

\subsection{Class tokens and their attention}
\label{sec:tokens}
To create a hierarchical multi-label classifier, we use a vision transformer~\cite{dosovitskiy2021vit} that splits a $224\times224$ image $x$ into $P=14\times14$ patches $x_1,\dots,x_P$ of $16\times16$ pixels and projects each flattened patch linearly to $d=768$ dimensions.
In front of the patches we place $M$ learnable class tokens, one per node, and keep the backbone's own class token, so the input to the transformer is the sequence
\begin{equation}
  \bigl(z^0_{\mathrm{cls}},\ z^0_1,\ \dots,\ z^0_M,\ E x_1+e_1,\ \dots,\ E x_P+e_P\bigr),
  \label{eq:input}
\end{equation}
where $z^0_{\mathrm{cls}}$ is the backbone's pretrained class token, $z^0_n\in\mathbb{R}^d$ is the class token of node $n$, each with its position embedding added, $E\in\mathbb{R}^{d\times(3\cdot16^2)}$ is the pretrained patch projection and $e_p$ are the patch position embeddings.
Each class token and its position embedding start as copies of the pretrained class token and its position embedding, plus independent Gaussian noise ($\sigma=0.02$) that breaks the symmetry between them.
The sequence passes through $L=12$ transformer blocks, each a multi-head self-attention layer followed by an MLP, and $z^\ell_n$ denotes token $n$ after block $\ell$.
Node $n$ receives the score $s_n = w_n^\top z^L_n + b_n$ from its own linear head, so that token $n$ alone decides the prediction for class $n$.
$a_n\in\Delta^{P}$ is the attention of token $n$ over the patches in the self-attention layer of the last block: the row of token $n$ in the attention matrix, averaged over heads, restricted to the patch columns and renormalised to sum to one.

A Build Your Own Latent (BYOL) objective~\cite{grill2020byol} on two augmented views of every training image, labeled or not, regularises the encoder. We denote it $\Lssl$.

We observed that, without further supervision, the maps $a_n$ of different nodes become nearly the same (\cref{sec:attention}).
This is what our token grounding addresses.

\subsection{Attention targets from a free prior}
\label{sec:prior}
To provide grounding to our tokens, we provide an image and the names of the leaf classes to a training-free open-vocabulary segmenter $S$, which then scores every pixel for every leaf.
We assign each pixel to its highest-scoring leaf. In our experiments, such hard assignments provide better targets than the soft scores (\cref{sec:quality}).
For node $n$ and patch $p$ we compute the coverage $c_{n,p}\in[0,1]$, which is the fraction of the patch's pixels assigned to a leaf in $\mathrm{desc}(n)$.%
A parent's coverage is therefore the union of its children's, and its target contains theirs.
The attention target of node $n$ is its normalised coverage,
\begin{equation}
  t_{n,p} = \frac{c_{n,p}}{\sum_{p'} c_{n,p'}} .
  \label{eq:target}
\end{equation}

Not every node should be supervised in every image.
On a labeled image, the nodes for which $y_n=1$ are supervised. On an unlabeled image, the supervised nodes are those to which the prior assigns at least a fraction $\tau$ of the image, with $\tau$ chosen on validation images for each dataset.
In both cases a node whose coverage adds up to less than half a patch is skipped, so that every target is defined.
This yields a set $\mathcal{S}(x)$ of supervised nodes per image.
All targets are computed once, before training.

\subsection{Grounding loss}
For a batch $\mathcal{B}$, the grounding loss is the mean Kullback--Leibler divergence between the targets and attention over all supervised pairs,
\begin{equation}
  \Lgr = \frac{1}{\sum_{x\in\mathcal{B}}|\mathcal{S}(x)|}\sum_{x\in\mathcal{B}}\ \sum_{n\in\mathcal{S}(x)} \KL\!\left(t_n(x)\,\|\,a_n(x)\right).
  \label{eq:ground}
\end{equation}
The full objective is
\begin{equation}
  \mathcal{L} = \Lsup + \Lssl + \lambda\,\Lgr ,
  \label{eq:total}
\end{equation}
where $\Lsup$ is computed on labeled images only.
We set $\lambda=0.3$ on UC Merced validation images and keep it for every dataset.

\subsection{Consistent predictions}
A multi-label classifier can predict a child without its parent.
Following C-HMCNN~\cite{giunchiglia2020chmcnn}, we compute the output probability of node $n$ as
\begin{equation}
  \hat{p}_n = \max_{m\in\mathrm{desc}(n)} \sigma(s_m),
  \label{eq:mcm}
\end{equation}
which guarantees $\hat{p}_{\text{child}}\le\hat{p}_{\text{parent}}$, and train with the matching max-constraint loss as $\Lsup$.
This layer replaces the graph network of hierarchy-token models~\cite{stoimchev2025helm}, which added nothing in our experiments (\cref{sec:where}).
We call the full model, class tokens with grounding and the constraint layer, \ours: like a climber's belay, the prior holds each token in place while it learns and comes off once training is done.

\subsection{Grounding label queries}
\label{sec:q2l}
The grounding principle is not specific to the class tokens approach.
In a label-query decoder such as Query2Label~\cite{liu2021query2label}, each class query cross-attends to the patch features.
In such a case, we can supervise the last decoder layer's cross-attention, averaged over heads, with the same targets, selection rule and weight, and change nothing else.

%% file: sec/4_experiments.tex
\section{Experiments}
\label{sec:experiments}

\subsection{Setup}
\label{sec:setup}

\paragraph{Datasets.}
For our evaluation, we use four benchmark datasets which contain pixel masks, so that the effects of attention grounding achieved with free segmentation priors can be compared to what can be obtained on ground-truth class regions. We call \ours with its targets computed from the true masks instead of the prior, by the same rules (\cref{sec:prior}), the \emph{oracle}.
Its improvement over ungrounded class tokens, the \emph{oracle gain}, shows what a perfect prior would give.
\emph{UC Merced} (UCM)~\cite{yang2010ucm} has 2,100 aerial images of $256\times256$ pixels with the 17 multi-label classes of~\cite{chaudhuri2018ucmml}, organised in a 30-node hierarchy derived from the CORINE nomenclature~\cite{kosztra2017corine}, and pixel masks from DLRSD~\cite{shao2018dlrsd}. We use 1,500/167/433 images for training, validation and test.
\emph{Potsdam}~\cite{rottensteiner2012isprs} consists of 38 orthophoto tiles at 5\,cm, which we cut into non-overlapping $600\times600$ patches; its six classes form an 8-node hierarchy (man-made and vegetation surfaces, plus clutter), and the official tile split, with three training tiles held out for validation, gives 2,100/300/1,400 patches.
\emph{FLAIR \#1}~\cite{garioud2022flair} has 77,412 aerial patches of $512\times512$ pixels at 0.2\,m from 50 French départements; we arrange its 18 land-cover classes in a three-level, 24-node hierarchy aligned with CORINE and use the official split by département (47,712/14,000/15,700).
\emph{COCO-Stuff}~\cite{lin2014coco,caesar2018cocostuff} has 171 thing and stuff classes under 27 supercategories (198 nodes); we hold out 5,000 of the 118,287 train2017 images for validation and test on val2017.
On Potsdam, FLAIR and COCO-Stuff, image labels come from the masks: a class is present if it covers at least half a patch (0.26\% of the image).
Results on WHDLD~\cite{shao2020whdld}, whose labels are flat, are in the supplementary material.

\paragraph{Segmentation Priors.}
On the three aerial datasets the free prior is obtained from SegEarth-OV3~\cite{li2025segearthov3}, which builds on SAM~3~\cite{carion2025sam3}.
On COCO-Stuff we use the CLIP-based SegEarth-OV~\cite{li2025segearthov}, because we could not rule out that SAM~3 was trained on COCO annotations. In general, we excluded any segmenter trained with labels from one of our evaluation datasets.
Prompts are the leaf names with a few synonyms, fixed before any prior was computed, and $\tau$ is chosen on validation images.
\Cref{tab:prior} reports the quality of the priors. Their test mean Intersection over Union (mIoU ranges) from 0.19 to 0.53.

\paragraph{Baselines and controls.}
All evaluated methods share the same backbone, the BYOL branch, the labeled subsets and the schedule.
We compare \ours with a hierarchy-token model with a graph network and a pooled head in the style of HELM~\cite{stoimchev2025helm}; with Query2Label~\cite{liu2021query2label} and ML-Decoder~\cite{ridnik2023mldecoder}, each with one query per node and the asymmetric loss~\cite{ridnik2021asl}; with CAP~\cite{xie2023cap} applied to class tokens, with its own weak and strong augmentations; and with class tokens plus the C-HMCNN layer~\cite{giunchiglia2020chmcnn}.
Query2Label's decoder collapsed to chance level on COCO-Stuff under the shared learning rate, so we train its head at 0.3 times that rate with a one-epoch warm-up, on every dataset.
Two controls use the same prior without grounding: \emph{pseudo-labels}, which adds a binary cross-entropy loss on unlabeled images towards the prior's class presence, and \emph{late fusion}, which averages the class-token model's probabilities with the prior's presence scores. A third, the \emph{shuffled prior}, grounds \ours on the same nodes with real prior maps of the same class, but taken from another training image.

\paragraph{Protocol.}
The backbone is a ViT-B/16 pretrained on ImageNet~\cite{steiner2022augreg}, fine-tuned at $224\times224$ with batch size 16, learning rate $10^{-4}$ with a cosine schedule and bfloat16, for 100 epochs on UCM and Potsdam, 15 on FLAIR and 10 on COCO-Stuff. %
The optimizer used was AdamW, with a weight decay of $10^{-2}$.
10\% of the training images are labeled, with the same subset per seed for every method.
Three seeds were run for the baselines and grounded Query2Label on FLAIR and COCO-Stuff. For the rest, we ran five seeds  and evaluated every model once on the test set after its last epoch, without model selection.
The metric is macro AUPRC over all nodes.
Differences are paired by seed and reported with 95\% confidence intervals. The share of the oracle gain that \ours keeps, $(\text{\ours}-\text{class tokens})/(\text{oracle}-\text{class tokens})$, is reported with a Fieller interval~\cite{fieller1954}.
All runs of one dataset use one GPU type, and the comparisons and decision rules of this section were fixed before the runs.
To measure attention we use the \emph{mask lift}, a token's attention mass on its class's true region divided by that region's share of the image (1 means no better than uniform), and the \emph{map similarity}, the mean pairwise cosine similarity between the attention maps of an image's present leaves (1 means one map for all).

\begin{table*}[t]
\centering
\small
\setlength{\tabcolsep}{6pt}
\begin{tabular}{llcccc}
\toprule
& & \multicolumn{4}{c}{Test AUPRC ($\times100$) $\uparrow$} \\
\cmidrule(lr){3-6}
& Method & UCM & Potsdam & FLAIR \#1 & COCO-Stuff \\
\midrule
\multirow{6}{*}{\rotatebox{90}{\scriptsize no prior}}
& HELM-style hierarchy tokens~\cite{stoimchev2025helm} & 92.23\spm{1.47} & 95.04\spm{0.62} & 67.53\spm{0.18}$^\dagger$ & 50.68\spm{2.94}$^\dagger$ \\
& Query2Label~\cite{liu2021query2label} & 92.23\spm{0.63} & 95.26\spm{0.38} & 66.90\spm{0.40}$^\dagger$ & 55.41\spm{0.19}$^\dagger$ \\
& ML-Decoder~\cite{ridnik2023mldecoder} & 91.98\spm{0.72} & 92.78\spm{2.02} & 69.24\spm{0.07}$^\dagger$ & 54.40\spm{1.17}$^\dagger$ \\
& CAP~\cite{xie2023cap} & 85.47\spm{1.78} & 95.53\spm{0.42} & 68.75\spm{1.01}$^\dagger$ & 34.06\spm{6.95}$^\dagger$ \\
& Class tokens & 92.18\spm{0.32} & 95.57\spm{0.28} & 68.79\spm{0.41} & 49.07\spm{4.08} \\
& Class tokens + C-HMCNN~\cite{giunchiglia2020chmcnn} & 92.51\spm{0.49} & 95.72\spm{0.25} & 68.66\spm{0.30} & 49.47\spm{4.16} \\
\midrule
\multirow{1}{*}{\rotatebox{0}{\scriptsize prior}}
& Class tokens + prior as pseudo-labels & 76.77\spm{0.80} & 96.21\spm{0.34} & 59.81\spm{0.41} & 51.70\spm{1.86} \\
\midrule
\multirow{2}{*}{\rotatebox{90}{\scriptsize ground}}
& \ours (class tokens, grounded) & 94.33\spm{0.91} & \textbf{97.38}\spm{0.28} & 71.36\spm{0.17} & 60.23\spm{0.40} \\
& Query2Label, grounded & \textbf{95.16}\spm{0.70} & 97.24\spm{0.13} & \textbf{71.39}\spm{0.13}$^\dagger$ & \textbf{62.06}\spm{0.56}$^\dagger$ \\
\midrule
& \textcolor{gray}{\ours with true masks (upper bound)} & \textcolor{gray}{94.88\spm{0.87}} & \textcolor{gray}{97.54\spm{0.26}} & \textcolor{gray}{72.63\spm{0.46}} & \textcolor{gray}{61.06\spm{0.30}} \\
\bottomrule
\end{tabular}
\caption{\textbf{Test AUPRC} ($\times100$, mean $\pm$ s.d.\ over five seeds; $^\dagger$three seeds) with 10\% of the training images labeled. All methods share the backbone, the BYOL branch and the labeled subsets. Grounding improves both class tokens and Query2Label, and \ours outperforms every baseline on every dataset.}
\label{tab:main}
\end{table*}

\begin{table*}[t]
\centering
\small
\setlength{\tabcolsep}{6pt}
\begin{tabular}{lcccc}
\toprule
Paired difference in test AUPRC ($\times100$) & UCM & Potsdam & FLAIR \#1 & COCO-Stuff \\
\midrule
\multicolumn{5}{l}{\emph{Grounding on the free prior}} \\
\ours $-$ class tokens & $+$2.15\spm{1.29} & $+$1.81\spm{0.40} & $+$2.57\spm{0.68} & $+$11.17\spm{4.90} \\
\ours $-$ \ours with shuffled prior & $+$2.81\spm{1.54} & $+$2.33\spm{0.12} & $+$2.38\spm{0.32} & $+$10.88\spm{3.03} \\
\ours $-$ class tokens + prior as pseudo-labels & $+$17.56\spm{1.83} & $+$1.17\spm{0.25} & $+$11.55\spm{0.57} & $+$8.53\spm{2.01} \\
\ours $-$ \ours without constraint layer & $-$0.44\spm{1.33} & $+$0.11\spm{0.44} & $+$0.07\spm{0.24} & $-$0.04\spm{0.09} \\
\ours $-$ \ours with graph branch & $-$0.39\spm{0.89} & $+$0.42\spm{0.28} & -- & -- \\
\ours with true masks $-$ \ours & $+$0.55\spm{0.28} & $+$0.16\spm{0.51} & $+$1.27\spm{0.62} & $+$0.82\spm{0.40} \\
Share of the oracle gain kept $\uparrow$ & 0.80 {\scriptsize[0.57, 0.91]} & 0.92 {\scriptsize[0.69, 1.20]} & 0.67 {\scriptsize[0.51, 0.83]} & 0.93 {\scriptsize[0.89, 0.96]} \\
Query2Label, grounded $-$ Query2Label & $+$2.93\spm{1.01} & $+$1.98\spm{0.35} & $+$4.49\spm{0.94}$^\dagger$ & $+$6.66\spm{1.82}$^\dagger$ \\
\midrule
\multicolumn{5}{l}{\emph{Oracle study: grounding on true masks, model with graph branch and no constraint layer}} \\
true masks $-$ no grounding & $+$3.35\spm{1.34} & $+$2.21\spm{1.05} & $+$3.43\spm{0.32} & $+$9.64\spm{2.95} \\
true masks $-$ shuffled true masks & $+$3.96\spm{2.18} & $+$2.35\spm{0.48} & $+$3.43\spm{0.43} & $+$10.61\spm{1.09} \\
shuffled true masks $-$ no grounding & $-$0.61\spm{1.35} & $-$0.14\spm{1.14} & $-$0.00\spm{0.47} & $-$0.98\spm{1.97} \\
true masks on labeled images only $-$ no grounding & $+$1.53\spm{1.21} & $+$1.62\spm{0.84} & $+$1.75\spm{0.33} & $+$3.71\spm{2.13} \\
\midrule
\multicolumn{5}{l}{\emph{Image-level hierarchy violations (\%) $\downarrow$}} \\
\ours without constraint layer & 5.96 & 0.07 & 1.89 & 15.15 \\
\ours & 0.00 & 0.00 & 0.00 & 0.00 \\
\bottomrule
\end{tabular}
\caption{\textbf{Where the gain comes from.} Mean paired difference over seeds with the half-width of its 95\% $t$ interval; a positive difference favours the first method; the share of the oracle gain comes with a 95\% Fieller interval; $^\dagger$three seeds. The shuffled prior takes each supervised target from another training image. The oracle study was run before the method was fixed, on a variant with the graph branch of~\cite{stoimchev2025helm} and without the constraint layer; its masks are true masks, shuffled across images, or given on labeled images only. A violation is a test image whose prediction contains a child ($\hat p\geq0.5$) without its parent.}
\label{tab:where}
\end{table*}

\subsection{Main results}
\label{sec:main}

\Cref{tab:main} compares all methods.
Grounding improves class tokens on every dataset, by 2.15, 1.81, 2.57 and 11.17 points of AUPRC, with every interval excluding zero (\cref{tab:where}), and \ours outperforms every baseline on every dataset, by 1.66 to 4.82 points over the strongest baseline of each dataset (\cref{tab:main}).
With its own strong augmentation, CAP falls behind on COCO-Stuff (34.06), where its loss does not settle in the seven epochs after its warm-up; reading the plain view, like the other methods, it reaches 47.13 (supplementary material).
The gain is largest on COCO-Stuff, where class tokens must cover 198 nodes and train unstably: two of five seeds end 5 to 9 points below the others.
Grounding removes this variance (standard deviation 0.40 against 4.08 points).
Training for 20 instead of 10 epochs on COCO-Stuff leaves the gap almost unchanged (9.64 against 10.02 points over seeds 0--2), so it does not reflect an undertrained baseline.

Grounding works the same way for a different architecture.
Grounding the queries of Query2Label improves it by 2.93, 1.98, 4.49 and 6.66 points, with every interval excluding zero (\cref{tab:where}), and brings it level with \ours: their differences, $-0.1$ to $+1.7$ points, all have intervals containing zero.
Grounding the last cross-attention layer of ML-Decoder in the same way improves it by 2.8 points on UCM and 3.6 on Potsdam (supplementary material).
The gain is due to grounding, not to the class-token architecture.
We keep class tokens for \ours because they reach the same accuracy with about a third of Query2Label's parameters and 60--76\% of its FLOPs, and without the reduced learning rate its decoder needs.

With the constraint layer, no test image receives a child label without its parent. Without it, up to 15\% of them do (\cref{tab:where}), and Query2Label and ML-Decoder violate it on 25.9\% and 33.5\% of COCO-Stuff images.

\subsection{Where does the gain come from?}
\label{sec:where}

\paragraph{The oracle study.}
Before trusting a noisy prior, we grounded the tokens on true masks (bottom of \cref{tab:where}).
True masks improve AUPRC on all four datasets, while the same masks shuffled across images, which keep which tokens are supervised and how sharp the targets are but put them in the wrong place, give nothing.
Masks on the labeled images alone recover only 38--73\% of the gain; the rest comes from grounding the unlabeled images, which is why the prior must cover them.

\paragraph{The free prior.}
\ours keeps 67--93\% of the gain of true masks, and the remaining gap is 0.2 to 1.3 points (\cref{tab:where}).
The shuffled prior keeps everything about the prior's targets except where they are: the same tokens are supervised, with real prior maps of the right class, but from another image.
It is worse than \ours on every dataset, by 2.81, 2.33, 2.38 and 10.88 points (\cref{tab:where}), as the rule we fixed before the runs required, and no better than ignoring the prior: its differences to class tokens range from $-0.7$ to $+0.3$ points and are significantly negative on Potsdam.
Its tokens no longer look at their class (lift 1.03--1.40, \cref{tab:attention}).
Using the same prior as pseudo-labels instead is worse than grounding on every dataset.
On UCM and FLAIR it is even worse than ignoring the prior: the model overfits the prior's noisy class predictions, whose presence AUPRC is 0.51--0.69 on three of the four datasets (\cref{tab:prior}), and its validation accuracy peaks after five epochs.
Late fusion, which uses the prior's class predictions at test time, is also below \ours everywhere (\cref{tab:prior}).
The prior is a poor classifier but a good guide to where classes are.

\paragraph{Components.}
The constraint layer leaves accuracy unchanged (differences within 0.44 points, all intervals containing zero) and removes every violation.
The graph branch of hierarchy-token models does not help (\cref{tab:where}), and a semantic loss~\cite{xu2018semanticloss} on unlabeled images lowered validation accuracy at every weight we tried (supplementary material).

\begin{table}[t]
\centering
\small
\setlength{\tabcolsep}{3pt}
\resizebox{\columnwidth}{!}{%
\begin{tabular}{lcccc}
\toprule
Lift $\uparrow$ / similarity $\downarrow$ & UCM & Potsdam & FLAIR & COCO \\
\midrule
Class tokens & 1.16/1.00 & 1.21/1.00 & 1.86/1.00 & 1.83/0.96 \\
HELM-style & 1.16/1.00 & 1.21/1.00 & 1.97/1.00 & 1.80/1.00 \\
Class tokens + pseudo-labels & 1.46/1.00 & 1.51/1.00 & 1.94/1.00 & 1.88/0.94 \\
CAP & 1.12/1.00 & 1.33/1.00 & 1.86/1.00 & 1.20/1.00 \\
Query2Label & 2.70/0.35 & 3.70/0.30 & 3.35/0.33 & 6.17/0.22 \\
ML-Decoder & 2.78/0.43 & 3.52/0.43 & 4.96/0.20 & 4.03/0.40 \\
\midrule
\ours & 5.55/0.14 & 8.34/0.09 & 5.37/0.30 & 6.80/0.15 \\
\ours, shuffled prior & 1.14/0.27 & 1.06/0.23 & 1.03/1.00 & 1.40/0.74 \\
Query2Label, grounded & 5.88/0.14 & 8.43/0.10 & 5.74/0.26 & 7.42/0.13 \\
\textcolor{gray}{true masks} & \textcolor{gray}{5.92/0.15} & \textcolor{gray}{8.98/0.08} & \textcolor{gray}{6.88/0.22} & \textcolor{gray}{9.80/0.14} \\
\bottomrule
\end{tabular}}
\caption{\textbf{Attention collapse.} Mask lift (higher is better; 1 is uniform) and map similarity between the present classes of an image (1 is one map for all), on test images, mean over seeds. For the decoders, the last decoder layer's cross-attention.}
\label{tab:attention}
\end{table}

\subsection{Attention collapse}
\label{sec:attention}

\Cref{tab:attention} quantifies what \cref{fig:teaser} shows.
The attention maps of class tokens are one map. Their map similarity is 0.96--1.00 and their mask lift 1.2--1.9, barely above uniform.
The collapse does not depend on the head, since the hierarchy-token model with a pooled head collapses in the same way.
It does not depend on how much supervision the tokens get either. Pseudo-labels and CAP add labels for every unlabeled image and leave the maps collapsed.
Two probes on UCM rule out further causes (supplementary material).
At most 1.7\% of the class tokens' attention falls on the high-norm patches that act as attention sinks~\cite{darcet2024registers}.
Initialising the tokens independently instead of as copies of the class token makes their maps differ in the middle blocks, but they merge again in the last block (similarity 0.978) and accuracy does not change.

Label-query decoders partly escape the collapse. Their maps differ (similarity 0.20--0.43) and lie more on their class (lift 2.7--6.2).
They remain below \ours on every dataset, and grounding the queries of Query2Label brings their lift to that of \ours (5.74--8.43 against 5.37--8.34).
\ours's maps come close to those obtained with true masks.

\begin{figure*}[t]
\centering
\begin{minipage}[b]{0.58\linewidth}
\centering
\includegraphics[width=\linewidth]{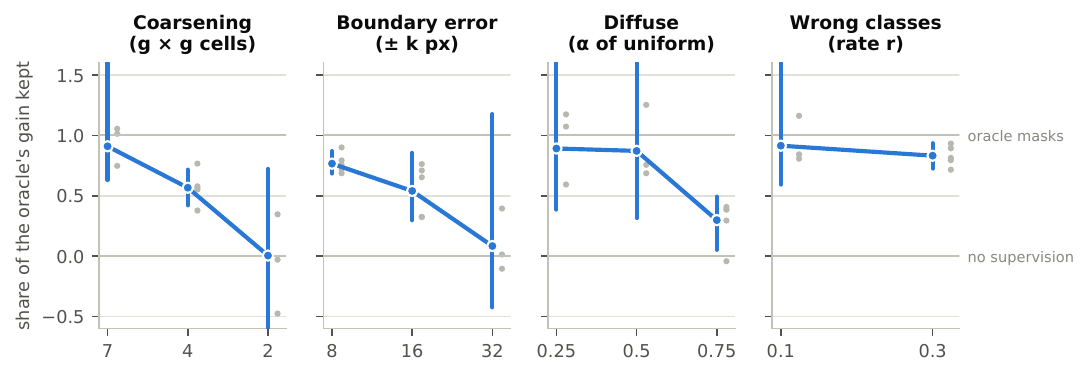}\\[1pt]
{\small (a)}
\end{minipage}\hfill
\begin{minipage}[b]{0.39\linewidth}
\centering
\includegraphics[width=\linewidth]{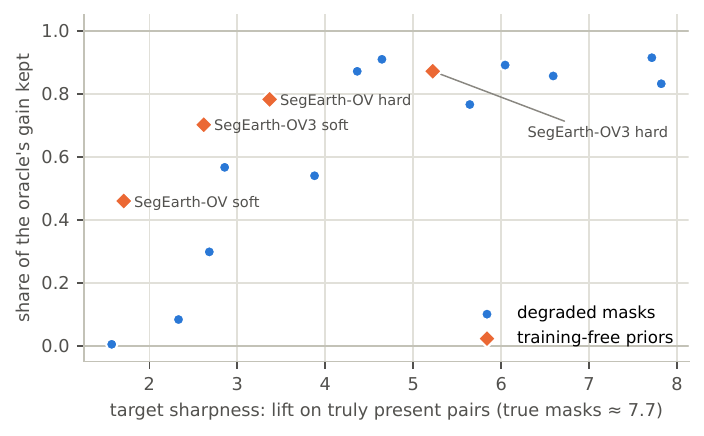}\\[1pt]
{\small (b)}
\end{minipage}
\caption{\textbf{What a prior needs.} (a) Degrading true masks on UCM: coarse or misplaced targets destroy the gain, while targets for wrong classes cost little. (b) The share of the gain kept rises with the targets' lift, how much more of each target falls on its class's true region than a uniform map would put there (on image--class pairs where the class is present); the real priors keep more than degraded masks of equal lift, and hard targets from both segmenters beat their soft scores. Analysis model of the oracle study.}
\label{fig:quality}
\end{figure*}

\begin{table}[t]
\centering
\small
\setlength{\tabcolsep}{3pt}
\begin{tabular}{lccccc}
\toprule
& & \multicolumn{4}{c}{Test AUPRC ($\times100$) $\uparrow$} \\
\cmidrule(lr){3-6}
& Prior & Prior & Late & Class & \\
& mIoU $\uparrow$ & alone & fusion & tokens & \ours \\
\midrule
UCM & 0.42 & 68.87 & 91.93 & 92.18 & \textbf{94.33} \\
Potsdam & 0.53 & 96.43 & 96.95 & 95.57 & \textbf{97.38} \\
FLAIR \#1$^\ast$ & 0.19 & 55.08 & 71.61 & 72.50 & \textbf{75.21} \\
COCO-Stuff & 0.24 & 51.16 & 53.28 & 49.07 & \textbf{60.23} \\
\bottomrule
\end{tabular}
\caption{\textbf{The prior as a classifier.} Test mIoU of the prior, and test AUPRC ($\times100$) of its presence scores alone, of late fusion with class tokens, of class tokens and of \ours, on the same images. $^\ast$The 2,000 FLAIR test patches covered by the prior.}
\label{tab:prior}
\end{table}

\subsection{How good must a prior be?}
\label{sec:quality}

To learn what a prior must get right, we degrade the true masks on UCM in four ways (\cref{fig:quality}a).
Coarse or misplaced targets destroy the gain: pooling the masks to $2\times2$ cells keeps none of it, and moving boundaries by 32 pixels keeps 8\%.
Wrong classes cost little: dropping each present class with probability 0.3 and adding each absent one with the same probability keeps 83\% of the gain, and choosing the supervised nodes from the model's own predictions keeps 86\%.
Across all degradations, the share of the gain kept rises with the targets' lift on truly present classes, and the real priors keep more than degraded masks of equal lift (\cref{fig:quality}b), presumably because their errors concern class membership and outlines rather than blur everywhere.
Hard targets have a higher lift than soft ones and keep more of the gain: 87\% against 70\% for SegEarth-OV3 and 78\% against 46\% for SegEarth-OV.

This explains why weak segmenters suffice.
As classifiers, the priors are poor on three datasets, with presence AUPRC of 51--69 (\cref{tab:prior}), but their hard targets point at the right places, with a lift of 5.2 to 8.2 on the training images.
FLAIR has the weakest prior (mIoU 0.19) and the smallest share of the oracle gain (0.67).
On Potsdam, whose six classes are easy for SAM~3, the prior alone classifies better than class tokens, yet \ours still outperforms both it and late fusion.

\paragraph{Cost.}
The prior is computed once per dataset, offline: at most 27.7 GPU-hours on RTX 4090s for all five datasets together, 14.7 of them for the 123k images of COCO-Stuff.
Grounding adds at most 1.6\% to the training time per epoch.
At inference, \ours is a plain class-token classifier, with the parameters and FLOPs of class tokens (85.9M and 40.5 GFLOPs per image on UCM); grounded Query2Label, which matches its accuracy, needs 238.6M and 67.5 GFLOPs.

%% file: sec/5_conclusion.tex
\section{Limitations and conclusion}
\label{sec:conclusion}
\paragraph{Limitations.}
Several limitations of our study persist. 
Grounding is only as good as the prior's sense of place. On FLAIR, whose classes include hard-to-prompt concepts such as \emph{pervious surface} and \emph{ligneous}, the prior has an mIoU of 0.19 and \ours keeps two thirds of the oracle gain.
The class names must be expressible as prompts, and prompts are a design choice that we fixed before computing any prior but did not tune.
The constraint layer makes predictions consistent but does not make them more accurate.
Our main experiments use one backbone at $224\times224$ pixels. Results on COCO-Stuff are therefore not comparable to standard COCO multi-label benchmarks, which use 80 classes, larger images and full labels. Beyond the main setting, grounding also improves a DINO ViT-B/16 backbone, by 2.8 and 2.0 points on UCM and Potsdam, and its gain over class tokens grows as labels become scarcer, from about 0.3 points with every image labeled to 3.7 and 2.4 points with 5\% (supplementary material).
\paragraph{Conclusion.}
In transformer-based methods, class tokens and label queries are meant to let each class look at its own evidence.
However, when trained with relatively few image-level labels, class tokens tend to share one attention map. Even the label queries share it in part.
We propose a new method, using free, noisy maps of where classes are, taken from a training-free segmenter and used only during training, to fix this. In \ours each token's attention follows its class, accuracy improves on aerial and natural images alike, and inference is unchanged.
What the prior has to get right is where classes are, not which classes are present.
We will release our models and the code used to train \ours and conduct all the experiments upon acceptance of this article for publication.

%% file: sec/6_llm_statement.tex
\section*{LLM Usage Statement}
We used Claude (Anthropic), through its chat application and the Claude Code agent, in both the research and the writing.
\emph{Research:} starting from the authors' initial idea, Claude helped shape the method, suggested datasets, and drafted the experimental protocol, which the authors fixed before the runs.
Under the authors' supervision, Claude Code implemented the training and evaluation code, the prior pipeline and the baselines, ran the experiments and compiled the result reports.
\emph{Writing:} Claude drafted the initial version of the manuscript from these reports, including the TikZ code of \cref{fig:method} and the tables, searched for and checked references, and suggested the method's name; the authors revised the text extensively.
The authors reviewed all code, results and text, made all decisions, and take full responsibility for the content of the paper.

%% file: sec/X_suppl.tex
\clearpage
\setcounter{page}{1}
\renewcommand{\thepage}{S\arabic{page}} %
\maketitlesupplementary

\setcounter{section}{0}
\setcounter{table}{0}
\setcounter{figure}{0}
\setcounter{equation}{0}
\renewcommand{\thesection}{\Alph{section}}
\renewcommand{\thetable}{S\arabic{table}}
\renewcommand{\thefigure}{S\arabic{figure}}
\renewcommand{\theequation}{S\arabic{equation}}
\renewcommand{\theHsection}{supp.\Alph{section}}
\renewcommand{\theHtable}{supp.\arabic{table}}
\renewcommand{\theHfigure}{supp.\arabic{figure}}
\renewcommand{\theHequation}{supp.\arabic{equation}}

\input{supp/0_overview}
\input{supp/a_implementation}
\input{supp/b_datasets}

\input{supp/c_prior}
\input{supp/d_baselines}
\input{supp/e_results}
\clearpage
\input{supp/f_attention}
\input{supp/g_degradation}
\input{supp/h_semloss}
\input{supp/i_compute}
\input{supp/j_assets}

%% file: supp/0_overview.tex
Here we provide the implementation details and results that did not fit in the paper. Tables, figures and equations in this supplemental are labeled starting with ''S''. The labels not containing the symbol refer to the main paper content. 
\Cref{sec:s_impl} provides details of the implementation, \cref{sec:s_data} the datasets and hierarchies, and \cref{sec:s_prior} the prior pipeline.
\Cref{sec:s_base} describes how the baselines and controls were ported to create a shared setup.
\Cref{sec:s_results} reports full results for the methods evaluated and paired differences between them. The section also provides results on the Wuhan Dense Labeling Dataset (WHDLD)~\cite{shao2020whdld}, whose labels are flat, the label-fraction sweep and the results of sensitivity analysis for the $\lambda$ parameter. Finally we report on experiments evaluating the use of a second backbone, a third grounded architecture and the COCO-Stuff convergence check.
\Cref{sec:s_attention} documents our collapse probes and shows all of the attention examples. \cref{sec:s_degradation} describes the mask degradation experiments and \cref{sec:s_semloss} the early experiments using semantic loss.
\Cref{sec:s_compute,sec:s_assets} list the computational costs and the assets used.

We keep the paper's nomenclature throughout this supplemental material, with one exception.
\ours still refers to class tokens with grounding and the constraint layer. The \emph{oracle} is \ours grounded on true masks instead of the prior. \emph{Class tokens} is the same model without grounding and without the constraint layer.
Early studies that were run before the final method was fixed (\cref{sec:s_attention,sec:s_degradation,sec:s_semloss}, and the soft and hard priors of \cref{sec:s_prior}) use a variant of the HELM-style baseline that we now refer to as HELM-style$^*$. HELM-style$^*$ differs from the HELM-style (\cref{sec:s_base}) in the fact that it has one linear head per token, instead of HELM's mean-pooled head, so that each node's score is read from its own token.
HELM-style$^*$ is the model of the paper's oracle study (\cref{tab:where}), and was called the analysis model in \cref{fig:quality}, as we it was the early variant used in our analysis of attention allocation. We will make the naming consistent in the camera-ready.

%% file: supp/a_implementation.tex
\section{Implementation details}
\label{sec:s_impl}

\paragraph{Backbone and tokens.}
The backbone we use is the timm library \texttt{vit\_base\_patch16\_224}, a ViT-B/16 with AugReg weights~\cite{steiner2022augreg}, with a $224\times224$ pixels input.
The class tokens replace the backbone's class token, and the backbone has no register tokens, so the encoder processes $M+P$ tokens. The $M$ class tokens are followed by the 196 patch tokens yielding a total of 226 tokens on UCM, 202 on WHDLD, 204 on Potsdam, 220 on FLAIR \#1 and 394 on COCO-Stuff.
The class tokens and their position embeddings are initialised as described in \cref{sec:tokens} ($\sigma=0.02$).
Each node in a hierarchy has its own linear head on its token's output after the last block.
The attention $a_n$ that grounding supervises and that we measure is the last block's: the row of token $n$, averaged over the 12 heads, restricted to the 196 patch columns and renormalised to sum to one.

\paragraph{Losses.}
The training loss is $\Lsup+\Lssl+\lambda\Lgr$ (\cref{eq:total}) with $\lambda=0.3$.
With the constraint layer, $\Lsup$ is C-HMCNN's MCLoss~\cite{giunchiglia2020chmcnn} on the labeled images. Without it, it becomes binary cross-entropy over the nodes.
$\lambda$ was chosen on UCM validation images by varying it between 0.1 and 1.0, in a one-seed pilot with HELM-style$^*$ grounded on true masks. \cref{tab:lambda} shows that 0.1 and 1.0 give the same accuracy.
The supervised and grounding losses read an un-augmented view of the image resized to $224\times224$.

\paragraph{Build Your Own Latent.}
We used the same setup of Build Your Own Latent (BYOL)~\cite{grill2020byol} for all methods evaluated (\cref{tab:byol}).
It represents the mean of the 196 final-layer patch tokens after the last layer normalization (LayerNorm) and the class tokens are not pooled.
Two augmented views are read for every training image, labeled or not. Validation or test images are excluded.

\begin{table}[t]
\centering\small
\caption{\textbf{BYOL and its views.} Augmentations in the order applied. Where the two views differ, the values are given as view~1 / view~2.}
\label{tab:byol}
\resizebox{\columnwidth}{!}{%
\begin{tabular}{ll}
\toprule
Setting & Value \\
\midrule
Representation & mean of the 196 patch tokens after the last LayerNorm \\
Projector & $768\to4096\to256$ (Linear, BatchNorm, ReLU, Linear) \\
Predictor & $256\to4096\to256$ (same form) \\
Target network & EMA of encoder and projector, momentum 0.996, every step \\
Loss & symmetric $2-2\cos(\text{prediction},\text{target})$, weight 1 \\
\midrule
Random resized crop & 224\,px, scale 0.2--1, bicubic \\
Horizontal flip & $p=0.5$ \\
Colour jitter & brightness 0.4, contrast 0.4, saturation 0.2, hue 0.1; $p=0.8$ \\
Grayscale & $p=0.2$ \\
Gaussian blur & radius 0.1--2\,px; $p=1.0$ / $0.1$ \\
Solarize & threshold 128; $p=0$ / $0.2$ \\
Normalise & ImageNet mean and standard deviation \\
\bottomrule
\end{tabular}}
\end{table}

\paragraph{Optimisation and protocol.}
All methods use AdamW (with a weight decay of $10^{-2}$), a learning rate of $10^{-4}$ with a cosine schedule, batch size 16 and bfloat16 autocast mode in training. Evaluation runs in full precision.
At 10\% labels a batch holds about 1.6 labeled images.
Training lasts 100 epochs on UCM, Potsdam and WHDLD, 15 on FLAIR \#1 and 10 on COCO-Stuff (\cref{sec:s_convergence} provides details of how we checked that the model converges on this dataset).
Validation AUPRC is logged every 5 epochs for monitoring only: every model is tested once, after its last epoch.
The labeled subset is drawn once per seed and shared by all methods, and the seed also fixes the initialisation of every randomly initialised part (heads, BYOL branch, decoders) and the data order.
Query2Label is the one exception to the shared recipe (\cref{sec:s_base}).

\paragraph{Metrics.}
AUPRC is the macro average over the hierarchy's nodes.
On FLAIR \#1 and COCO-Stuff we also report it without the rare nodes (fewer than 10 test positives) and, on COCO-Stuff, over the 80 thing leaves.
Hierarchy violations are the share of test images in which a child is predicted present ($p\geq0.5$) with a higher probability than its parent. The constraint layer makes it zero by construction.
Mask lift and map similarity are defined in \cref{sec:setup} and computed on the leaf tokens. The patch share is the share of a token's last-block attention that goes to patch tokens rather than to other tokens, before renormalisation.
On COCO-Stuff the attention metrics use a fixed random subset of 2,000 of the 5,000 test images. The label metrics us all test images.
Paired differences are means of per-seed differences with 95\% $t$ intervals ($n-1$ degrees of freedom). Ratios come with Fieller intervals~\cite{fieller1954}.

\paragraph{Hardware and determinism.}
Each dataset's runs share one GPU type: RTX 4090 for UCM, Potsdam, COCO-Stuff and WHDLD, and B200 for FLAIR \#1 (PyTorch 2.7.1 with CUDA 12.8, against CUDA 11.8 on the RTX 4090s; on a B200 the first training losses differ from the RTX 4090 values by at most 0.7\%, so FLAIR \#1 is compared only within itself).
On a single GPU type, re-running a configuration reproduces it bit for bit, which we checked for UCM, Potsdam, FLAIR \#1 and WHDLD runs.
COCO-Stuff is the exception: PyTorch's default flash-attention kernel gives bit-identical gradients at UCM's 226 and Potsdam's 204 tokens (5 of 5 repeats) but not at COCO-Stuff's 394 (0 of 5), while the math kernel is deterministic for every length.
A re-run of COCO-Stuff seed 0 of \ours gives test AUPRC 60.08 against 60.74, about the width of the seed-to-seed spread (s.d.\ 0.40).
The COCO-Stuff rows added after the main tables (shuffled prior, grounded Query2Label, CAP with its own views) are compared with the earlier runs.
No run diverged.

%% file: supp/b_datasets.tex
\section{Datasets and hierarchies}
\label{sec:s_data}

\Cref{tab:datasets} summarises the datasets used in our study.
All images were resized to $224\times224$ for the network. UCM from the original $256\times256$ images, Potsdam and COCO-Stuff from $256\times256$ caches. COCO-Stuff's was kept at JPEG quality 95, with grayscale images converted to RGB.

\begin{table*}[t]
\centering\small
\caption{\textbf{Datasets.} Images for training, validation and test, images labeled at 10\% and the nodes and leaves of the hierarchy.}
\label{tab:datasets}
\begin{tabular}{lcccc}
\toprule
Dataset & Image size & Train / val / test & Labeled & Nodes / leaves \\
\midrule
UCM & $256^2$, 0.3\,m & 1,500 / 167 / 433 & 150 & 30 / 17 \\
Potsdam & $600^2$, 5\,cm & 2,100 / 300 / 1,400 & 210 & 8 / 6 \\
FLAIR \#1 & $512^2$, 0.2\,m & 47,712 / 14,000 / 15,700 & 4,771 & 24 / 18 \\
COCO-Stuff & varies & 113,287 / 5,000 / 5,000 & 11,328 & 198 / 171 \\
WHDLD & $256^2$ & 3,557 / 395 / 988 & 356 & 6 / 6 (flat) \\
\bottomrule
\end{tabular}
\end{table*}

\paragraph{Data splits.}
UCM uses a fixed random split.
For WHDLD we applied the same protocol, as for UCM and created a random 80/20 split of its 4,940 tiles, resulting in 3,952 training and 988 test tiles, with a random 10\% of the former (395) held out for validation.
On every dataset, the labeled 10\% was drawn from the training images once per seed.
WHDLD's image labels are the authors' six multi-labels. Its pixel masks only localise.
On Potsdam, tiles 2\_10, 3\_10 and 7\_12 of the official training set were held out for validation. The label file of tile 4\_12 is blended with the photograph. However, snapping it to the nearest palette colour recovers classes that match the image, so the tile was kept in training.
For FLAIR \#1 we kept the official test split and held out D004, D014, D029, D031, D058, D066, D067 and D077 for validation.
On COCO-Stuff, validation was done on fixed randomly selected 5,000 of the train2017 images and val2017 was used for testing.

\paragraph{Labels from masks.}
On Potsdam, FLAIR \#1 and COCO-Stuff we considered that a class is present in a patch, if it covers at least half a patch ($0.5/196$ of the image) at native resolution. For UCM and WHDLD we used their published multi-labels.
The oracle's targets use the same cut on every dataset. A node is supervised if it is labeled as present and its true mask covers at least half a patch.
Compared with counting any pixel, this removes between 0.4\% (impervious surfaces) and 13.9\% (clutter) of the test labels per Potsdam leaf, and 11.0--11.8\% of the (image, leaf) labels of COCO-Stuff, where small things lose the most, such as sports balls (75\% of their training labels) and clothes (36\%).
On FLAIR \#1 two nodes are rare in the test set: \emph{mixed} (8 positives) and \emph{snow} (none).

\paragraph{Hierarchies.}
\Cref{fig:hier_ucm,fig:hier_potsdam,fig:hier_flair} show the hierarchies of UCM, Potsdam and FLAIR \#1, respectively.
For COCO-Stuff we used its 27 supercategories over the 171 classes.
UCM's tree follows the three-level CORINE nomenclature~\cite{kosztra2017corine} from which UCM's hierarchical labels were built: 4 roots, 9 middle nodes and 17 leaves, all leaves at depth 3 (\cref{fig:hier_ucm}).

\input{fig/hierarchies}

%% file: fig/hierarchies.tex
\forestset{
  hier/.style={
    for tree={
      grow'=0, anchor=west, child anchor=west, parent anchor=east,
      font=\scriptsize, align=left, inner xsep=1pt, inner ysep=0.6pt,
      s sep=0.5pt, l sep=8pt, edge={draw=black!45, line width=0.4pt},
      if n children=0{}{font=\scriptsize\bfseries},
    },
    forked edges,
  },
  hroot/.style={font=\scriptsize\itshape},
}

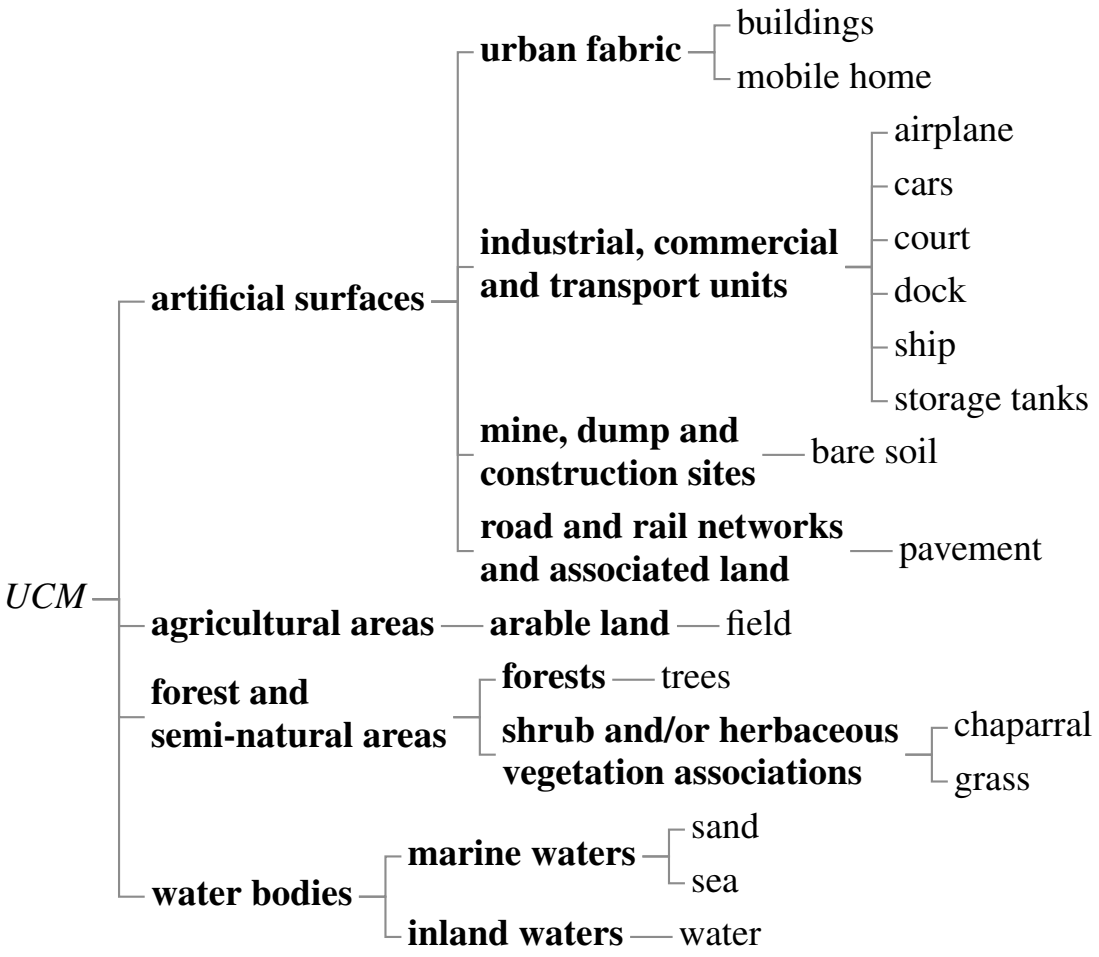
\begin{figure}[t]
\centering
\begin{forest} hier
[UCM, hroot
  [artificial surfaces
    [urban fabric [buildings] [mobile home]]
    [{industrial, commercial\\and transport units} [airplane] [cars] [court] [dock] [ship] [storage tanks]]
    [{mine, dump and\\construction sites} [bare soil]]
    [road and rail networks\\and associated land [pavement]]
  ]
  [agricultural areas
    [arable land [field]]
  ]
  [forest and\\semi-natural areas
    [forests [trees]]
    [shrub and/or herbaceous\\vegetation associations [chaparral] [grass]]
  ]
  [water bodies
    [marine waters [sand] [sea]]
    [inland waters [water]]
  ]
]
\end{forest}
\caption{\textbf{UCM hierarchy}: the three-level CORINE tree, 30 nodes. Internal nodes are in bold. Every node has its own class token.}
\label{fig:hier_ucm}
\end{figure}

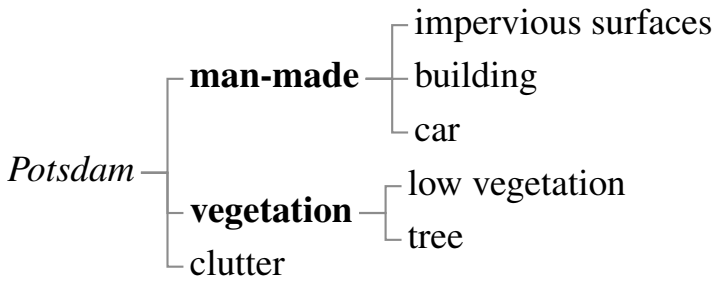
\begin{figure}[t]
\centering
\begin{forest} hier
[Potsdam, hroot
  [man-made [impervious surfaces] [building] [car]]
  [vegetation [low vegetation] [tree]]
  [clutter]
]
\end{forest}
\caption{\textbf{Potsdam hierarchy}, 8 nodes.}
\label{fig:hier_potsdam}
\end{figure}

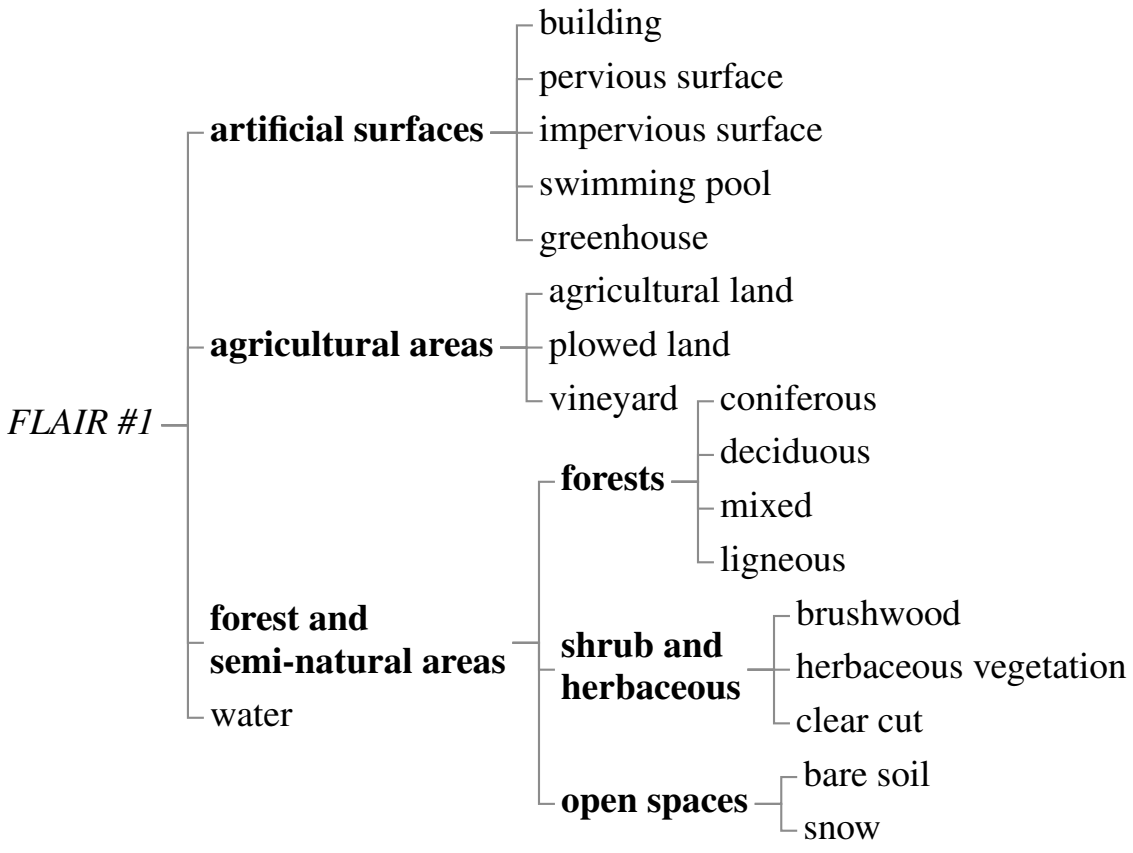
\begin{figure}[t]
\centering
\begin{forest} hier
[FLAIR \#1, hroot
  [artificial surfaces
    [building] [pervious surface] [impervious surface] [swimming pool] [greenhouse]
  ]
  [agricultural areas
    [agricultural land] [plowed land] [vineyard]
  ]
  [forest and\\semi-natural areas
    [forests [coniferous] [deciduous] [mixed] [ligneous]]
    [shrub and\\herbaceous [brushwood] [herbaceous vegetation] [clear cut]]
    [open spaces [bare soil] [snow]]
  ]
  [water]
]
\end{forest}
\caption{\textbf{FLAIR \#1 hierarchy}, 24 nodes.}
\label{fig:hier_flair}
\end{figure}

%% file: supp/c_prior.tex
\section{The prior pipeline}
\label{sec:s_prior}

\paragraph{Segmenters and the leakage rule.}
We considered two training-free open-vocabulary segmenters in terms of code availability, licence, weights and training data. A segmenter trained with labels from an evaluation dataset is excluded for that dataset (\cref{tab:segmenters}).
Thus, SegEarth-OV3 is allowed on the aerial datasets.
On COCO-Stuff we could not determine whether SAM~3 saw COCO annotations (it is trained on Visual Genome, whose images come from COCO, among 18 external sets), so we use SegEarth-OV for COCO-Stuff.
Neither model is trained or tuned on our data.

\begin{table*}[t]
\centering\small
\caption{\textbf{The two segmentation models we use.}}
\label{tab:segmenters}
\begin{tabular}{lll}
\toprule
 & SegEarth-OV~\cite{li2025segearthov} & SegEarth-OV3~\cite{li2025segearthov3} \\
\midrule
Model & CLIP ViT-B/16 + SimFeatUp & SAM~3~\cite{carion2025sam3} (841M), training-free \\
Trained on & CLIP pairs; upsampler on & 5.4B MetaCLIP pairs, SA-Co, SA-1B, \\
 & 16k Million-AID images, no labels & 18 external sets incl.\ Visual Genome \\
Aerial datasets & allowed & allowed (used) \\
COCO-Stuff & allowed (used) & could not be determined \\
\bottomrule
\end{tabular}
\end{table*}

\paragraph{Implementation details.}
We re-implemented both segmenters without using the mmcv and mmsegmentation libraries.
Our SegEarth-OV upsampler, however, reproduces the official outputs exactly with the official weights.
On FLAIR \#1 all text queries of an image go through one batched SAM~3 pass. On Potsdam this agrees with one pass per query on 99.5--99.8\% of pixels.
To speed things up, on COCO-Stuff the upsampler was run through torch.compile. On 12 test images the output was not affected by this and the class probabilities differ by at most $2.4\times10^{-7}$.
The prompts we used name the leaves, with a few synonyms in SegEarth-OV's style, resulting in: 32 queries for UCM's 17 leaves, 8 for Potsdam's 6, 29 for FLAIR's 18, 13 for WHDLD's 6 and one per class for COCO-Stuff's 171.
Only leaves are prompted. A node's coverage is the sum of its leaves'.
Each list was written to a file before its prior was computed and never changed, and nothing was tuned on images (\cref{tab:prompts}).
SegEarth-OV3 scores a leaf by the maximum over its queries. SegEarth-OV averages each query over its 80 ImageNet templates.
COCO-Stuff's queries follow a mechanical rule without synonyms: thing names are used as written, ``X-other'' and ``X-stuff'' become ``X'', any other stuff name ``X-Y'' becomes ``Y X''. Closed compounds are split, with one exception - window-blind becomes ``window blind''.
The 31 queries that differ from the class names are: building, ceiling, tile ceiling, desk, door, marble floor, floor, stone floor, tile floor, wood floor, food, furniture, ground, mirror, plant, playing field, sky, solid, structural, textile, brick wall, concrete wall, wall, panel wall, stone wall, tile wall, wood wall, water, water drops, window blind and window.

\begin{table*}[t]
\centering\small
\caption{\textbf{Prompts} of SegEarth-OV3: the text queries of each leaf, separated by commas, with leaves separated by dots. Potsdam's synonyms come from SegEarth-OV3's own Potsdam class table. FLAIR \#1's class \emph{other} is ignored and has no prompt.}
\label{tab:prompts}
\begin{tabular}{lp{0.84\textwidth}}
\toprule
UCM & airplane, aircraft $\cdot$ bare soil, barren land $\cdot$ building, roof $\cdot$ car $\cdot$ chaparral, shrubland $\cdot$ court, tennis court $\cdot$ dock, pier $\cdot$ field, farmland $\cdot$ grass, lawn $\cdot$ mobile home $\cdot$ road, pavement, parking lot $\cdot$ sand, beach $\cdot$ sea, ocean $\cdot$ ship, boat $\cdot$ storage tank $\cdot$ tree $\cdot$ water, river, lake \\
Potsdam & impervious surfaces, road $\cdot$ building $\cdot$ car $\cdot$ low vegetation, grass $\cdot$ tree $\cdot$ clutter \\
FLAIR \#1 & building, roof $\cdot$ pervious surface, gravel $\cdot$ impervious surface, road $\cdot$ bare soil, barren land $\cdot$ water, river $\cdot$ coniferous forest, conifer tree $\cdot$ deciduous forest, deciduous tree $\cdot$ brushwood, shrubland $\cdot$ vineyard $\cdot$ herbaceous vegetation, grass $\cdot$ agricultural land, farmland $\cdot$ plowed land, plowed field $\cdot$ swimming pool $\cdot$ snow $\cdot$ clear cut $\cdot$ mixed forest $\cdot$ ligneous vegetation $\cdot$ greenhouse \\
WHDLD & building, roof $\cdot$ road $\cdot$ pavement, parking lot $\cdot$ vegetation, tree, grass $\cdot$ bare soil, barren land $\cdot$ water, river, lake \\
\bottomrule
\end{tabular}
\end{table*}

\paragraph{Targets and class presence.}
The segmenter runs on each training image and assigns every pixel to its highest-scoring leaf (hard targets).
For each node and patch, the coverage is the fraction of the patch's pixels assigned to the node's leaves, on the image resized as the network sees it. A parent covers the union of its children.
On labeled images, the supervised nodes are the true positives to which the prior assigns at least one pixel. 

On unlabeled images, the supervised nodes are the nodes whose presence reaches $\tau$.
A node's presence is the share of the image's pixels that the hard map gives it, the mean of its coverage over the $14\times14$ patches.
$\tau$ is chosen once per dataset on validation images only and shared by all seeds and by the pseudo-label control. It is the value, among 80 on a geometric grid from $10^{-4}$ to 0.5, that maximises micro-F1 of (presence $\geq\tau$) against the image labels over all (validation image, node) pairs, with ties to the larger value (\cref{tab:prior_quality}).
The half-patch threshold used when real labels are know (\cref{sec:s_data}) does not filter these targets.
On a labeled image the smallest supervised coverage is one pixel, $1/256$ of a patch. On an unlabeled image the cut-off is $196\tau$ patches, above half a patch on UCM, FLAIR \#1 and COCO-Stuff and below it on Potsdam and WHDLD.
In \ours's seed-0 target files, the supervised pairs with less than half a patch of prior coverage are 3.6\% (UCM), 6.2\% (Potsdam), 7.6\% (FLAIR \#1), 9.5\% (COCO-Stuff) and 7.9\% (WHDLD) of those on labeled images, and 1.6\% (Potsdam) and 7.9\% (WHDLD) of those on unlabeled images, with none on the other datasets.
Before any training run we required the prior's presence AUPRC to be at least 50 over all nodes. Every prior passed.
On FLAIR \#1 the prior was computed for the training and validation images and a fixed random 2,000 of the 15,700 test patches. Its test quality, and the prior-alone and late-fusion rows of \cref{tab:prior}, use those 2,000 patches.

\begin{table*}[t]
\centering\small
\caption{\textbf{Prior quality.} Test mIoU. AUPRC ($\times100$) of the prior's per-image presence over all nodes and over leaves; the presence threshold $\tau$ as a share of the image and in patches, with its validation micro-F1; and lift of the hard targets on truly present training pairs (range over seeds).}
\label{tab:prior_quality}
\begin{tabular}{llcccccc}
\toprule
Dataset & Prior & mIoU $\uparrow$ & Presence $\uparrow$ & $\tau$ (\%) & $\tau$ (patches) & F1 & Target lift $\uparrow$ \\
\midrule
UCM & SegEarth-OV3 & 0.424 & 68.9 / 67.4 & 0.926 & 1.81 & 0.767 & 5.20--5.24 \\
Potsdam & SegEarth-OV3 & 0.530 & 96.4 / 95.7 & 0.184 & 0.36 & 0.915 & 8.13--8.23 \\
FLAIR \#1 & SegEarth-OV3 & 0.191 & 55.1 / 47.9 & 0.351 & 0.69 & 0.681 & 6.04--6.08 \\
COCO-Stuff & SegEarth-OV & 0.236 & 51.2 / 47.9 & 1.768 & 3.47 & 0.567 & 6.42 \\
WHDLD & SegEarth-OV3 & 0.398 & 87.1 / 87.1 & 0.014 & 0.03 & 0.872 & 5.40--5.47 \\
\bottomrule
\end{tabular}
\end{table*}

\paragraph{Soft and hard targets.}
The soft version of a prior, defined as the segmenter's mean probability per patch, spreads mass over the whole image.
\Cref{tab:soft_hard} compares soft and hard targets of both of our segmenters on UCM with HELM-style$^*$.
Hard targets have about twice the lift of soft ones, keep more of the oracle gain for both segmenters, and are what we use in all experiments.
Between the two hard priors, we chose SegEarth-OV3 for the aerial datasets beacuse of the slightly higher validation AUPRC of the grounded model (94.93 against 94.55).

\begin{table*}[t]
\centering\small
\caption{\textbf{Soft and hard targets on UCM} (HELM-style$^*$, five seeds). Precision is the share of the supervised pairs on unlabeled training images that are truly present. Recall is the share of the oracle's pairs kept. Gain is the difference to HELM-style$^*$ without grounding ($\times100$, 95\% interval). Share of the oracle gain is shown with its Fieller interval.}
\label{tab:soft_hard}
\begin{tabular}{lccccc}
\toprule
Prior & Presence $\uparrow$ & Prec.\ / rec. & Target lift $\uparrow$ & Gain $\uparrow$ & Share $\uparrow$ \\
\midrule
SegEarth-OV, soft & 74.8 & 0.70 / 0.72 & 1.71 & +1.3 [0.7, 1.9] & 0.46 [0.25, 0.67] \\
SegEarth-OV, hard & 77.1 & 0.68 / 0.86 & 3.37 & +2.2 [2.0, 2.4] & 0.78 [0.68, 0.94] \\
SegEarth-OV3, soft & 66.2 & 0.60 / 0.77 & 2.62 & +2.0 [1.3, 2.7] & 0.70 [0.40, 1.12] \\
SegEarth-OV3, hard & 67.4 & 0.70 / 0.85 & 5.22 & +2.5 [2.0, 2.9] & 0.87 [0.65, 1.20] \\
\bottomrule
\end{tabular}
\end{table*}

\paragraph{Cost.}
\Cref{tab:prior_cost} gives the cost of computing the priors, once per dataset and before any training.
Most shards (chunks of images) ran next to training jobs on the same GPU, so the GPU-hours are upper bounds.

\begin{table*}[t]
\centering\small
\caption{\textbf{Cost of the priors} on RTX 4090 GPUs. Per-image times are not comparable across rows. UCM, Potsdam and WHDLD ran one SAM~3 pass per query, FLAIR \#1 one batched pass per image, COCO-Stuff a CLIP-based model.}
\label{tab:prior_cost}
\begin{tabular}{lcccc}
\toprule
Dataset & Classes / queries & Images & GPU-hours & s / image \\
\midrule
UCM & 17 / 32 & 2,100 & 2.41 & 4.12 \\
Potsdam & 6 / 8 & 3,800 & 1.23 & 1.16 \\
FLAIR \#1 & 18 / 29 & 63,712 & 6.78 & 0.38 \\
COCO-Stuff & 171 / 171 & 123,287 & 14.70 & 0.43 \\
WHDLD & 6 / 13 & 4,940 & 2.55 & 1.86 \\
\midrule
All & & & 27.7 & \\
\bottomrule
\end{tabular}
\end{table*}

%% file: supp/d_baselines.tex
\section{Baselines and controls}
\label{sec:s_base}

All baselines are ported to the shared encoder, BYOL branch, labeled subsets and schedule, and keep one query, token or output per node of the hierarchy.

\paragraph{HELM-style.}
HELM-style is equivalent to using ungrounded class tokens with the graph branch of HELM~\cite{stoimchev2025helm} and its mean-pooled head over the tokens, without the constraint layer.

\paragraph{Query2Label.}
Query2Label and ML-Decoder keep the backbone's class token, so their encoder is a plain ViT-B/16 with 197 tokens. Nothing reads its output class token, since the label queries attend to the 196 patch tokens and BYOL pools them.
Query2Label~\cite{liu2021query2label} keeps its $1\times1$ input projection from 768 to 2,048 channels and its decoder of 152.7M parameters, with one label query per node, and is trained with the asymmetric loss~\cite{ridnik2021asl} averaged over the labeled entries (the original's global scaling factors are dropped).
Under the shared recipe, the randomly initialised decoder collapsed on COCO-Stuff to an output that ignores the image (test AUPRC 7.0--8.0 on three seeds, chance level). A linear warm-up of its learning rate over the first epoch only delayed the collapse to the second epoch, and on UCM the shared recipe broke the decoder down as well.
We therefore train the decoder at 0.3 times the shared learning rate, with that one-epoch warm-up, on every dataset. The encoder and the BYOL branch keep the shared rate.
The $\lambda$ parameter used was the larger of the two we tried (0.1 and 0.3).
The original recipe also warms up, at batch size 128 with every image labeled.

\paragraph{ML-Decoder.}
ML-Decoder~\cite{ridnik2023mldecoder} uses one group per node (full decoding), no encoder layer (6.1M parameters), the asymmetric loss as above, and the shared recipe.

\paragraph{Grounded decoders.}
Grounded Query2Label and grounded ML-Decoder supervise the cross-attention of their last decoder layer, averaged over heads, with the same targets, nodes and $\lambda=0.3$ as \ours (\cref{sec:q2l}). The supervised map is the one the attention module returns in training mode, after dropout.
Their recipes are otherwise unchanged.

\paragraph{Class-Aware Pseudo-labeling (CAP).}
CAP~\cite{xie2023cap} is applied to class tokens.
Its exponential moving average (EMA) teacher pseudo-labels a lightly augmented view of each unlabeled image (flip and resize), and every classification loss of the student reads a strong view (flip, resize, cutout with probability 0.5 and RandAugment). The BYOL branch keeps its own views and evaluation uses the plain image.
CAP's pseudo-label term has no tuned weight. We kept CAP's warm-up of 0.3 of the epochs and made three changes for the shared setup: the losses are normalised so that an unlabeled image weighs as much as a labeled one in mixed batches, as in CAP's summed loss; classes without labeled positives are guarded; and one AdamW optimiser with a cosine schedule trains everything, with the model of the last epoch evaluated.
An earlier port that read the plain view everywhere (CAP, plain view) is reported alongside.
\Cref{tab:cap} compares the two.
The views make no difference on UCM, Potsdam and FLAIR \#1.
On COCO-Stuff, with only 7 epochs after the warm-up, the strong view keeps CAP's loss high and its pseudo-labels lose precision, and validation AUPRC falls from 43.3 after 5 epochs to 34.0 after 10. The only code difference between the two variants is the two transforms (cutout with probability 0.5 and RandAugment).
\ours is above both variants on every dataset (\cref{tab:paired_all}).

\begin{table*}[t]
\centering\small
\caption{\textbf{CAP with its own views and with the plain view.} Test AUPRC ($\times100$, mean\,$\pm$\,s.d.; three random seeds on FLAIR \#1 and COCO-Stuff, five on the rest). Validation AUPRC is reported at its best evaluation and at the last epoch. After the warm-up, the precision of CAP's positive pseudo-labels against the true labels of the unlabeled images, and CAP's loss, are shown for the first and the last pseudo-labelled epoch (means over seeds).}
\label{tab:cap}
\begin{tabular}{llcccccc}
\toprule
Dataset & Variant & Warm-up / epochs & Test AUPRC $\uparrow$ & Val.\ best & Val.\ last & Pseudo-label precision & CAP loss \\
\midrule
UCM & own views & 30 / 100 & 85.47\spm{1.78} & 92.1 & 86.3 & 0.840 $\to$ 0.842 & 0.593 $\to$ 0.013 \\
 & plain view & 30 / 100 & 85.73\spm{2.79} & 91.8 & 86.2 & 0.850 $\to$ 0.851 & 0.476 $\to$ 0.000 \\
Potsdam & own views & 30 / 100 & 95.53\spm{0.42} & 93.7 & 92.1 & 0.933 $\to$ 0.936 & 1.092 $\to$ 0.058 \\
 & plain view & 30 / 100 & 95.83\spm{0.25} & 93.5 & 92.6 & 0.939 $\to$ 0.940 & 0.972 $\to$ 0.000 \\
FLAIR \#1 & own views & 5 / 15 & 68.75\spm{1.01} & 72.8 & 72.8 & 0.883 $\to$ 0.889 & 0.460 $\to$ 0.175 \\
 & plain view & 5 / 15 & 68.64\spm{0.25} & 72.4 & 72.0 & 0.885 $\to$ 0.888 & 0.325 $\to$ 0.001 \\
COCO-Stuff & own views & 3 / 10 & 34.06\spm{6.95} & 43.3 & 34.0 & 0.619 $\to$ 0.566 & 0.220 $\to$ 0.154 \\
 & plain view & 3 / 10 & 47.13\spm{2.20} & 47.6 & 46.8 & 0.637 $\to$ 0.651 & 0.147 $\to$ 0.023 \\
\bottomrule
\end{tabular}
\end{table*}

\paragraph{Pseudo-labels.}
This control corresponds to the approach of using class tokens with the constraint layer plus MCLoss on each batch's unlabeled images, with binary targets. As before, a node is positive when its prior presence reaches $\tau$, so it supervises the same pairs as \ours.
The MCLoss term's weight was set to $\lambda_{\text{pl}}=0.3$, while the labeled loss and BYOL kept the weight 1 and no attention was supervised.
We used the same prior and nodes as \ours but none of the locations.
On UCM, FLAIR \#1 and WHDLD the control overfits the pseudo-labels. Its validation AUPRC peaks after 5 epochs and falls by 5--13 points by the last epoch (\cref{tab:pl}).
Because every method is tested at its last epoch, its test numbers show that fall. Reported at its best validation epoch, it would still be below \ours on every dataset, judging by validation AUPRC.

\begin{table}[t]
\centering\small
\caption{\textbf{Pseudo-labels over training.} Validation AUPRC ($\times100$, mean over seeds) at its peak and at the last epoch, \ours's at the last epoch, and the pseudo-label control's test AUPRC.}
\label{tab:pl}
\resizebox{\columnwidth}{!}{%
\begin{tabular}{lcccc}
\toprule
Dataset & Val.\ peak (epoch) & Val.\ last & \ours val.\ last & Test \\
\midrule
UCM & 88.9 (5) & 75.7 & 94.5 & 76.77\spm{0.80} \\
Potsdam & 93.4 (5) & 93.2 & 95.4 & 96.21\spm{0.34} \\
FLAIR \#1 & 69.6 (5) & 61.0 & 74.9 & 59.81\spm{0.41} \\
COCO-Stuff & 53.0 (5) & 51.8 & 60.3 & 51.70\spm{1.86} \\
WHDLD & 96.0 (5) & 91.3 & 97.2 & 90.45\spm{0.80} \\
\bottomrule
\end{tabular}}
\end{table}

\paragraph{Late fusion and prior alone.}
Late fusion averages, per seed, the class-token model's test probabilities with the prior's presence scores. The prior alone uses the presence scores as a classifier.
Neither needs training.

\paragraph{Shuffled prior.}
Here every supervised (image, node) pair of \ours takes the prior's map of the same node from another training image whose prior supervises that node, drawn at random per seed.
The supervised tokens, the number of targets and their kind stay as in \ours. Only their location in the image is lost.
On UCM, one pair per seed, out of about 14,500, has no donor false location (the node \emph{mobile home} is supervised on a single training image) and keeps its own target, which can only bring the shuffled prior closer to \ours. On the other datasets every pair has a donor.

%% file: supp/e_results.tex
\section{Additional results}
\label{sec:s_results}

\subsection{Full results}
\Cref{tab:full_ucm,tab:full_potsdam,tab:full_flair,tab:full_coco} report results obtained for every method evaluated, using all metrics. \cref{tab:paired_all} shows the paired (per random seed) differences for all methods.
The secondary metrics agree with AUPRC.
On every dataset the lowest ranking loss apart from the oracle's belongs to a grounded class-token model (\ours, or \ours without the constraint layer). On COCO-Stuff ML-Decoder ties \ours (3.58).
Without the rare nodes, and over COCO-Stuff's thing classes, the ordering of the methods is unchanged.
The constraint layer removes every hierarchy violation. Without it, violations reach 18.5\% of COCO-Stuff images for class tokens and 15.2\% even with grounding.
Grounded Query2Label was first run on another GPU type than Query2Label (RTX PRO 6000) and grounding improved it by 3.15 [2.10, 4.21] on UCM and 2.00 [1.81, 2.18] on Potsdam. The subsequent re-runs on GPUs reported for Query2Label in \cref{tab:where} achieved 2.93 and 1.98.

\input{supp/tables_full}
\input{supp/tables_paired}

\subsection{Wuhan Dense Labeling Dataset}
\label{sec:s_whdld}
The Wuhan Dense Labeling Dataset (WHDLD)~\cite{shao2020whdld} has six flat classes, so the constraint layer cannot be used and \ours defaults to using class tokens with grounding.
A single tile carries 4.6 of the 6 classes on average, which puts AUPRC near its ceiling.
We ran \ours, the oracle, class tokens, pseudo-labels and the HELM-style model, five seeds each, on RTX 4090 GPUs (\cref{tab:whdld}).
Grounding improves class tokens by 2.21 [1.92, 2.51] points and keeps 88\% of the oracle gain (Fieller interval [0.80, 0.97]). \ours also ranks above pseudo-labels (+6.02 [5.33, 6.70]) and the HELM-style model (+1.90 [1.81, 1.99]).
As on the other datasets, late fusion (93.88\spm{0.84}) and the prior alone (87.11) are below \ours.

\begin{table*}[t]
\centering\small
\caption{\textbf{Wuhan Dense Labeling Dataset results} (100 epochs, five seeds). Test AUPRC and ranking loss ($\times100$), mask lift and map similarity. With flat labels there are no hierarchy violations.}
\label{tab:whdld}
\resizebox{\columnwidth}{!}{%
\begin{tabular}{lcccc}
\toprule
Method & AUPRC $\uparrow$ & Rank.\ loss $\downarrow$ & Lift $\uparrow$ & Similarity $\downarrow$ \\
\midrule
\textbf{\ours} & 96.47\spm{0.43} & 5.59\spm{0.61} & 5.55\spm{0.03} & 0.14\spm{0.00} \\
\textcolor{gray}{Oracle} & \textcolor{gray}{96.79\spm{0.45}} & \textcolor{gray}{5.09\spm{0.65}} & \textcolor{gray}{6.83\spm{0.08}} & \textcolor{gray}{0.15\spm{0.00}} \\
\midrule
Class tokens & 94.26\spm{0.26} & 8.52\spm{0.46} & 1.22\spm{0.19} & 1.00\spm{0.00} \\
Pseudo-labels & 90.45\spm{0.80} & 22.42\spm{2.07} & 1.57\spm{0.31} & 1.00\spm{0.00} \\
HELM-style & 94.57\spm{0.43} & 8.06\spm{0.56} & 1.34\spm{0.15} & 1.00\spm{0.00} \\
\bottomrule
\end{tabular}}
\end{table*}

\subsection{Using fewer and more labeled examples}
\label{sec:s_fractions}
\Cref{tab:fractions} repeats \ours and class tokens on UCM and Potsdam with 5\%, 20\% and 100\% of the training images labeled. Five random seeds are used for each experiment.
Each fraction draws its own labeled subsets and builds its own targets. At 100\% every supervised node comes from the true labels, and the BYOL branch always uses every training image.
The fewer the labels, we observe a larger gain of grounding. From 3.66 and 2.36 points at 5\% to 0.27 and 0.31 at 100\%.

\begin{table*}[t]
\centering\small
\caption{\textbf{Label fractions.} Test AUPRC ($\times100$, mean over five seeds) and the paired difference with its 95\% interval. 10\% is the setting of \cref{tab:main}.}
\label{tab:fractions}
\begin{tabular}{lcccccc}
\toprule
 & \multicolumn{3}{c}{UCM} & \multicolumn{3}{c}{Potsdam} \\
\cmidrule(lr){2-4}\cmidrule(lr){5-7}
Labeled & \ours & Class tok. & Difference & \ours & Class tok. & Difference \\
\midrule
5\% & 91.3 & 87.6 & +3.66 [2.27, 5.04] & 96.8 & 94.5 & +2.36 [1.53, 3.20] \\
10\% & 94.3 & 92.2 & +2.15 [0.86, 3.44] & 97.4 & 95.6 & +1.81 [1.41, 2.20] \\
20\% & 95.5 & 94.8 & +0.65 [$-$0.18, 1.48] & 97.5 & 96.4 & +1.17 [0.87, 1.47] \\
100\% & 97.7 & 97.4 & +0.27 [0.11, 0.43] & 98.2 & 97.9 & +0.31 [$-$0.04, 0.67] \\
\bottomrule
\end{tabular}
\end{table*}

\subsection{Sensitivity to $\lambda$}
\label{sec:s_lambda}
To evaluate the the sensitivity of the proposed approach to different values of $\lambda$ we tried changing the weight of the grounding loss from 0.3 to 0.1 and 1.0. This moves the test AUPRC by at most 0.5 points, with no 95\% confidence interval excluding zero, showing that the gain from grounding over using ungrounded class tokens is significant for every value of $\lambda$ (\cref{tab:lambda}) explored.
A larger weight, however, raises the lift slightly.

\begin{table*}[t]
\centering\small
\caption{\textbf{Weight of the grounding loss} (five seeds). Test AUPRC ($\times100$), lift, similarity, and paired differences to \ours with $\lambda=0.3$ and to class tokens.}
\label{tab:lambda}
\begin{tabular}{llccccc}
\toprule
Dataset & $\lambda$ & AUPRC $\uparrow$ & Lift & Sim. & $-$ \ours ($\lambda=0.3$) & $-$ class tokens \\
\midrule
UCM & 0.1 & 93.82\spm{0.62} & 5.19 & 0.16 & $-$0.5 [$-$1.5, 0.5] & +1.6 [0.6, 2.7] \\
 & 0.3 & 94.33\spm{0.91} & 5.55 & 0.14 & -- & +2.1 [0.9, 3.4] \\
 & 1.0 & 94.71\spm{0.28} & 5.84 & 0.14 & +0.4 [$-$0.6, 1.4] & +2.5 [2.2, 2.9] \\
Potsdam & 0.1 & 96.87\spm{0.45} & 7.78 & 0.11 & $-$0.5 [$-$1.2, 0.2] & +1.3 [0.9, 1.7] \\
 & 0.3 & 97.38\spm{0.28} & 8.34 & 0.09 & -- & +1.8 [1.4, 2.2] \\
 & 1.0 & 97.46\spm{0.24} & 8.69 & 0.10 & +0.1 [$-$0.5, 0.7] & +1.9 [1.4, 2.3] \\
\bottomrule
\end{tabular}
\end{table*}

\subsection{A second backbone and a third grounded architecture}
\label{sec:s_dino}
\Cref{tab:dino} shows the results of using the ungrounded class tokens and \ours, using an alternative, DINO ViT-B/16 (Caron et al., ICCV 2021) backbone, pretrained in a self-supervised manner (\texttt{vit\_base\_patch16\_224.dino}). The same $14\times14$ grid is used and the same targets. In \Cref{tab:dino} we also show result on grounding an additional approach (ML-Decoder), whose last cross-attention layer is  grounded in the same way as for Query2Label.
On DINO, the class tokens collapse as well (similarity 0.99--1.00), and grounding improves them by 2.8 points on UCM and 2.0 on Potsdam, as much as on the supervised backbone.
Grounding ML-Decoder improves it by 2.8 and 3.6 points and brings its lift to that of \ours.

\begin{table*}[t]
\centering\small
\caption{\textbf{DINO backbone and grounded ML-Decoder} (five seeds). Test AUPRC ($\times100$), lift, similarity and the difference to the same model without grounding (95\% interval).}
\label{tab:dino}
\begin{tabular}{llcccc}
\toprule
Dataset & Model & AUPRC $\uparrow$ & Lift & Sim. & Grounding gain \\
\midrule
UCM & Class tokens, DINO & 90.79\spm{1.55} & 1.34 & 0.99 & \\
 & \ours, DINO & 93.62\spm{0.56} & 5.71 & 0.13 & +2.8 [1.1, 4.6] \\
 & ML-Decoder & 91.98\spm{0.72} & 2.78 & 0.43 & \\
 & ML-Decoder, grounded & 94.80\spm{0.63} & 5.87 & 0.14 & +2.8 [2.2, 3.4] \\
\midrule
Potsdam & Class tokens, DINO & 94.99\spm{0.24} & 1.21 & 1.00 & \\
 & \ours, DINO & 96.95\spm{0.63} & 8.32 & 0.09 & +2.0 [1.2, 2.7] \\
 & ML-Decoder & 92.78\spm{2.02} & 3.52 & 0.43 & \\
 & ML-Decoder, grounded & 96.37\spm{1.11} & 8.39 & 0.10 & +3.6 [1.5, 5.6] \\
\bottomrule
\end{tabular}
\end{table*}

\subsection{COCO-Stuff convergence check}
\label{sec:s_convergence}
We trained on COCO-Stuff for 10 epochs, raising the question if this is enough for convergence. 
To determined if the longer training would significantly affect our findings, we evaluated what happens when training for twice as long (20 epochs). Before extending the training, we set a simple rule. If the gain of \ours over class tokens after 20 epochs is at least half of the gain after 10 epochs, the 10-epoch tables should be reported.
On seeds 0--2 the gain is 9.64 [5.48, 13.81] points after 20 epochs against 10.02 [2.00, 18.05] after 10, we report results on 10 epochs (\cref{tab:convergence}).
Both models score slightly lower after 20 epochs than after 10, so the longer schedule overfits both a little.

\begin{table*}[t]
\centering\small
\caption{\textbf{COCO-Stuff after 10 and 20 epochs} (seeds 0--2). Test AUPRC ($\times100$) and the gain of \ours over class tokens with its 95\% confidence interval.}
\label{tab:convergence}
\begin{tabular}{lccc}
\toprule
Epochs & Class tokens & \ours & Gain \\
\midrule
10 & 50.32 & 60.35 & +10.02 [2.00, 18.05] \\
20 & 48.69 & 58.33 & +9.64 [5.48, 13.81] \\
\bottomrule
\end{tabular}
\end{table*}

%% file: supp/tables_full.tex
\begin{table*}[t]
\centering\small
\caption{\textbf{UCM (100 epochs): all methods and metrics.} Test metrics, mean\,$\pm$\,s.d.\ over $n$ seeds. AUPRC and ranking loss $\times100$; hierarchy violations: share of test images with a child predicted present above its parent. Lift and similarity as in \cref{sec:setup}; patch share: the tokens' attention mass on patches rather than on other tokens (1 by construction for the label-query decoders). Rows marked -- were run after the main tables and logged AUPRC, lift and similarity only (means for lift and similarity).}
\label{tab:full_ucm}
\resizebox{\textwidth}{!}{%
\begin{tabular}{lccccccc}
\toprule
Method & $n$ & AUPRC $\uparrow$ & Rank.\ loss $\downarrow$ & Viol.\ (\%) $\downarrow$ & Lift $\uparrow$ & Similarity $\downarrow$ & Patch share \\
\midrule
\textbf{\ours} & 5 & 94.33\spm{0.91} & 1.72\spm{0.22} & 0.00\spm{0.00} & 5.55\spm{0.08} & 0.14\spm{0.01} & 0.64\spm{0.16} \\
\textcolor{gray}{\ours, true masks (oracle)} & \textcolor{gray}{5} & \textcolor{gray}{94.88\spm{0.87}} & \textcolor{gray}{1.65\spm{0.22}} & \textcolor{gray}{0.00\spm{0.00}} & \textcolor{gray}{5.92\spm{0.06}} & \textcolor{gray}{0.15\spm{0.00}} & \textcolor{gray}{0.70\spm{0.08}} \\
\midrule
Class tokens & 5 & 92.18\spm{0.32} & 2.76\spm{0.28} & 7.44\spm{1.20} & 1.16\spm{0.08} & 1.00\spm{0.00} & 0.96\spm{0.04} \\
Class tokens + C-HMCNN & 5 & 92.51\spm{0.49} & 2.79\spm{0.21} & 0.00\spm{0.00} & 1.15\spm{0.08} & 1.00\spm{0.00} & 0.92\spm{0.08} \\
\ours without constraint layer & 5 & 94.76\spm{0.53} & 1.68\spm{0.20} & 5.96\spm{0.89} & 5.61\spm{0.07} & 0.14\spm{0.00} & 0.70\spm{0.11} \\
\ours + graph branch & 5 & 94.71\spm{0.40} & 1.69\spm{0.10} & 0.00\spm{0.00} & 5.42\spm{0.11} & 0.14\spm{0.00} & 0.66\spm{0.10} \\
Pseudo-labels & 5 & 76.77\spm{0.80} & 7.13\spm{0.40} & 0.00\spm{0.00} & 1.46\spm{0.30} & 1.00\spm{0.00} & 0.93\spm{0.07} \\
\ours, shuffled prior & 5 & 91.51\spm{1.04} & -- & -- & 1.14 & 0.27 & -- \\
\midrule
HELM-style & 5 & 92.23\spm{1.47} & 2.61\spm{0.22} & 3.93\spm{1.44} & 1.16\spm{0.08} & 1.00\spm{0.00} & 0.96\spm{0.05} \\
Query2Label & 5 & 92.23\spm{0.63} & 3.85\spm{0.43} & 6.51\spm{0.89} & 2.70\spm{0.30} & 0.35\spm{0.06} & 1.00\spm{0.00} \\
Query2Label, grounded & 5 & 95.16\spm{0.70} & -- & -- & 5.88 & 0.14 & -- \\
ML-Decoder & 5 & 91.98\spm{0.72} & 4.12\spm{0.25} & 6.61\spm{2.13} & 2.78\spm{0.51} & 0.43\spm{0.06} & 1.00\spm{0.00} \\
CAP (own views) & 5 & 85.47\spm{1.78} & -- & -- & 1.12 & 1.00 & -- \\
CAP (plain view) & 5 & 85.73\spm{2.79} & 6.42\spm{1.66} & 19.54\spm{3.86} & 1.20\spm{0.16} & 1.00\spm{0.00} & 0.96\spm{0.05} \\
\bottomrule
\end{tabular}}
\end{table*}

\begin{table*}[t]
\centering\small
\caption{\textbf{Potsdam (100 epochs): all methods and metrics.} Test metrics, mean\,$\pm$\,s.d.\ over $n$ seeds. AUPRC and ranking loss $\times100$; hierarchy violations: share of test images with a child predicted present above its parent. Lift and similarity as in \cref{sec:setup}; patch share: the tokens' attention mass on patches rather than on other tokens (1 by construction for the label-query decoders). Rows marked -- were run after the main tables and logged AUPRC, lift and similarity only (means for lift and similarity).}
\label{tab:full_potsdam}
\resizebox{\textwidth}{!}{%
\begin{tabular}{lccccccc}
\toprule
Method & $n$ & AUPRC $\uparrow$ & Rank.\ loss $\downarrow$ & Viol.\ (\%) $\downarrow$ & Lift $\uparrow$ & Similarity $\downarrow$ & Patch share \\
\midrule
\textbf{\ours} & 5 & 97.38\spm{0.28} & 3.61\spm{0.39} & 0.00\spm{0.00} & 8.34\spm{0.06} & 0.09\spm{0.00} & 0.53\spm{0.23} \\
\textcolor{gray}{\ours, true masks (oracle)} & \textcolor{gray}{5} & \textcolor{gray}{97.54\spm{0.26}} & \textcolor{gray}{3.60\spm{0.40}} & \textcolor{gray}{0.00\spm{0.00}} & \textcolor{gray}{8.98\spm{0.03}} & \textcolor{gray}{0.08\spm{0.00}} & \textcolor{gray}{0.59\spm{0.12}} \\
\midrule
Class tokens & 5 & 95.57\spm{0.28} & 7.41\spm{0.91} & 0.26\spm{0.21} & 1.21\spm{0.14} & 1.00\spm{0.00} & 0.94\spm{0.08} \\
Class tokens + C-HMCNN & 5 & 95.72\spm{0.25} & 7.73\spm{1.00} & 0.00\spm{0.00} & 1.11\spm{0.08} & 1.00\spm{0.00} & 0.88\spm{0.09} \\
\ours without constraint layer & 5 & 97.27\spm{0.11} & 4.04\spm{0.69} & 0.07\spm{0.10} & 8.37\spm{0.08} & 0.09\spm{0.00} & 0.64\spm{0.24} \\
\ours + graph branch & 5 & 96.96\spm{0.43} & 4.17\spm{0.39} & 0.00\spm{0.00} & 8.07\spm{0.15} & 0.10\spm{0.00} & 0.62\spm{0.13} \\
Pseudo-labels & 5 & 96.21\spm{0.34} & 7.33\spm{0.26} & 0.00\spm{0.00} & 1.51\spm{0.28} & 1.00\spm{0.00} & 0.87\spm{0.17} \\
\ours, shuffled prior & 5 & 95.05\spm{0.30} & -- & -- & 1.06 & 0.23 & -- \\
\midrule
HELM-style & 5 & 95.04\spm{0.62} & 8.18\spm{0.54} & 0.13\spm{0.15} & 1.21\spm{0.05} & 1.00\spm{0.00} & 0.96\spm{0.05} \\
Query2Label & 5 & 95.26\spm{0.38} & 9.33\spm{1.76} & 0.46\spm{0.44} & 3.70\spm{1.05} & 0.30\spm{0.07} & 1.00\spm{0.00} \\
Query2Label, grounded & 5 & 97.24\spm{0.13} & -- & -- & 8.43 & 0.10 & -- \\
ML-Decoder & 5 & 92.78\spm{2.02} & 14.57\spm{8.70} & 1.07\spm{0.91} & 3.52\spm{1.05} & 0.43\spm{0.08} & 1.00\spm{0.00} \\
CAP (own views) & 5 & 95.53\spm{0.42} & -- & -- & 1.33 & 1.00 & -- \\
CAP (plain view) & 5 & 95.83\spm{0.25} & 8.16\spm{0.34} & 0.23\spm{0.20} & 1.55\spm{0.32} & 1.00\spm{0.00} & 0.97\spm{0.02} \\
\bottomrule
\end{tabular}}
\end{table*}

\begin{table*}[t]
\centering\small
\caption{\textbf{FLAIR \#1 (15 epochs): all methods and metrics.} Test metrics, mean\,$\pm$\,s.d.\ over $n$ seeds. AUPRC and ranking loss $\times100$; hierarchy violations: share of test images with a child predicted present above its parent. Lift and similarity as in \cref{sec:setup}; patch share: the tokens' attention mass on patches rather than on other tokens (1 by construction for the label-query decoders). Rows marked -- were run after the main tables and logged AUPRC, lift and similarity only (means for lift and similarity).}
\label{tab:full_flair}
\resizebox{\textwidth}{!}{%
\begin{tabular}{lcccccccc}
\toprule
Method & $n$ & AUPRC $\uparrow$ & AUPRC excl.\ rare $\uparrow$ & Rank.\ loss $\downarrow$ & Viol.\ (\%) $\downarrow$ & Lift $\uparrow$ & Similarity $\downarrow$ & Patch share \\
\midrule
\textbf{\ours} & 5 & 71.36\spm{0.17} & 74.60\spm{0.17} & 2.62\spm{0.10} & 0.00\spm{0.00} & 5.37\spm{0.03} & 0.30\spm{0.01} & 0.38\spm{0.13} \\
\textcolor{gray}{\ours, true masks (oracle)} & \textcolor{gray}{5} & \textcolor{gray}{72.63\spm{0.46}} & \textcolor{gray}{75.93\spm{0.48}} & \textcolor{gray}{2.48\spm{0.03}} & \textcolor{gray}{0.00\spm{0.00}} & \textcolor{gray}{6.88\spm{0.03}} & \textcolor{gray}{0.22\spm{0.00}} & \textcolor{gray}{0.40\spm{0.08}} \\
\midrule
Class tokens & 5 & 68.79\spm{0.41} & 71.91\spm{0.44} & 2.88\spm{0.09} & 2.80\spm{0.48} & 1.86\spm{0.34} & 1.00\spm{0.00} & 0.92\spm{0.07} \\
Class tokens + C-HMCNN & 5 & 68.66\spm{0.30} & 71.77\spm{0.32} & 3.05\spm{0.07} & 0.00\spm{0.00} & 2.00\spm{0.17} & 1.00\spm{0.00} & 0.89\spm{0.05} \\
\ours without constraint layer & 5 & 71.30\spm{0.03} & 74.53\spm{0.04} & 2.58\spm{0.06} & 1.89\spm{0.45} & 5.34\spm{0.03} & 0.30\spm{0.00} & 0.37\spm{0.11} \\
Pseudo-labels & 5 & 59.81\spm{0.41} & 62.53\spm{0.43} & 13.84\spm{0.32} & 0.00\spm{0.00} & 1.94\spm{0.48} & 1.00\spm{0.00} & 0.92\spm{0.08} \\
\ours, shuffled prior & 5 & 68.98\spm{0.28} & -- & -- & -- & 1.03 & 1.00 & -- \\
\midrule
HELM-style & 3 & 67.53\spm{0.18} & 70.59\spm{0.19} & 3.37\spm{0.10} & 2.52\spm{0.04} & 1.97\spm{0.16} & 1.00\spm{0.00} & 0.97\spm{0.02} \\
Query2Label & 3 & 66.90\spm{0.40} & 69.94\spm{0.42} & 2.64\spm{0.04} & 2.46\spm{0.31} & 3.35\spm{0.46} & 0.33\spm{0.04} & 1.00\spm{0.00} \\
Query2Label, grounded & 3 & 71.39\spm{0.13} & -- & -- & -- & 5.74 & 0.26 & -- \\
ML-Decoder & 3 & 69.24\spm{0.07} & 72.38\spm{0.07} & 3.36\spm{0.25} & 2.44\spm{0.53} & 4.96\spm{0.37} & 0.20\spm{0.01} & 1.00\spm{0.00} \\
CAP (own views) & 3 & 68.75\spm{1.01} & -- & -- & -- & 1.86 & 1.00 & -- \\
CAP (plain view) & 3 & 68.64\spm{0.25} & 71.75\spm{0.26} & 4.08\spm{0.26} & 0.94\spm{0.30} & 2.26\spm{0.15} & 1.00\spm{0.00} & 0.84\spm{0.06} \\
\bottomrule
\end{tabular}}
\end{table*}

\begin{table*}[t]
\centering\small
\caption{\textbf{COCO-Stuff (10 epochs): all methods and metrics.} Test metrics, mean\,$\pm$\,s.d.\ over $n$ seeds. AUPRC and ranking loss $\times100$; hierarchy violations: share of test images with a child predicted present above its parent. Lift and similarity as in \cref{sec:setup}; patch share: the tokens' attention mass on patches rather than on other tokens (1 by construction for the label-query decoders). Rows marked -- were run after the main tables and logged AUPRC, lift and similarity only (means for lift and similarity).}
\label{tab:full_coco}
\resizebox{\textwidth}{!}{%
\begin{tabular}{lccccccccc}
\toprule
Method & $n$ & AUPRC $\uparrow$ & AUPRC excl.\ rare $\uparrow$ & AUPRC things $\uparrow$ & Rank.\ loss $\downarrow$ & Viol.\ (\%) $\downarrow$ & Lift $\uparrow$ & Similarity $\downarrow$ & Patch share \\
\midrule
\textbf{\ours} & 5 & 60.23\spm{0.40} & 61.43\spm{0.49} & 69.98\spm{0.72} & 3.58\spm{0.07} & 0.00\spm{0.00} & 6.80\spm{0.10} & 0.15\spm{0.01} & 0.16\spm{0.02} \\
\textcolor{gray}{\ours, true masks (oracle)} & \textcolor{gray}{5} & \textcolor{gray}{61.06\spm{0.30}} & \textcolor{gray}{62.22\spm{0.30}} & \textcolor{gray}{71.31\spm{0.43}} & \textcolor{gray}{3.65\spm{0.06}} & \textcolor{gray}{0.00\spm{0.00}} & \textcolor{gray}{9.80\spm{0.12}} & \textcolor{gray}{0.14\spm{0.00}} & \textcolor{gray}{0.18\spm{0.01}} \\
\midrule
Class tokens & 5 & 49.07\spm{4.08} & 50.16\spm{4.14} & 54.20\spm{6.93} & 4.93\spm{0.48} & 18.45\spm{1.65} & 1.83\spm{0.20} & 0.96\spm{0.05} & 0.93\spm{0.02} \\
Class tokens + C-HMCNN & 5 & 49.47\spm{4.16} & 50.59\spm{4.31} & 54.73\spm{6.94} & 4.65\spm{0.54} & 0.00\spm{0.00} & 1.84\spm{0.29} & 0.96\spm{0.06} & 0.93\spm{0.04} \\
\ours without constraint layer & 5 & 60.27\spm{0.36} & 61.46\spm{0.42} & 70.13\spm{0.59} & 3.69\spm{0.03} & 15.15\spm{1.20} & 6.78\spm{0.09} & 0.15\spm{0.01} & 0.16\spm{0.02} \\
Pseudo-labels & 5 & 51.70\spm{1.86} & 52.81\spm{1.89} & 59.50\spm{3.10} & 6.56\spm{0.34} & 0.00\spm{0.00} & 1.88\spm{0.24} & 0.94\spm{0.08} & 0.92\spm{0.02} \\
\ours, shuffled prior & 5 & 49.36\spm{2.63} & -- & -- & -- & -- & 1.40 & 0.74 & -- \\
\midrule
HELM-style & 3 & 50.68\spm{2.94} & 51.84\spm{3.02} & 55.88\spm{4.85} & 4.67\spm{0.34} & 11.46\spm{0.79} & 1.80\spm{0.09} & 1.00\spm{0.00} & 0.95\spm{0.02} \\
Query2Label & 3 & 55.41\spm{0.19} & 56.59\spm{0.16} & 62.92\spm{0.47} & 3.85\spm{0.03} & 25.93\spm{1.38} & 6.17\spm{0.18} & 0.22\spm{0.02} & 1.00\spm{0.00} \\
Query2Label, grounded & 3 & 62.06\spm{0.56} & -- & -- & -- & -- & 7.42 & 0.13 & -- \\
ML-Decoder & 3 & 54.40\spm{1.17} & 55.63\spm{1.14} & 61.36\spm{1.95} & 3.58\spm{0.12} & 33.52\spm{2.72} & 4.03\spm{0.21} & 0.40\spm{0.03} & 1.00\spm{0.00} \\
CAP (own views) & 3 & 34.06\spm{6.95} & -- & -- & -- & -- & 1.20 & 1.00 & -- \\
CAP (plain view) & 3 & 47.13\spm{2.20} & 48.27\spm{2.25} & 52.33\spm{3.70} & 6.88\spm{0.46} & 34.87\spm{2.29} & 1.75\spm{0.14} & 0.95\spm{0.04} & 0.84\spm{0.02} \\
\bottomrule
\end{tabular}}
\end{table*}

%% file: supp/tables_paired.tex
\begin{table*}[t]
\centering\small
\caption{\textbf{All paired differences.} Test AUPRC ($\times100$): mean of the per-seed differences over the seeds both methods have, with its 95\% $t$ interval; five seeds, $^\dagger$three. The share of the oracle gain comes with a 95\% Fieller interval. Differences given to one decimal were logged at that precision.}
\label{tab:paired_all}
\resizebox{\textwidth}{!}{%
\begin{tabular}{lcccc}
\toprule
Difference & UCM & Potsdam & FLAIR \#1 & COCO-Stuff \\
\midrule
\ours $-$ class tokens & +2.15 [0.86, 3.44] & +1.81 [1.41, 2.20] & +2.57 [1.89, 3.25] & +11.17 [6.27, 16.06] \\
\ours $-$ pseudo-labels & +17.56 [15.73, 19.38] & +1.17 [0.92, 1.42] & +11.55 [10.98, 12.12] & +8.53 [6.53, 10.54] \\
\ours $-$ class tokens + C-HMCNN & +1.82 [0.34, 3.30] & +1.66 [1.43, 1.89] & +2.71 [2.32, 3.09] & +10.77 [5.84, 15.69] \\
\ours $-$ \ours without constraint layer & $-$0.44 [$-$1.76, 0.89] & +0.11 [$-$0.33, 0.54] & +0.07 [$-$0.17, 0.30] & $-$0.04 [$-$0.13, 0.05] \\
Oracle $-$ \ours & +0.55 [0.27, 0.83] & +0.16 [$-$0.35, 0.66] & +1.27 [0.65, 1.89] & +0.82 [0.43, 1.22] \\
\ours $-$ \ours + graph branch & $-$0.39 [$-$1.27, 0.50] & +0.42 [0.14, 0.70] & -- & -- \\
\midrule
\ours $-$ HELM-style & +2.10 [0.06, 4.13] & +2.34 [1.84, 2.84] & +3.79 [3.63, 3.95]$^\dagger$ & +9.66 [2.28, 17.05]$^\dagger$ \\
\ours $-$ Query2Label & +2.10 [0.61, 3.58] & +2.12 [1.78, 2.45] & +4.42 [3.93, 4.91]$^\dagger$ & +4.94 [4.25, 5.63]$^\dagger$ \\
\ours $-$ ML-Decoder & +2.34 [0.75, 3.94] & +4.60 [2.23, 6.96] & +2.08 [1.59, 2.56]$^\dagger$ & +5.95 [2.78, 9.12]$^\dagger$ \\
\ours $-$ CAP (own views) & +8.86 [6.83, 10.88] & +1.85 [1.63, 2.07] & +2.57 [0.28, 4.86]$^\dagger$ & +26.29 [10.10, 42.48]$^\dagger$ \\
\ours $-$ CAP (plain view) & +8.60 [4.69, 12.50] & +1.55 [1.25, 1.85] & +2.68 [1.58, 3.79]$^\dagger$ & +13.22 [7.90, 18.53]$^\dagger$ \\
CAP (own views) $-$ CAP (plain view) & $-$0.26 [$-$2.72, 2.20] & $-$0.31 [$-$0.75, 0.14] & +0.11 [$-$2.36, 2.58]$^\dagger$ & $-$13.08 [$-$31.81, 5.65]$^\dagger$ \\
\midrule
\ours $-$ \ours, shuffled prior & +2.81 [1.27, 4.35] & +2.33 [2.21, 2.45] & +2.38 [2.07, 2.70] & +10.88 [7.85, 13.90] \\
\ours, shuffled prior $-$ class tokens & $-$0.7 [$-$1.7, 0.4] & $-$0.5 [$-$0.9, $-$0.1] & +0.2 [$-$0.6, 1.0] & +0.3 [$-$1.9, 2.5] \\
\midrule
Query2Label, grounded $-$ Query2Label & +2.93 [1.93, 3.94] & +1.98 [1.63, 2.33] & +4.49 [3.55, 5.43]$^\dagger$ & +6.66 [4.84, 8.47]$^\dagger$ \\
Query2Label, grounded $-$ \ours & +0.8 [$-$0.9, 2.6] & $-$0.1 [$-$0.5, 0.2] & +0.1 [$-$0.5, 0.7]$^\dagger$ & +1.7 [$-$0.8, 4.2]$^\dagger$ \\
ML-Decoder, grounded $-$ ML-Decoder & +2.8 [2.2, 3.4] & +3.6 [1.5, 5.6] & -- & -- \\
\midrule
Share of the oracle gain kept $\uparrow$ & 0.80 [0.57, 0.91] & 0.92 [0.69, 1.20] & 0.67 [0.51, 0.83] & 0.93 [0.89, 0.96] \\
\bottomrule
\end{tabular}}
\end{table*}

%% file: supp/f_attention.tex
\section{Attention collapse}
\label{sec:s_attention}

This section is dedicated to providing a more detailed description of the experiments conducted to diagnose the cause of the attention collapse, which \ours adresses. 

The paper (\cref{sec:attention}) shows that the collapse depends neither on the head of the models, since class tokens with per-token heads and the HELM-style model with a pooled head collapse alike, nor on the amount of supervision, since pseudo-labels and CAP label every unlabeled image and the maps stay collapsed.

We considered two further possible causes for the attention collapse: attention sinks and the initialisation of the tokens. Below we provide the details of the experiments that support our hypotheses that these are also not what causes the attention collapse.  

Finally, as an alternative to grounding, we examine the effect of introducing a loss designed to induce the diversity of attention for the different class tokens, but not taking into account localisation information. 

\paragraph{Attention sinks.}
High-norm patch tokens can absorb most of a vision transformer's attention~\cite{darcet2024registers}.
To check for this, we used 200 UCM test images. A patch was marked as an outlier if, in a transformer block, its norm exceeded three times the image's median patch norm in that block. We then measured the share of the class tokens' renormalised last-block attention that falls on outliers, both for the pretrained backbone and for the trained class-token models with and without the pooled head.
At most 1.7\% of the attention falls on such hihg-norm patches, so sinks do not explain the collapse.

\begin{figure*}[t]
\centering
\includegraphics[width=0.75\textwidth]{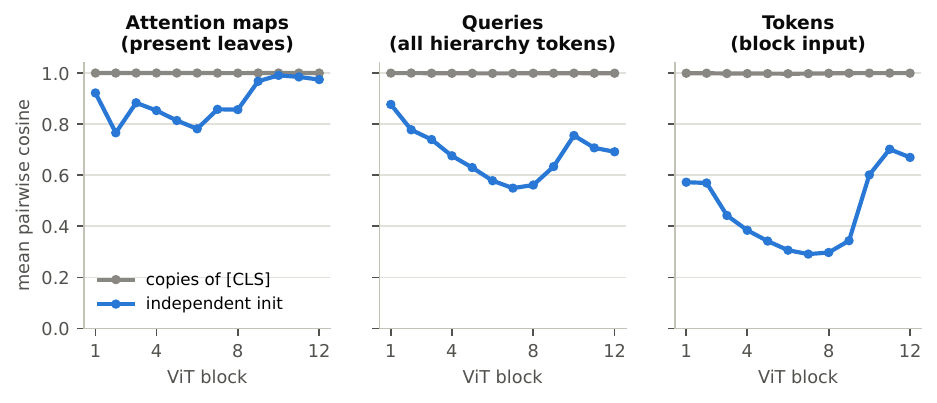}
\caption{\textbf{Token initialisation before training.} Mean pairwise cosine similarity, per block of the pretrained ViT-B/16 on 200 UCM test images, between the class tokens' attention maps (present leaves), their queries and the tokens themselves, for copies of the class token and for an independent initialisation. Only the last block's maps are supervised and measured.}
\label{fig:collapse_probe}
\end{figure*}

\paragraph{Token initialisation.}
The class tokens start as copies of the backbone's pretrained class token plus small noise, so they might never separate during training.
To check whether this affects our results, ee initialised them independently instead, adding noise at the scale of the patch embeddings ($\sigma\approx0.47$ on average).
Before any training (\cref{fig:collapse_probe}), copies give identical tokens, queries and maps in every block. Independent tokens and queries differ in every block (last-block query cosine similarity is 0.69), and their maps differ in the middle blocks, but in the last blocks the pretrained layers attend to the same patches whatever the query (map cosine similarity of 0.97).
After training, the five random seeded runs with independent initialisation collapse again (map similarity 0.978, paired difference $-$0.022, with a 95\% $t$ interval [$-$0.041, $-$0.002]) and the accuracy does not change significantly ($+$0.04 [$-$1.12, 1.21] AUPRC points).

\paragraph{Diversity losses.}
A diversity loss that pushes the tokens' attention maps apart is the obvious alternative to grounding.
In an earlier version of HELM-style$^*$ on UCM, such a loss, over all token pairs or sparing ancestor--descendant pairs, makes the maps differ (similarity 0.17 and 0.19 against 1.00) but mostly by moving the tokens' attention off the image (the patch share dropped to 0.06 and 0.37 from the original 0.94), and accuracy did not improve (91.45 and 91.41 against 92.04).
Separating the maps is not enough. They have to point at the right regions, which is what grounding provides.

\paragraph{All attention examples.}
\Cref{fig:examples_aerial,fig:examples_coco} provide additional examples of our results. The images are obtained by selecting the first test images with at least two leaves present  that each cover at least 15 of the 196 patches. Images for the smaller of those leaves are shown and a random seed 0 variant of each model was employed to generate them.
\Cref{fig:teaser} shows the first UCM row and the second COCO-Stuff row.
Most examples follow its pattern, with three exceptions.
On FLAIR \#1, whose prior is the weakest (test mIoU 0.19), the first example shows \ours missing the region that the oracle finds (lift 0.6 against 2.0).
On UCM's \emph{water}, all three models stay low (0.8--2.3), but a visual inspection of the image shows \ours is able to localise quite well and that the true coverage is determined somewhat arbitrarily in this case.
Interestingly, on COCO-Stuff's \emph{leaves}, the oracle's token misses the region (0.6) while \ours's finds it (10.2), probably due to the fact that the ground truth segmentation includes the window frame as well. Not just the leaves.

\newcommand{\examplelabels}[1]{%
  \foreach \x/\t in {0.1413/image, 0.3294/true coverage, 0.5182/class tokens, 0.7065/\ours, 0.8958/true masks}
    \node[font=\small, anchor=south, inner sep=1pt] at ($(#1.north west)!\x!(#1.north east)$) {\t};}

\begin{figure*}[p]
\centering
\begin{tikzpicture}
\node[anchor=north west, inner sep=0] (e) at (0,0) {\includegraphics[width=0.82\textwidth]{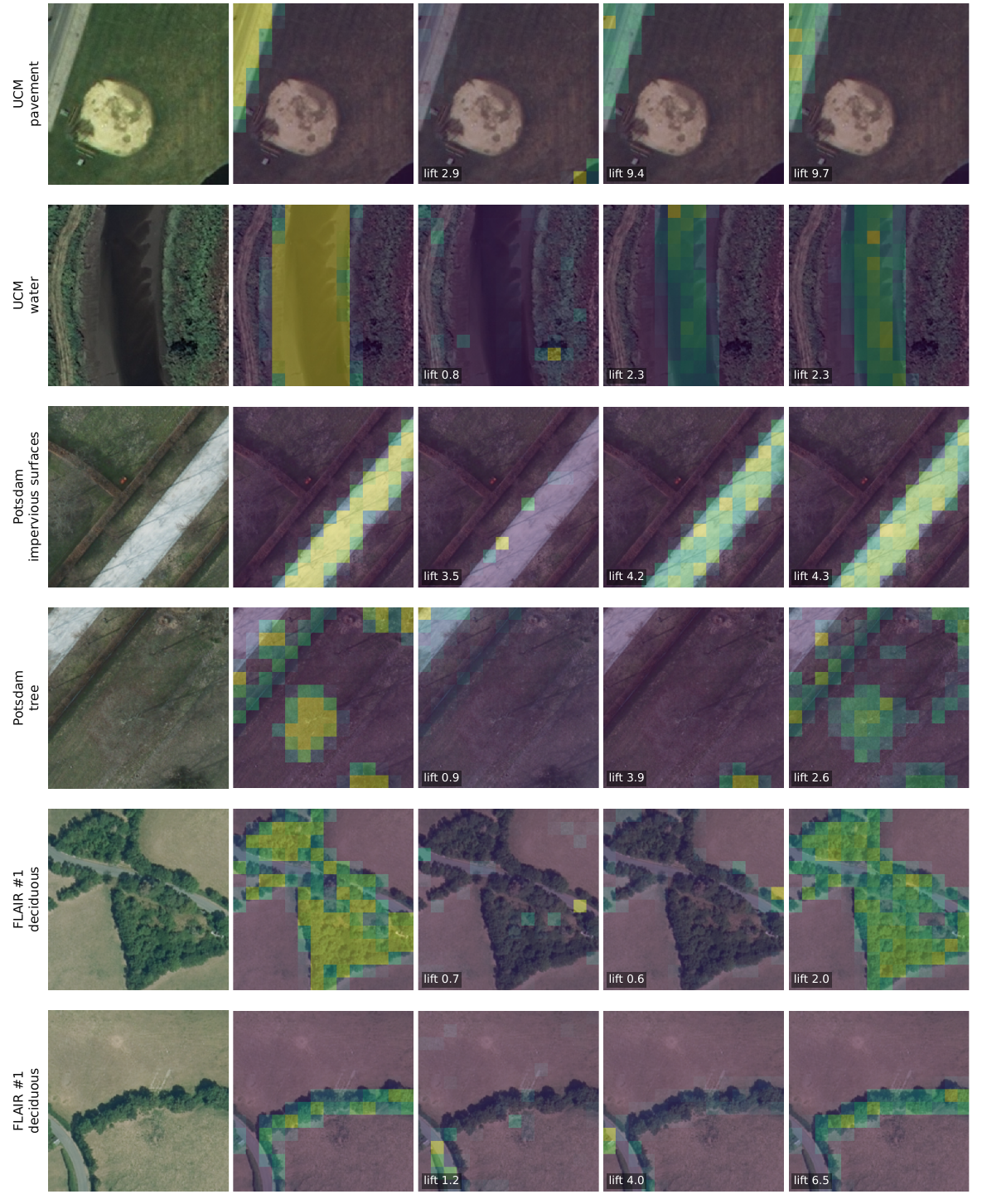}};
\examplelabels{e}
\end{tikzpicture}
\caption{\textbf{Attention examples on the aerial datasets}, two per dataset selected by a fixed rule. Last-block attention of one class token (mean over heads), with the class's true coverage and each map's mask lift. 'True masks' corresponds to \ours grounded on ground truth masks (the oracle).}
\label{fig:examples_aerial}
\end{figure*}

\begin{figure*}[t]
\centering
\begin{tikzpicture}
\node[anchor=north west, inner sep=0] (e) at (0,0) {\includegraphics[width=0.82\textwidth]{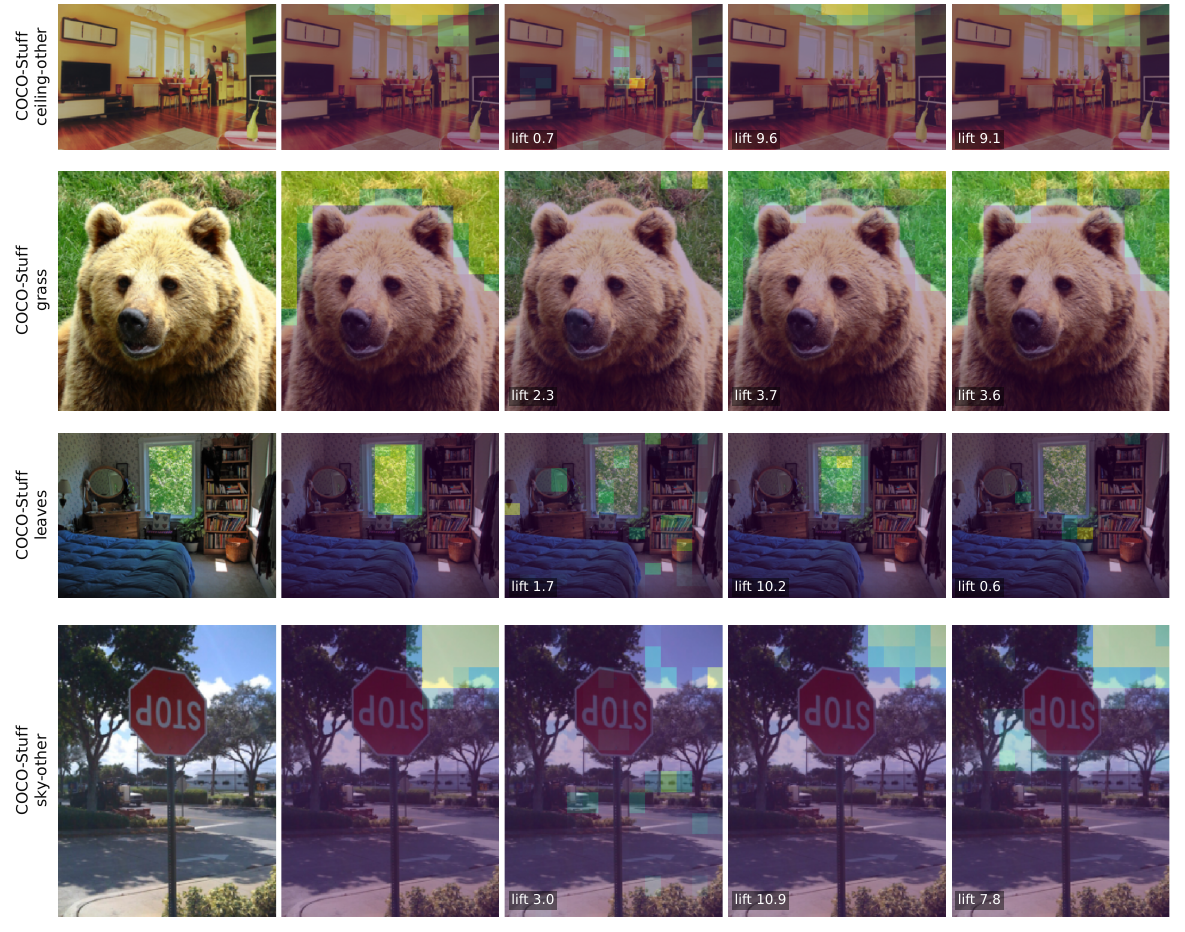}};
\examplelabels{e}
\end{tikzpicture}
\caption{\textbf{Attention examples on COCO-Stuff}, four by the fixed rule, as in \cref{fig:examples_aerial}.}
\label{fig:examples_coco}
\end{figure*}

%% file: supp/g_degradation.tex
\section{The effect of segmentation mask quality }
\label{sec:s_degradation}
To learn what a prior must get right (\cref{sec:quality,fig:quality}), we retrained HELM-style$^*$ on UCM with true masks corrupted in different ways, taking care to apply a single type of degradation at any one time.
Each corruption is fixed per level (strength setting of the corruption), so every seed sees the same imperfect prior, and validation and test always use the true masks. The noise-inducing operations we used (corruptions) are the following:
\begin{itemize}
    \item \emph{Coarsening} pools the masks to $g\times g$ cells (a low-resolution prior).
    \item \emph{Boundary error} erodes or dilates every region by $k$ pixels (imprecise outlines).
    \item \emph{Diffuse} mixes each target with a uniform map at weight $\alpha$ (a blurry prior).
    \item \emph{Wrong classes} drops a present class and adds an absent one with probability $r$ on the unlabeled images (missed and invented classes).
    \item \emph{Predicted presence} changes which classes are supervised, not where their targets point. It chooses the supervised nodes of unlabeled images from the class-token model's own predictions ($p\geq0.5$), with true masks for the chosen nodes.
\end{itemize}
We ran three seeds per level, then two more for the levels for which the share of the oracle gain fell between 0.2 and 0.8 after three seeds, the most informative ones.
\Cref{tab:degradation} gives the numbers behind \cref{fig:quality}a.
The methodology is robust to the occurrence of wrong classes. With $r=0.3$ about half of the supervised pairs on unlabeled images are wrong, yet 83\% of the gain remains.
Coarse, misplaced or blurred targets affect the performance significantly. 

\begin{table*}[t]
\centering\small
\caption{\textbf{Degraded true masks on UCM} (HELM-style$^*$). Gain over the ungrounded HELM-style$^*$ and difference to the oracle (test AUPRC $\times100$, 95\% interval), share of the oracle gain with its Fieller interval, lift of the training targets on truly present pairs, and how correct the supervised pairs are (recall of the oracle's pairs, or precision).}
\label{tab:degradation}
\begin{tabular}{llcccccc}
\toprule
Family & Level & $n$ & Gain $\uparrow$ & $-$ oracle & Share $\uparrow$ & Target lift & Pairs \\
\midrule
Coarsening & $g=7$ & 3 & +2.5 [2.0, 3.1] & $-$0.3 [$-$1.7, 1.2] & 0.91 [0.63, 2.26] & 4.6 & all correct \\
 & $g=4$ & 5 & +1.6 [1.1, 2.1] & $-$1.2 [$-$1.7, $-$0.7] & 0.57 [0.42, 0.72] & 2.9 & all correct \\
 & $g=2$ & 3 & +0.0 [$-$3.0, 3.0] & $-$2.8 [$-$4.5, $-$1.0] & 0.00 [$-$2.89, 0.72] & 1.6 & all correct \\
Boundary error & $k=8$ & 5 & +2.2 [1.7, 2.6] & $-$0.7 [$-$1.0, $-$0.3] & 0.77 [0.68, 0.87] & 5.6 & recall 0.91 \\
 & $k=16$ & 5 & +1.5 [0.9, 2.2] & $-$1.3 [$-$2.3, $-$0.3] & 0.54 [0.30, 0.86] & 3.9 & recall 0.80 \\
 & $k=32$ & 3 & +0.2 [$-$1.3, 1.7] & $-$2.6 [$-$5.3, 0.2] & 0.08 [$-$0.42, 1.18] & 2.3 & recall 0.68 \\
Diffuse & $\alpha=0.25$ & 3 & +2.5 [1.8, 3.2] & $-$0.3 [$-$2.9, 2.3] & 0.89 [0.38, 3.41] & 6.0 & all correct \\
 & $\alpha=0.5$ & 3 & +2.4 [0.8, 4.1] & $-$0.4 [$-$2.4, 1.7] & 0.87 [0.32, 2.34] & 4.4 & all correct \\
 & $\alpha=0.75$ & 5 & +0.8 [0.1, 1.6] & $-$2.0 [$-$2.5, $-$1.4] & 0.30 [0.05, 0.49] & 2.7 & all correct \\
Wrong classes & $r=0.1$ & 3 & +2.6 [1.4, 3.7] & $-$0.2 [$-$1.6, 1.1] & 0.91 [0.59, 2.03] & 7.7 & precision 0.77 \\
 & $r=0.3$ & 5 & +2.3 [1.7, 3.0] & $-$0.5 [$-$0.8, $-$0.2] & 0.83 [0.73, 0.93] & 7.8 & precision 0.47 \\
Predicted presence & $p\geq0.5$ & 3 & +2.4 [1.6, 3.2] & $-$0.4 [$-$1.9, 1.1] & 0.86 [0.56, 2.09] & 6.6 & precision 0.87 \\
\bottomrule
\end{tabular}
\end{table*}

%% file: supp/h_semloss.tex
\section{Using semantic loss}
\label{sec:s_semloss}
Before fixing the method we experimented with the semantic loss~\cite{xu2018semanticloss} as a way to exploit the hierarchy on unlabeled images.
The approach rewards predictions that satisfy ``child $\Rightarrow$ parent'' relationships without looking at the labels, so it can learn from unlabeled images. We applied the method to those images, using the probabilities calculated before the constraint layer.
We computed the exact loss by dynamic programming over the tree and checked it against brute-force enumeration.
The plan was to pick the weight for the semantic loss from $\{0.1, 0.3, 1.0\}$ on validation images. All three hurt, so a short pilot added smaller weights with a warm-up and a milder edge-product form.
No variant beat leaving it out on validation (91.55 against 90.53 for the best variant, seeds 0--2, HELM-style$^*$ with the constraint layer added), so we dropped it.
\Cref{tab:semloss} shows why. The loss can be minimised by any confident and consistent output, so on unlabeled images it acts as entropy minimisation that no label anchors.
The share of test probabilities saturated at 0 or 1 grows with its weight, and the resulting ties and confident errors harm the ranking that AUPRC measures, while the number of predicted classes barely changes.
The constraint layer already guarantees consistent predictions, so the loss adds no structure.

\begin{table*}[t]
\centering\small
\caption{\textbf{The semantic loss on UCM} (HELM-style$^*$ with the constraint layer added, seed 0). Test AUPRC ($\times100$), share of test probabilities within $10^{-6}$ of 0 or 1, and predicted present nodes per image (8.52 in the ground truth).}
\label{tab:semloss}
\resizebox{\columnwidth}{!}{%
\begin{tabular}{lccc}
\toprule
Variant & AUPRC $\uparrow$ & Saturated & Present / image \\
\midrule
No semantic loss & 92.53 & 5.2\% & 8.28 \\
Exact, $\lambda=0.01$, warm-up & 91.57 & 11.4\% & 8.58 \\
Exact, $\lambda=0.1$ & 89.85 & 13.5\% & 8.15 \\
Edge product, $\lambda=0.1$ & 88.93 & 13.5\% & 8.41 \\
Exact, $\lambda=1.0$ & 86.25 & 26.5\% & 7.98 \\
\bottomrule
\end{tabular}}
\end{table*}

%% file: supp/i_compute.tex
\section{Compute and costs}
\label{sec:s_compute}

\paragraph{Compute.}
\Cref{tab:compute} lists the training runs done in our study. We used about 535 GPU-hours in total. No run diverged.
GPU-hours are measured as real elapsed training time, with one run per GPU.

\begin{table*}[t]
\centering\small
\caption{\textbf{Training runs} behind the paper, by stage.}
\label{tab:compute}
\begin{tabular}{llcc}
\toprule
Stage & GPU & Runs & GPU-hours \\
\midrule
Preliminary study (collapse, oracle) & RTX 4090 & 43 & 13.3 \\
Method study (\cref{sec:s_attention,sec:s_degradation,sec:s_semloss}), UCM & RTX 4090 & 122 & 34 \\
Method study, WHDLD & RTX 4090 & 25 & 15.5 \\
Oracle checks during dataset preparation & A100 & 92 & 112.6 \\
Main tables: UCM / Potsdam / COCO-Stuff & RTX 4090 & 60 / 60 / 48 & 17.4 / 18.6 / 162.9 \\
Main tables: FLAIR \#1 & B200 & 42 & 26.0 \\
WHDLD (\cref{sec:s_whdld}) & RTX 4090 & 25 & 18.8 \\
Added rows and \cref{sec:s_fractions,sec:s_lambda,sec:s_dino} & RTX 4090, B200 & 166 & 88.1 \\
Priors (\cref{tab:prior_cost}) & RTX 4090 & -- & 27.7 \\
\bottomrule
\end{tabular}
\end{table*}

\paragraph{Training time.}
Grounding adds at most 1.6\% to an epoch (\cref{tab:epoch_time}), as the targets are precomputed and the loss reads attention the forward pass computes anyway.
Query2Label is slower than class tokens on the aerial datasets and faster on COCO-Stuff.

\begin{table*}[t]
\centering\small
\caption{\textbf{Seconds per training epoch} (forward, backward and BYOL update; median is calculated over epochs and then over seeds; batch was 16, bfloat16 precision). Runs that shared their GPU with another job are left out.}
\label{tab:epoch_time}
\begin{tabular}{lcccc}
\toprule
Method & UCM & Potsdam & COCO-Stuff & FLAIR \#1 (B200) \\
\midrule
Class tokens & 9.3 & 12.4 & 1040.0 & 133.6 \\
\ours & 9.4 & 12.6 & 1057.0 & 133.7 \\
Query2Label & 11.6 & 16.1 & 939.7 & 137.9 \\
Query2Label, grounded & 11.6 & 16.1 & 947.8 & 142.8 \\
ML-Decoder & 9.0 & 12.4 & 669.3 & 137.6 \\
CAP (own views) & 9.5 & 12.8 & 1050.5 & 140.7 \\
\bottomrule
\end{tabular}
\end{table*}

\paragraph{Inference.}
At inference \ours is equivalent to a class-token network plus the calculating the maximum of constraint layer's activations over each node's descendants in the hierarchy. The prior (segmentation mask) is used only in training (\cref{tab:inference}).
The parameters and FLOPs of \ours equal those of using class tokens, and the measured throughput is within 0.4\% of that approach.
On 64 random inputs \ours never puts a child above its parent, while class tokens do so in 860 (node pair, image) cases on UCM and 2,784 on COCO-Stuff.
Query2Label, grounded or not, has 2.8 times the parameters of \ours.

\begin{table*}[t]
\centering\small
\caption{\textbf{Inference cost} on one RTX 4090, from the seed-0 checkpoints on random $224\times224$ inputs: parameters, GFLOPs per image, throughput at batch 64 in fp32 and bfloat16, and latency for batch 1 in fp32. Query2Label is grounded here.}
\label{tab:inference}
\begin{tabular}{llccccc}
\toprule
Dataset & Method & Params & GFLOPs & Img/s fp32 & Img/s bf16 & Latency (ms) \\
\midrule
UCM & Class tokens & 85.87M & 40.5 & 822 & 2403 & 3.25 \\
 & \ours & 85.87M & 40.5 & 818 & 2401 & 3.31 \\
 & Query2Label & 238.58M & 67.5 & 528 & 1440 & 4.57 \\
 & ML-Decoder & 91.95M & 36.1 & 916 & 2620 & 3.73 \\
\midrule
COCO-Stuff & Class tokens & 86.25M & 72.9 & 448 & 1321 & 3.73 \\
 & \ours & 86.25M & 72.9 & 447 & 1319 & 3.75 \\
 & Query2Label & 239.26M & 96.2 & 379 & 1046 & 4.97 \\
 & ML-Decoder & 92.21M & 37.7 & 873 & 2443 & 3.74 \\
\bottomrule
\end{tabular}
\end{table*}

%% file: supp/j_assets.tex
\section{Assets and licences}
\label{sec:s_assets}

To support reproducibility, \Cref{tab:assets} lists all the datasets, models and code we used and their respective licensing terms.
We used each segmentation model for experiments only and redistributed none of them.

\begin{table*}[t]
\centering\small
\caption{\textbf{Assets.}}
\label{tab:assets}
\begin{tabular}{llp{6.9cm}}
\toprule
Asset & Use & Terms \\
\midrule
UC Merced~\cite{yang2010ucm}, multi-labels~\cite{chaudhuri2018ucmml}, DLRSD~\cite{shao2018dlrsd} & data & No specific linecne. UC Merced can be freely used fofor research purposes and imagery is from the USGS National Map, hence public domain. Using DLRSD is free provided proper citation. \\
ISPRS Potsdam~\cite{rottensteiner2012isprs} & data & ISPRS benchmark license. Data was provided by BSF Swissphoto. \\
FLAIR \#1~\cite{garioud2022flair} & data & Etalab Open Licence 2.0 \\
COCO-Stuff~\cite{lin2014coco,caesar2018cocostuff} & data & Annotations are released under CC BY 4.0, while images are to be used under Flickr terms. \\
WHDLD~\cite{shao2020whdld} & data & No specific licence is stated. Free for research use provided proper citation.\\
SAM~3~\cite{carion2025sam3} via SegEarth-OV3~\cite{li2025segearthov3} & prior & SAM License \\
SegEarth-OV~\cite{li2025segearthov} & prior & No specific licence. ClearCLIP is free for non-commercial use. FeatUp uses MIT license. \\
CLIP ViT-B/16~\cite{radford2021clip} & prior & MIT licence. \\
ViT-B/16 AugReg~\cite{steiner2022augreg}, timm & backbone & Apache 2.0 \\
DINO ViT-B/16 (Caron et al., ICCV 2021) & backbone (\cref{sec:s_dino}) & Apache 2.0 \\
RandAugment 1.0.2, CutoutPIL from ML-Decoder & CAP's strong view & MIT \\
\bottomrule
\end{tabular}
\end{table*}

%% file: main.bbl
\begin{thebibliography}{44}
\providecommand{\natexlab}[1]{#1}
\providecommand{\url}[1]{\texttt{#1}}
\expandafter\ifx\csname urlstyle\endcsname\relax
  \providecommand{\doi}[1]{doi: #1}\else
  \providecommand{\doi}{doi: \begingroup \urlstyle{rm}\Url}\fi

\bibitem[Caesar et~al.(2018)Caesar, Uijlings, and Ferrari]{caesar2018cocostuff}
Holger Caesar, Jasper Uijlings, and Vittorio Ferrari.
\newblock {COCO-Stuff}: Thing and stuff classes in context.
\newblock In \emph{CVPR}, 2018.

\bibitem[Carion et~al.(2025)Carion, Gustafson, Hu, Debnath, Hu,
  et~al.]{carion2025sam3}
Nicolas Carion, Laura Gustafson, Yuan-Ting Hu, Shoubhik Debnath, Ronghang Hu,
  et~al.
\newblock {SAM} 3: Segment anything with concepts.
\newblock \emph{arXiv preprint arXiv:2511.16719}, 2025.

\bibitem[Chaudhuri et~al.(2018)Chaudhuri, Demir, Chaudhuri, and
  Bruzzone]{chaudhuri2018ucmml}
Bindita Chaudhuri, Beg{\"u}m Demir, Subhasis Chaudhuri, and Lorenzo Bruzzone.
\newblock Multilabel remote sensing image retrieval using a semisupervised
  graph-theoretic method.
\newblock \emph{IEEE Transactions on Geoscience and Remote Sensing},
  56\penalty0 (2):\penalty0 1144--1158, 2018.

\bibitem[Cho et~al.(2024)Cho, Shin, Hong, Arnab, Seo, and Kim]{cho2024catseg}
Seokju Cho, Heeseong Shin, Sunghwan Hong, Anurag Arnab, Paul~Hongsuck Seo, and
  Seungryong Kim.
\newblock {CAT-Seg}: Cost aggregation for open-vocabulary semantic
  segmentation.
\newblock In \emph{CVPR}, 2024.

\bibitem[Darcet et~al.(2024)Darcet, Oquab, Mairal, and
  Bojanowski]{darcet2024registers}
Timoth{\'e}e Darcet, Maxime Oquab, Julien Mairal, and Piotr Bojanowski.
\newblock Vision transformers need registers.
\newblock In \emph{ICLR}, 2024.

\bibitem[Dong et~al.(2021)Dong, Cordonnier, and Loukas]{dong2021rank}
Yihe Dong, Jean-Baptiste Cordonnier, and Andreas Loukas.
\newblock Attention is not all you need: Pure attention loses rank doubly
  exponentially with depth.
\newblock In \emph{ICML}, 2021.

\bibitem[Dosovitskiy et~al.(2021)Dosovitskiy, Beyer, Kolesnikov, Weissenborn,
  Zhai, Unterthiner, Dehghani, Minderer, Heigold, Gelly, Uszkoreit, and
  Houlsby]{dosovitskiy2021vit}
Alexey Dosovitskiy, Lucas Beyer, Alexander Kolesnikov, Dirk Weissenborn,
  Xiaohua Zhai, Thomas Unterthiner, Mostafa Dehghani, Matthias Minderer, Georg
  Heigold, Sylvain Gelly, Jakob Uszkoreit, and Neil Houlsby.
\newblock An image is worth 16x16 words: Transformers for image recognition at
  scale.
\newblock In \emph{ICLR}, 2021.

\bibitem[Fieller(1954)]{fieller1954}
Edgar~C. Fieller.
\newblock Some problems in interval estimation.
\newblock \emph{Journal of the Royal Statistical Society: Series B},
  16\penalty0 (2):\penalty0 175--185, 1954.

\bibitem[Garioud et~al.(2022)Garioud, Peillet, Bookjans, Giordano, and
  Wattrelos]{garioud2022flair}
Anatol Garioud, St{\'e}phane Peillet, Eva Bookjans, S{\'e}bastien Giordano, and
  Boris Wattrelos.
\newblock {FLAIR} \#1: Semantic segmentation and domain adaptation dataset.
\newblock \emph{arXiv preprint arXiv:2211.12979}, 2022.

\bibitem[Giunchiglia and Lukasiewicz(2020)]{giunchiglia2020chmcnn}
Eleonora Giunchiglia and Thomas Lukasiewicz.
\newblock Coherent hierarchical multi-label classification networks.
\newblock In \emph{NeurIPS}, 2020.

\bibitem[Grill et~al.(2020)Grill, Strub, Altch{\'e}, Tallec, Richemond,
  Buchatskaya, Doersch, Pires, Guo, Azar, Piot, Kavukcuoglu, Munos, and
  Valko]{grill2020byol}
Jean-Bastien Grill, Florian Strub, Florent Altch{\'e}, Corentin Tallec,
  Pierre~H. Richemond, Elena Buchatskaya, Carl Doersch, Bernardo~Avila Pires,
  Zhaohan~Daniel Guo, Mohammad~Gheshlaghi Azar, Bilal Piot, Koray Kavukcuoglu,
  R{\'e}mi Munos, and Michal Valko.
\newblock Bootstrap your own latent: A new approach to self-supervised
  learning.
\newblock In \emph{NeurIPS}, 2020.

\bibitem[Kosztra et~al.(2017)Kosztra, B{\"u}ttner, Hazeu, and
  Arnold]{kosztra2017corine}
Barbara Kosztra, Gy{\"o}rgy B{\"u}ttner, Gerard Hazeu, and Stephan Arnold.
\newblock Updated {CLC} illustrated nomenclature guidelines.
\newblock Technical report, European Topic Centre on Urban, Land and Soil
  Systems, European Environment Agency, 2017.

\bibitem[Lan et~al.(2024{\natexlab{a}})Lan, Chen, Ke, Wang, Feng, and
  Zhang]{lan2024clearclip}
Mengcheng Lan, Chaofeng Chen, Yiping Ke, Xinjiang Wang, Litong Feng, and Wayne
  Zhang.
\newblock {ClearCLIP}: Decomposing {CLIP} representations for dense
  vision-language inference.
\newblock In \emph{ECCV}, 2024{\natexlab{a}}.

\bibitem[Lan et~al.(2024{\natexlab{b}})Lan, Chen, Ke, Wang, Feng, and
  Zhang]{lan2024proxyclip}
Mengcheng Lan, Chaofeng Chen, Yiping Ke, Xinjiang Wang, Litong Feng, and Wayne
  Zhang.
\newblock {ProxyCLIP}: Proxy attention improves {CLIP} for open-vocabulary
  segmentation.
\newblock In \emph{ECCV}, 2024{\natexlab{b}}.

\bibitem[Lanchantin et~al.(2021)Lanchantin, Wang, Ordonez, and
  Qi]{lanchantin2021ctran}
Jack Lanchantin, Tianlu Wang, Vicente Ordonez, and Yanjun Qi.
\newblock General multi-label image classification with transformers.
\newblock In \emph{CVPR}, 2021.

\bibitem[Lee(2013)]{lee2013pseudo}
Dong-Hyun Lee.
\newblock Pseudo-label: The simple and efficient semi-supervised learning
  method for deep neural networks.
\newblock In \emph{ICML Workshop on Challenges in Representation Learning},
  2013.

\bibitem[Lei et~al.(2026)Lei, Lyu, Du, Zhen, Snoek, and Shao]{lei2026cai}
Yuqing Lei, Wenbo Lyu, Yingjun Du, Xiantong Zhen, Cees G.~M. Snoek, and Ling
  Shao.
\newblock See only when needed: Context-aware attention intervention for
  mitigating hallucinations in {LVLMs}.
\newblock \emph{arXiv preprint arXiv:2606.29847}, 2026.

\bibitem[Li et~al.(2018)Li, Wu, Peng, Ernst, and Fu]{li2018gain}
Kunpeng Li, Ziyan Wu, Kuan-Chuan Peng, Jan Ernst, and Yun Fu.
\newblock Tell me where to look: Guided attention inference network.
\newblock In \emph{CVPR}, 2018.

\bibitem[Li et~al.(2025{\natexlab{a}})Li, Liu, Cao, Bai, Zhou, Meng, and
  Wang]{li2025segearthov}
Kaiyu Li, Ruixun Liu, Xiangyong Cao, Xueru Bai, Feng Zhou, Deyu Meng, and Zhi
  Wang.
\newblock {SegEarth-OV}: Towards training-free open-vocabulary segmentation for
  remote sensing images.
\newblock In \emph{CVPR}, 2025{\natexlab{a}}.

\bibitem[Li et~al.(2025{\natexlab{b}})Li, Zhang, Deng, Wang, Meng, and
  Cao]{li2025segearthov3}
Kaiyu Li, Shengqi Zhang, Yupeng Deng, Zhi Wang, Deyu Meng, and Xiangyong Cao.
\newblock {SegEarth-OV3}: Exploring {SAM} 3 for open-vocabulary semantic
  segmentation in remote sensing images.
\newblock \emph{arXiv preprint arXiv:2512.08730}, 2025{\natexlab{b}}.

\bibitem[Lin et~al.(2014)Lin, Maire, Belongie, Hays, Perona, Ramanan,
  Doll{\'a}r, and Zitnick]{lin2014coco}
Tsung-Yi Lin, Michael Maire, Serge Belongie, James Hays, Pietro Perona, Deva
  Ramanan, Piotr Doll{\'a}r, and C.~Lawrence Zitnick.
\newblock Microsoft {COCO}: Common objects in context.
\newblock In \emph{ECCV}, 2014.

\bibitem[Liu et~al.(2021)Liu, Zhang, Yang, Su, and Zhu]{liu2021query2label}
Shilong Liu, Lei Zhang, Xiao Yang, Hang Su, and Jun Zhu.
\newblock {Query2Label}: A simple transformer way to multi-label
  classification.
\newblock \emph{arXiv preprint arXiv:2107.10834}, 2021.

\bibitem[Radford et~al.(2021)Radford, Kim, Hallacy, Ramesh, Goh, Agarwal,
  Sastry, Askell, Mishkin, Clark, Krueger, and Sutskever]{radford2021clip}
Alec Radford, Jong~Wook Kim, Chris Hallacy, Aditya Ramesh, Gabriel Goh,
  Sandhini Agarwal, Girish Sastry, Amanda Askell, Pamela Mishkin, Jack Clark,
  Gretchen Krueger, and Ilya Sutskever.
\newblock Learning transferable visual models from natural language
  supervision.
\newblock In \emph{ICML}, 2021.

\bibitem[Rao et~al.(2023)Rao, B{\"o}hle, Parchami-Araghi, and
  Schiele]{rao2023guide}
Sukrut Rao, Moritz B{\"o}hle, Amin Parchami-Araghi, and Bernt Schiele.
\newblock Studying how to efficiently and effectively guide models with
  explanations.
\newblock In \emph{ICCV}, 2023.

\bibitem[Ridnik et~al.(2021)Ridnik, Ben-Baruch, Zamir, Noy, Friedman, Protter,
  and Zelnik-Manor]{ridnik2021asl}
Tal Ridnik, Emanuel Ben-Baruch, Nadav Zamir, Asaf Noy, Itamar Friedman, Matan
  Protter, and Lihi Zelnik-Manor.
\newblock Asymmetric loss for multi-label classification.
\newblock In \emph{ICCV}, pages 82--91, 2021.

\bibitem[Ridnik et~al.(2023)Ridnik, Sharir, Ben-Cohen, Ben-Baruch, and
  Noy]{ridnik2023mldecoder}
Tal Ridnik, Gilad Sharir, Avi Ben-Cohen, Emanuel Ben-Baruch, and Asaf Noy.
\newblock {ML-Decoder}: Scalable and versatile classification head.
\newblock In \emph{WACV}, 2023.

\bibitem[Ross et~al.(2017)Ross, Hughes, and Doshi-Velez]{ross2017rrr}
Andrew~Slavin Ross, Michael~C. Hughes, and Finale Doshi-Velez.
\newblock Right for the right reasons: Training differentiable models by
  constraining their explanations.
\newblock In \emph{IJCAI}, 2017.

\bibitem[Rottensteiner et~al.(2012)Rottensteiner, Sohn, Jung, Gerke, Baillard,
  Benitez, and Breitkopf]{rottensteiner2012isprs}
Franz Rottensteiner, Gunho Sohn, Jaewook Jung, Markus Gerke, Caroline Baillard,
  Sebastien Benitez, and Uwe Breitkopf.
\newblock The {ISPRS} benchmark on urban object classification and {3D}
  building reconstruction.
\newblock \emph{ISPRS Annals of the Photogrammetry, Remote Sensing and Spatial
  Information Sciences}, I-3:\penalty0 293--298, 2012.

\bibitem[Selvaraju et~al.(2019)Selvaraju, Lee, Shen, Jin, Ghosh, Heck, Batra,
  and Parikh]{selvaraju2019hint}
Ramprasaath~R. Selvaraju, Stefan Lee, Yilin Shen, Hongxia Jin, Shalini Ghosh,
  Larry Heck, Dhruv Batra, and Devi Parikh.
\newblock Taking a {HINT}: Leveraging explanations to make vision and language
  models more grounded.
\newblock In \emph{ICCV}, 2019.

\bibitem[Shao et~al.(2018)Shao, Yang, and Zhou]{shao2018dlrsd}
Zhenfeng Shao, Ke Yang, and Weixun Zhou.
\newblock Performance evaluation of single-label and multi-label remote sensing
  image retrieval using a dense labeling dataset.
\newblock \emph{Remote Sensing}, 10\penalty0 (6):\penalty0 964, 2018.

\bibitem[Shao et~al.(2020)Shao, Zhou, Deng, Zhang, and Cheng]{shao2020whdld}
Zhenfeng Shao, Weixun Zhou, Xueqing Deng, Maoding Zhang, and Qimin Cheng.
\newblock Multilabel remote sensing image retrieval based on fully
  convolutional network.
\newblock \emph{IEEE Journal of Selected Topics in Applied Earth Observations
  and Remote Sensing}, 13:\penalty0 318--328, 2020.

\bibitem[Sohn et~al.(2020)Sohn, Berthelot, Li, Zhang, Carlini, Cubuk, Kurakin,
  Zhang, and Raffel]{sohn2020fixmatch}
Kihyuk Sohn, David Berthelot, Chun-Liang Li, Zizhao Zhang, Nicholas Carlini,
  Ekin~D. Cubuk, Alex Kurakin, Han Zhang, and Colin Raffel.
\newblock {FixMatch}: Simplifying semi-supervised learning with consistency and
  confidence.
\newblock In \emph{NeurIPS}, 2020.

\bibitem[Steiner et~al.(2022)Steiner, Kolesnikov, Zhai, Wightman, Uszkoreit,
  and Beyer]{steiner2022augreg}
Andreas Steiner, Alexander Kolesnikov, Xiaohua Zhai, Ross Wightman, Jakob
  Uszkoreit, and Lucas Beyer.
\newblock How to train your {ViT}? data, augmentation, and regularization in
  vision transformers.
\newblock \emph{Transactions on Machine Learning Research}, 2022.

\bibitem[Stoimchev et~al.(2025)Stoimchev, Koloski, Levati{\'c}, Kocev, and
  D{\v{z}}eroski]{stoimchev2025helm}
Marjan Stoimchev, Boshko Koloski, Jurica Levati{\'c}, Dragi Kocev, and
  Sa{\v{s}}o D{\v{z}}eroski.
\newblock {HELM}: Hierarchical and explicit label modeling with graph learning
  for multi-label image classification.
\newblock In \emph{REO Workshop at EurIPS}, 2025.

\bibitem[Sun et~al.(2022)Sun, Hu, and Saenko]{sun2022dualcoop}
Ximeng Sun, Ping Hu, and Kate Saenko.
\newblock {DualCoOp}: Fast adaptation to multi-label recognition with limited
  annotations.
\newblock In \emph{NeurIPS}, 2022.

\bibitem[Wang et~al.(2024)Wang, Mei, and Yuille]{wang2024sclip}
Feng Wang, Jieru Mei, and Alan Yuille.
\newblock {SCLIP}: Rethinking self-attention for dense vision-language
  inference.
\newblock In \emph{ECCV}, 2024.

\bibitem[Wang et~al.(2022)Wang, Zheng, Chen, and
  Wang]{wang2022antioversmoothing}
Peihao Wang, Wenqing Zheng, Tianlong Chen, and Zhangyang Wang.
\newblock Anti-oversmoothing in deep vision transformers via the fourier domain
  analysis: From theory to practice.
\newblock In \emph{ICLR}, 2022.

\bibitem[Wehrmann et~al.(2018)Wehrmann, Cerri, and Barros]{wehrmann2018hmcn}
Jonatas Wehrmann, Ricardo Cerri, and Rodrigo Barros.
\newblock Hierarchical multi-label classification networks.
\newblock In \emph{ICML}, 2018.

\bibitem[Xie et~al.(2023)Xie, Xiao, Liu, Niu, Sugiyama, and Huang]{xie2023cap}
Ming-Kun Xie, Jia-Hao Xiao, Hao-Zhe Liu, Gang Niu, Masashi Sugiyama, and
  Sheng-Jun Huang.
\newblock Class-distribution-aware pseudo-labeling for semi-supervised
  multi-label learning.
\newblock In \emph{NeurIPS}, 2023.

\bibitem[Xu et~al.(2018)Xu, Zhang, Friedman, Liang, and Van~den
  Broeck]{xu2018semanticloss}
Jingyi Xu, Zilu Zhang, Tal Friedman, Yitao Liang, and Guy Van~den Broeck.
\newblock A semantic loss function for deep learning with symbolic knowledge.
\newblock In \emph{ICML}, 2018.

\bibitem[Xu et~al.(2022)Xu, Ouyang, Bennamoun, Boussaid, and
  Xu]{xu2022mctformer}
Lian Xu, Wanli Ouyang, Mohammed Bennamoun, Farid Boussaid, and Dan Xu.
\newblock Multi-class token transformer for weakly supervised semantic
  segmentation.
\newblock In \emph{CVPR}, 2022.

\bibitem[Xu et~al.(2023)Xu, Zhang, Wei, Hu, and Bai]{xu2023san}
Mengde Xu, Zheng Zhang, Fangyun Wei, Han Hu, and Xiang Bai.
\newblock Side adapter network for open-vocabulary semantic segmentation.
\newblock In \emph{CVPR}, 2023.

\bibitem[Yang and Newsam(2010)]{yang2010ucm}
Yi Yang and Shawn Newsam.
\newblock Bag-of-visual-words and spatial extensions for land-use
  classification.
\newblock In \emph{ACM SIGSPATIAL International Conference on Advances in
  Geographic Information Systems}, pages 270--279, 2010.

\bibitem[Zhou et~al.(2022)Zhou, Loy, and Dai]{zhou2022maskclip}
Chong Zhou, Chen~Change Loy, and Bo Dai.
\newblock Extract free dense labels from {CLIP}.
\newblock In \emph{ECCV}, 2022.

\end{thebibliography}
